\documentclass{article} \usepackage{iclr2027_conference,times}

\usepackage{hyperref}
\usepackage{url}

\usepackage{amsmath,amssymb,amsthm}
\usepackage{booktabs}
\usepackage{array}
\usepackage{longtable}   \usepackage{graphicx}
\usepackage{tikz}
\usetikzlibrary{positioning,arrows.meta}
\usepackage{hyperref}
\usepackage{url}
\usepackage{mathrsfs}
\usepackage{algorithm}
\usepackage{algpseudocode}
\usepackage{amsmath}
\newtheorem{theorem}{Theorem}

\newtheorem{corollary}{Corollary}
\theoremstyle{definition}

\theoremstyle{remark}

\newcommand{\Sstar}{S^{\star}}          \newcommand{\Sone}{S_{1}}               \newcommand{\Gc}{\Gamma_{c}}                        \newcommand{\Pre}{\mathrm{Pre}}         \newcommand{\WP}{\mathrm{WP}}

\newcommand{\adom}{\mathsf{ad}}
\usepackage{stmaryrd}
\newcommand{\Reach}{\mathsf{Reach}}

\usepackage[T1]{fontenc}
\usepackage{amsmath,amssymb,amsthm}
\usepackage{booktabs}
\usepackage{array}
\usepackage{longtable}   \usepackage{graphicx}
\usepackage{tikz}
\usetikzlibrary{positioning,arrows.meta,shapes.geometric,calc,fit,backgrounds}
\newcommand{\oC}[1]{\textbf{\textcolor{blue!65!black}{#1}}}
\newcommand{\oL}[1]{\textbf{\textcolor{teal!70!black}{#1}}}
\newcommand{\oB}[1]{\textbf{\textcolor{orange!85!black}{#1}}}
\newcommand{\oV}[1]{\textcolor{violet!80!black}{#1}}
\newcommand{\cd}[1]{{\fontfamily{fvm}\tiny #1}}

\usepackage{pgfplots}
\pgfplotsset{compat=1.18}
\usepackage{multirow}  \usepackage{listings}   
\usepackage{xcolor}

\def\eqref#1{equation~\ref{#1}}
\hypersetup{
  pdftitle={RelShield: Maximally Permissive Shields for Tool-Using Agents over Relational Data},
  pdfauthor={Alejandro J. Mercado and Alessio Lomuscio}
}

\newcommand{\FigOneBodyCap}{Example of the shield-synthesis problem adapted to the Telecom environment of
$\tau^2$-bench. The requirement is stated over the application's
relational data, while the tool specifications determine which calls are enabled
and how they update that data. The
shield determines which grounded calls may remain available to the agent:
\texttt{resume\_line(C1001,L1004)} must be withheld.
}

\newcommand{\FigOneCap}{\FigOneBodyCap}

\title{RelShield: Maximally Permissive Shields for Tool-Using Agents over Relational Data}

\author{
Alejandro J.~Mercado\textsuperscript{\textnormal{1}}, Alessio Lomuscio\textsuperscript{\textnormal{1,2}}\\
\textsuperscript{\textnormal{1}}Imperial College London \quad \textsuperscript{\textnormal{2}}Safe Intelligence\\
\texttt{\{a.mercado24, a.lomuscio\}@imperial.ac.uk}\\
}

\iclrfinalcopy
\begin{document}

\maketitle

\begin{abstract}
Tool-using language agents can automate business processes without hard-coding a separate control flow for every user request, but they must still satisfy standing requirements over the data they modify. Existing guardrails typically enforce safety specifications over simplified views of application state, which may omit relationships needed to enforce them correctly. This can cause guardrails to permit unsafe calls or unnecessarily block safe ones. To alleviate this problem, we introduce \texttt{RelShield}, a novel shielding framework that synthesizes restrictions directly from a first-order safety requirement over the underlying relational application state, together with tool specifications, legal initial states, and uncontrollable environment actions. From these inputs, we provide the safety-game fixed point characterization of the \textit{maximally permissive shield}, i.e., the largest set of grounded calls that can remain available at each state while guaranteeing that every execution preserves the requirement. We first prove that shield synthesis is undecidable in this relational setting, and then give a general sound symbolic synthesis procedure. For a class of instances whose reachable safe states have bounded size, we prove synthesis becomes decidable and give a sound and complete synthesis method. We implement both procedures in \texttt{RelShield} and evaluate them on relational instances constructed from three established tool-using agentic benchmarks. Under a fixed budget, \texttt{RelShield} successfully synthesizes the maximally permissive shield for 97.6\% of instances. For 40.0\% of solved instances, \texttt{RelShield} proves that no additional shield restrictions are needed, certifying that the environment itself enforces compliance. Finally, we compare against an LLM baseline and find that its synthesized shields fail to match those produced by \texttt{RelShield} on more than a quarter of instances.

\end{abstract}

\section{Introduction}
\label{sec:intro}
Tool-using language models are increasingly employed as autonomous agents in
business processes. They act by issuing sequences of tool calls that update
the application's persistent data in pursuit of a user's goal
\citep{qin2024toollearning,vu2026apmpractitioners,xu2025agentcompany}.
Their general knowledge and planning capabilities let them handle different
requests without requiring developers to specify beforehand a separate control flow for each one
\citep{calvanese2026apm,yao2023react}. However, that autonomy must remain within the business requirements of
the process. For an important class of these requirements, safety is determined
by the data the process operates over, with constraints concerning properties of multiple business
objects and the relations among them
\citep{colombotosatto2026compliance,malay2026enterpriseopsgym,
patil2025bfcl}. For example, Figure~\ref{fig:gap} shows one such requirement for a telecommunications agent: \textit{no
customer with an overdue bill can have an active phone line}.

In order to build compliant agents with a high degree of autonomy, these requirements must be enforced without prescribing how the agent should
complete each task. Existing guardrails do this by sitting between the agent
and its tools and restricting which calls it may execute
\citep{deng2025agentthreats,yu2025trustworthyagents}. In
Figure~\ref{fig:gap}, blocking \texttt{resume\_line(c,l)} when customer $c$
has an overdue bill prevents that call from immediately violating the
requirement. However, whether blocking this call is enough to guarantee safety throughout
execution depends on how the rest of the process can evolve later on.  If an asynchronous billing service could still mark the bill overdue later on, RelShield will also block the call. At the same time, blocking more calls than necessary
removes part of the agent's autonomy.
Thus, the challenge is to restrict the available tool calls just enough to guarantee
the requirement as the execution unfolds.

However, today's guardrails do not typically operate with the application's data
directly. They evaluate the specification they are given over something simpler: the arguments of the tool call~\citep{shi2025progent,debenedetti2026camel}, the sequence of calls made so far~\citep{kamath2025agentc}, predicate abstractions written by the developer~\citep{wang2026agentspec,palumbo2026forge}, rules extracted from policy text~\citep{chen2025shieldagent,xiang2025guardagent,luo2025agrail}, or a model learned from past runs~\citep{mou2026toolsafe,wang2026probguard}. As a consequence, complex relational requirements may not be expressible in the specification language a guardrail accepts, or would require hand-crafted state abstractions tailored to each new requirement. In the example, this means that a trace-level guardrail can wrongly allow \texttt{resume\_line} because the agent never read the customer's bills, a billing service marks one overdue after the agent read it, or its hand-crafted state view is incomplete.
\begin{figure}[!t]
\makebox[\linewidth][c]{\resizebox{1\linewidth}{!}{\begin{tikzpicture}[x=1mm,y=1mm,font=\scriptsize,
  >={Stealth[length=1.4mm]},
  zone/.style={rounded corners=2.5pt, draw=black!30, fill=#1, inner sep=1.5mm},
  ztitle/.style={font=\scriptsize\bfseries, anchor=north west, inner sep=0pt},
  card/.style={draw=black!35, rounded corners=1.5pt, fill=#1, inner sep=2pt, align=left, font=\scriptsize, anchor=north west},
  obj/.style={draw=#1, thick, rounded corners=2pt, fill=white, inner sep=1.5pt, align=center, font=\tiny},
  val/.style={draw=violet!60!black, rounded corners=1pt, fill=violet!6, inner sep=1.4pt, align=center, font=\tiny},
  rlab/.style={font=\tiny, fill=cyan!7, inner sep=0.5pt},
  res/.style={draw=black!45, rounded corners=1.5pt, fill=#1, inner sep=1.4pt, align=left, font=\scriptsize, text width=34.5mm, anchor=west},
  chip/.style={draw=black!45, rounded corners=3pt, fill=white, inner sep=1.4pt, minimum height=4mm, text width=30.5mm, align=center},
  ok/.style={text=green!50!black,font=\scriptsize\bfseries, inner sep=0.6pt, anchor=west},
  no/.style={text=red!70!black,font=\scriptsize\bfseries, inner sep=0.6pt, anchor=west},
]
\newcommand{\sub}[2]{\setlength{\fboxsep}{1.6pt}\fcolorbox{black!25}{white}{\parbox{#1}{#2}}}
\newcommand{\klab}[2]{{\tiny\textcolor{#1}{\textsc{\makebox[8mm][l]{#2}}}}}
\node[ztitle] (t1) at (1.5,66) {Environment and requirement};

\draw[draw=black!35, rounded corners=1.5pt, fill=cyan!7] (1.5,62.5) rectangle (57.9,35.5);
\node[font=\scriptsize\bfseries, anchor=north west] at (1,62.5) {Database state $D$};
\node[obj=blue!65!black] (cO) at (25,55) {Customer \oC{C1001}};
\node[obj=teal!70!black] (lO) at (10,47) {Line \oL{L1004}};
\node[obj=orange!85!black] (bO) at (38,47) {Bill \oB{B7}};
\node[val] (sO) at (10,40) {\oV{Suspended}};
\node[val] (oO) at (38,40) {\oV{Overdue}};
\draw[->] (cO) -- node[rlab, pos=0.55, left=0.5pt, xshift=2.0mm] {\cd{OwnsLine(\oC{c},\oL{l})}} (lO);
\draw[->] (cO) -- node[rlab, pos=0.55, right=0.5pt] {\cd{OwnsBill(\oC{c},\oB{b})}} (bO);
\draw[->] (lO.south) -- node[rlab, pos=0.5, right=0.5pt] {\cd{LineStatus(\oL{l},\oV{s})}} (sO.north);
\draw[->] (bO.south) -- node[rlab, pos=0.5, right=0.5pt] {\cd{BillStatus(\oB{b},\oV{s})}} (oO.north);
\coordinate (dbse) at (57.9,35.5);

\node[card=orange!8, text width=40mm, minimum height=27mm] (tool) at (58.93,62.5)
 {\textbf{Tool specifications} (15 tools)\\[1pt]
  \sub{38.5mm}{\cd{resume\_line(\oC{c}, \oL{l})}\\
  \klab{blue!60!black}{requires} \cd{ OwnsLine(\oC{c},\oL{l})}\\
  \hspace*{3mm}\cd{$\wedge$ LineStatus(\oL{l},\oV{Suspended})}\\
  \klab{green!45!black}{effect} \cd{LineStatus(\oL{l}) := \oV{Active}}}\\[1pt]
  \sub{38.5mm}{\cd{send\_payment(\oC{c}, \oB{b})}\\
  \klab{blue!60!black}{requires} \cd{ OwnsBill(\oC{c},\oB{b})}\\
  \klab{green!45!black}{effect} \cd{BillStatus(\oB{b}) := \oV{Paid}}}\\[0pt]
  \cd{\ldots}};

\node[card=violet!7, text width=35mm, minimum height=27mm] (pol) at (101.5,62.5)
 {\textbf{Standing requirement}\\[4.5pt]
  \emph{``No customer with an overdue bill can have an active phone line.''}\\[1pt]
  \sub{32.5mm}{$\psi\;=$ \cd{$\forall$c,l.\ (OwnsLine(\oC{c},\oL{l})}\\
  \hspace*{1mm}\cd{$\wedge$ LineStatus(\oL{l},\oV{Active}))}\\
  \hspace*{0mm}\cd{$\rightarrow$ $\neg\exists$b.\ (OwnsBill(\oC{c},\oB{b})}\\
  \hspace*{1mm}\cd{$\wedge$ BillStatus(\oB{b},\oV{Overdue}))}}};

\begin{scope}[on background layer]
\node[zone=blue!3, fit={(t1)(pol)(tool)(dbse)(1.5,66)(137.9,66)}] (z1) {};
\end{scope}
\coordinate (r2) at ($(z1.south west)+(1.5,-3)$);
\coordinate (bot) at ($(r2)+(0,-32.52)$);
\node[ztitle] (t2) at ($(r2)+(1.5,0)$) {One decision at $D$: the state each enabled call leads to};
\node[draw, circle, fill=purple!12, minimum size=7.5mm, font=\tiny\bfseries, align=center] (agent) at ($(r2)+(5.8,-16)$) {LLM\\agent};
\node[chip] (c2) at ($(r2)+(28.75,-7)$)  {\cd{send\_payment(\oC{C1001},\oB{B7})}};
\node[chip] (c0) at ($(r2)+(28.75,-16)$) {\cd{get\_customer(\oC{C1001})}};
\node[chip] (c1) at ($(r2)+(28.75,-25)$) {\cd{resume\_line(\oC{C1001},\oL{L1004})}};
\node[res=green!12] (D2) at ($(r2)+(47,-7)$)  {\cd{LineStatus(\oL{L1004},\oV{Suspended})}\\\cd{BillStatus(\oB{B7},\oV{Paid})}};
\node[res=green!12] (D0) at ($(r2)+(47,-16)$) {\cd{LineStatus(\oL{L1004},\oV{Suspended})}\\\cd{BillStatus(\oB{B7},\oV{Overdue})}};
\node[res=red!12]   (D1) at ($(r2)+(47,-25)$) {\cd{LineStatus(\oL{L1004},\oV{Active})}\\\cd{BillStatus(\oB{B7},\oV{Overdue})}};
\draw[->] (agent.east) -- (c2.west); \draw[->] (agent.east) -- (c0.west); \draw[->] (agent.east) -- (c1.west);
\draw[->] (c2) -- (D2); \draw[->] (c0) -- (D0); \draw[->] (c1) -- (D1);
\node[ok] at (D2.east) {\checkmark};
\node[ok] at (D0.east) {\checkmark};
\node[no] (x1) at (D1.east) {$\times$};
\begin{scope}[on background layer]
\node[zone=orange!3, inner xsep=0.45mm, inner ysep=1.5mm, fit={(t2)(agent)(c2)(c1)(D2)(D1)(x1)(r2)($(bot)+(0,-0.21)$)($(r2)+(-1.05,0)$)}] (z2) {};
\end{scope}
\node[ztitle] (t3) at ($(r2)+(86.95,0)$) {What may remain available at $D$};
\node[anchor=north west, inner sep=0pt] (tab) at ($(t3.south west)+(0,-1.2)$) {\begin{tabular}{@{}l@{\hskip 5pt}c@{\hskip 6pt}c@{}}
 & {\tiny\textbf{\shortstack{enabled\\($\in\Gamma_c$)}}} & {\tiny\textbf{\shortstack{allowed\\ \strut}}}\\[-1pt]
\cd{get\_customer(\oC{C1001})} & \checkmark & \checkmark\\[-2pt]
\cd{send\_payment(\oC{C1001},\oB{B7})} & \checkmark & \checkmark\\[-2pt]
\cd{resume\_line(\oC{C1001},\oL{L1004})} & \checkmark & $\times$\\[-2pt]
\cd{suspend\_line(\oC{C1001},\oL{L1004})} & $\times$ & $-$\\
\end{tabular}};
\node[draw=orange!70!black, rounded corners=1.5pt, fill=yellow!15, inner sep=2pt, align=left, text width=47mm, font=\tiny, anchor=north west] (der) at ($(tab.south west)+(0,-1.8)$)
 {\textbf{Synthesized guard for \cd{resume\_line(\oC{c},\oL{l})}}\\
  \cd{OwnsLine(\oC{c},\oL{l}) $\wedge$ LineStatus(\oL{l},\oV{Suspended})}\\
  \cd{\textcolor{red!70!black}{$\wedge$ $\neg\exists$b.\ (OwnsBill(\oC{c},\oB{b})}}\\
  \hspace*{7mm}\cd{\textcolor{red!70!black}{$\wedge$ BillStatus(\oB{b},\oV{Overdue}))}}};
\begin{scope}[on background layer]
\node[zone=green!3, inner xsep=0.45mm, inner ysep=1.5mm, fit={(t3)(tab)(der)($(r2)+(137.667,0)$)($(bot)+(134.17,0)$)}] (z3) {};
\end{scope}
\end{tikzpicture}}}
\caption{\FigOneCap}
\label{fig:gap}
\end{figure}

In this work, we show that a safety requirement over relational application
data can be enforced by restricting the tool calls offered to the agent without overblocking, and
develop two procedures for synthesizing those restrictions automatically. We
formulate the problem directly from the process description: a first-order
safety requirement, initial states, the tool specifications,
and any environment changes to the data.
From these inputs, we define the synthesis target as the maximally permissive
shield, namely the set of grounded calls that may remain available in each state
while guaranteeing that every execution preserves the requirement. We leave the
agent unspecified, making the guarantee hold regardless of its behaviour. We provide the safety-game fixed point characterization of this shield, show that the synthesis problem is undecidable and then develop two synthesis routes. First, we give a sound procedure that propagates the requirement symbolically through the tool specifications at each fixed-point iteration.
Second, we identify a class of systems in which the reachable safe states have
bounded size, show that
synthesis is decidable, and give a sound and complete procedure that iterates the fixed-point over an exact finite abstraction of the system.

We implement both procedures in \texttt{RelShield}, a sound synthesis
framework that is complete for the bounded class when supplied with a valid
boundedness certificate. We evaluate \texttt{RelShield} on benchmark-derived
environments with relational state from $\tau^2$-bench~\citep{barres2025tau2bench},
AppWorld~\citep{trivedi2024appworld}, and
WorkBench~\citep{styles2024workbench}. Under a fixed budget,
\texttt{RelShield} successfully synthesizes the maximally permissive shield for 97.6\% of instances, with both synthesis procedures contributing. For 40.0\% of solved instances, \texttt{RelShield} proves that no additional shield restrictions are needed, certifying that the environment itself enforces compliance.
For the remaining instances, we find that
the synthesized shield coincides with the one-step check. We then introduce
variants of the same environments and find that small changes in uncontrollable
dynamics can require safety-continuation reasoning.
Finally, we compare \texttt{RelShield} against an LLM baseline and
find that the baseline fails to
match the synthesized shields on more than a quarter of instances, often by unnecessarily
blocking safe calls.
Overall, we make the following contributions.
\begin{enumerate}
\item We formalize maximally permissive shielding for tool-using agents over relational application data, and we provide its safety-game fixed point characterization.

\item We prove that shield synthesis in this setting is undecidable in general, and provide a sound synthesis method that solves the fixed point symbolically. We then identify a class of bounded systems for which the problem becomes decidable and develop a sound and complete procedure that solves the fixed point extensionally over an exact finite abstraction while preserving the valid tool calls.
\item We implement both procedures in \texttt{RelShield} as a sound synthesis framework that is complete for the bounded class when supplied with a valid boundedness certificate.
\item We evaluate \texttt{RelShield} experimentally on instances constructed from $\tau^2$-bench,
AppWorld, and
WorkBench. Our results demonstrate that the framework successfully synthesizes shields across varied deployment dynamics and can formally certify when an environment satisfies safety requirements natively. We show that frontier language models fail to match the certified shields on more than a quarter of instances.
\end{enumerate}

\section{Related work}
\label{sec:related}
\textbf{Guardrails.}
A guardrail decides, when the agent proposes a tool call, whether the call may
execute~\citep{deng2025agentthreats,yu2025trustworthyagents}. Existing
guardrails differ in what information about the application is available to
that decision. Some operate primarily on the proposed call and its
arguments~\citep{shi2025progent,debenedetti2026camel}. Others additionally use
the call history~\citep{kamath2025agentc}, or predicates and rules over selected
application state~\citep{wang2026agentspec,palumbo2026forge}. Such rules or
checks may themselves be derived from user requests, policies, or past
interactions~\citep{xiang2025guardagent,chen2025shieldagent,luo2025agrail},
or learned from execution data~\citep{mou2026toolsafe,li2026toolshield,
wang2026probguard}. What these methods
can enforce therefore depends on the richness of the representation exposed to the guardrail.
Deriving operational restrictions from higher-level process requirements with
provable compliance has been identified as an open problem in
agentic business processes~\citep{calvanese2026apm,
acitelli2025framedautonomy}.

\textbf{Relational data management.}
Data-management literature provides relevant foundations for our work.
Integrity checking~\citep{qian1987reformulation,benedikt2004onguard} and transaction
safety~\citep{benedikt1998verifiable} derive or simplify checks that database
updates preserve specified constraints.
Other work encodes database changes as constraint problems to compute updates
satisfying requirements~\citep{meliou2012tiresias} or correct erroneous
updates~\citep{wang2017qfix}.
These methods address updates and transactions rather than control of the
process using them.
Our formulation follows the data-aware process tradition, which studies
higher-level processes over relational state~\citep{calvanese2013foundations}.
Verification frameworks analyse a specified process over relational
data~\citep{hariri2013dcds,belardinelli2014verification,calvanese2020smt}.
Recent work extends this analysis to systems with fixed LLM agents~\citep{stead2026}.
However, the guardrails we study preserve safety without relying on a fixed
agent policy or task.

\textbf{Shielding.}
Shielding provides the formal background for some prior agent guardrails and
for our work. A shield is
synthesized from a safety specification and a model of the system so that
unsafe actions can be withheld at runtime
~\citep{bloem2015shield,koenighofer2017shield}; in its preemptive form, it
restricts the actions available before the controller
chooses~\citep{alshiekh2018safe}. Classical constructions compute the states
from which safety can always be maintained and retain the actions that stay
within them, yielding the least restrictive safe behavior
~\citep{ramadge1987supervisory,bernet2002permissive}. Later work extends this
objective to richer symbolic and infinite-state
representations~\citep{rodriguez2025ltlt,shi2025aegis,samuel2021gensys}.
First-order safety games and data-aware controller synthesis go further by
reasoning over first-order or relational state and parameterized
actions~\citep{seidl2020fosafety,degiacomo2022manufacturing,
deleoni2020strategy,hofmann2025ltlf}. Our setting keeps the maximally permissive objective,
but the agent's actions are the tool calls grounded in the objects of the
current relational database. The set of available calls therefore changes from
state to state and grows as objects are created, and each call has a set of
possible outcomes chosen by the environment, which may be infinite.

\textbf{Tool-using Agent Environments.}
We focus on stateful agent benchmarks relevant to the requirements studied
in this work. In $\tau$-bench, task success and policy compliance are distinct and
evaluation depends on the resulting database
state~\citep{yao2024taubench,barres2025tau2bench}; AppWorld, WorkBench,
Robotouille, and the function-calling leaderboard likewise evaluate the state
left by agent actions~\citep{trivedi2024appworld,styles2024workbench,
gonzalezpumariega2025robotouille,patil2025bfcl}. These environments therefore
support requirements over application data, but do not provide the set of
calls such a requirement permits in each state. Safety benchmarks instead
label actions or trajectories against a supplied
policy~\citep{levy2026stwebagentbench,luo2025agentauditor,
vijayvargiya2026openagentsafety,ruan2024toolemu}, while guardrail evaluations
typically measure permissiveness indirectly through task
utility~\citep{debenedetti2024agentdojo,andriushchenko2025agentharm}. Neither provides the tools to directly evaluate the maximally permissive shield synthesis problem natively.

\section{Maximally Permissive Shield for Relational Environments}
\label{sec:theory}
\textbf{Environment model.}
We model the application state as a relational database~\citep{abiteboul1995foundations}. Throughout execution, starting from a set of
possible initial states, the agent's tool calls and uncontrollable actions update the underlying database state. Leaving the agent unspecified makes guarantees hold for any actor.
Figure~\ref{fig:gap} illustrates the environment and requirement at a
decision point, and Appendix~\ref{app:formal-model} gives their full
semantics.

\textbf{State and requirement.}
Following STEAD~\citep{stead2026}, objects belong to a finite set of sorts,
each with a possibly infinite universe, and a relational schema $\Sigma$ fixes
the sorts of each relation's arguments. A state $D$ assigns to each relation
symbol of $\Sigma$ a finite set of tuples of the appropriate sorts, and we
write $\adom(D)$ for its active domain, the objects occurring in these tuples.
In Figure~\ref{fig:gap}, $D$ contains a
customer \texttt{C1001} that owns a suspended line with an overdue bill.

We use first-order logic with active-domain
semantics, writing $D\models\varphi$ when a
first-order formula $\varphi$ holds in $D$, with quantifiers ranging over
the objects of $\adom(D)$ of the appropriate sort.
The requirement is a closed first-order sentence $\psi$ over the same
relational schema (Figure~\ref{fig:gap}, upper-right block). We write
$Q_\psi=\{D:D\models\psi\}$
for the states that satisfy it. We focus on state invariants, such as
integrity constraints~\citep{bailis2014coordination}, expressible in this language.

\textbf{Calls and transitions.}
The agent acts through a finite set of tools with typed parameters, such as
\texttt{resume\_line(c,l)} in Figure~\ref{fig:gap}. Binding these parameters
to objects of the current state yields a \emph{grounded call}. We write
$\Gamma_c(D)$ for the calls enabled at $D$, which is finite because their
arguments must occur in $\adom(D)$. The ``enabled'' column of
Figure~\ref{fig:gap} records membership in $\Gamma_c(D)$:
\texttt{resume\_line(C1001,L1004)} is enabled although allowing it would
violate the requirement.

Executing an enabled call $m$ updates the state to one of its possible
successors $\tau(D,m)\neq\varnothing$, so tool execution may be
nondeterministic. The middle panel of Figure~\ref{fig:gap} connects each
enabled call to the facts of its successor state. Tool specifications such as
those in Figure~\ref{fig:gap} are one way to define $\Gamma_c$ and
$\tau$. They establish that a call is enabled when its precondition holds, and its effect defines
the update. Section~\ref{sec:relshield} states the higher-level assumptions each synthesis procedure makes on these specifications.

The state may also be updated independently of the agent's calls, for
example by an external service, a database production
rule~\citep{aiken1992production}, an asynchronous event, or a user directly
modifying application data. We model these changes as uncontrollable actions,
collect those enabled at $D$ in $\Gamma_u(D)$, and use the same $\tau(D,m)$
notation for their possible successors. Unlike the calls in $\Gamma_c(D)$,
these actions cannot be blocked by the shield.

Finally, let $I$ be a nonempty set of initial states. We model the environment as a tuple
\begin{equation}
\mathcal E
=
\langle I,\Gamma_c,\Gamma_u,\tau\rangle .
\label{eq:deployment}
\end{equation}
Together with the requirement $\psi$, it defines a shield-synthesis instance.
Figure~\ref{fig:gap} shows $D$, $\psi$, $\Gamma_c(D)$, and $\tau$ for one
decision point.

\textbf{Shielding.}
\label{sec:shield}
A \emph{shield} is a state-dependent mapping $S$ with
$S(D)\subseteq\Gamma_c(D)$. Starting from $D_0\in I$, an execution may proceed either
through a call in $S(D)$ selected by the agent or through an uncontrollable
action in $\Gamma_u(D)$. Let $\Reach_S(I)$ denote the states reachable under
these choices. We say that $S$ \emph{enforces} the requirement when
$\Reach_S(I)\subseteq Q_\psi$.

We call $S$ \emph{deadlock-free} when $S(D)\neq\varnothing$ at every
$D\in\Reach_S(I)$ for which $\Gamma_c(D)\neq\varnothing$, and \emph{correct}
when it enforces the requirement and is deadlock-free. Deadlock freedom rules
out satisfying the requirement by blocking every controllable call at a state
where the environment enables one.

\textbf{Maximally Permissive Shield:} We define a correct shield $S$ as
\emph{maximally permissive} if, for every correct shield $S'$ and every
$D\in\Reach_{S'}(I)$,
$
S'(D)\subseteq S(D)$. To characterize it, we start from a candidate set of
states $X$ and define
\[
F_\psi(X)=
\{D\in Q_\psi :
(\Gamma_c(D)=\emptyset \lor
 \exists a\in\Gamma_c(D).\ \tau(D,a)\subseteq X)
\land
\forall u\in\Gamma_u(D).\ \tau(D,u)\subseteq X
\}.
\]

Thus, $F_\psi(X)$ contains exactly those states satisfying $\psi$ from which
every uncontrollable transition remains in $X$ and, whenever controllable
calls are enabled, at least one such call has all of its outcomes in $X$. The operator $F_\psi$ is monotone, so it has a greatest fixed point. Define
the \emph{winning region} $W$ and the shield $S^\star$ by
\begin{equation}
W=\nu X.\,F_\psi(X),
\qquad
S^\star(D)
=
\{\,a\in\Gamma_c(D):\tau(D,a)\subseteq W\,\}.
\label{eq:exact-interface}
\end{equation}

\begin{theorem}[Maximally Permissive Shield]
\label{thm:exact-interface}
Given an environment $\mathcal E$ and requirement $\psi$, a correct shield
exists exactly when $I\subseteq W$. In that case, $S^\star$ is correct and
maximally permissive, and every correct shield $S$ satisfies
$S(D)\subseteq S^\star(D)$ for every $D\in\Reach_S(I)$.
Moreover, a shield $S$ is correct and maximally permissive exactly when
$S(D)=S^\star(D)$ for every $D\in\Reach_{S^\star}(I)$.
\end{theorem}

The theorem follows from the greatest-fixed-point property. The states
reachable under any correct shield form a post-fixed point of $F_\psi$ and
therefore lie in $W$. Appendix~\ref{app:maximally-permissive-shield-proof} gives the full proof and shows
that allowing the shield to depend on execution history does not permit any
additional calls. The construction of $W$ and $S^\star$ does not depend on $I$. The initial
states determine whether a correct shield exists and which part of $S^\star$
can affect execution. For a fixed instance, synthesis therefore only needs to
recover $S^\star$ on $\Reach_{S^\star}(I)$.

Finally, to distinguish the future viability reasoning of $S^\star$, we introduce the \emph{one-step shield}:
\begin{equation}
S_1(D)
=
\{\,a\in\Gamma_c(D):\tau(D,a)\subseteq Q_\psi\,\}.
\label{eq:one-step-interface}
\end{equation}
Since $W\subseteq Q_\psi$, for every state $D$ we have
$S^\star(D)\subseteq S_1(D)\subseteq\Gamma_c(D).$
The one-step shield checks, before each call, that every possible update it
performs preserves $\psi$, while
$S^\star$ may additionally remove calls that preserve $\psi$ now but lose
future enforceability.

For a variant of Figure~\ref{fig:gap}, consider a customer with a suspended
line, a past-due issued bill, and no overdue bill. Resuming the line preserves
$\psi$, so the call is in $S_1(D)$. Now suppose that an uncontrollable action
can mark such a bill as overdue. Once the line is active, this action violates
$\psi$. Resuming therefore leads outside $W$, and $S^\star$ excludes the call.
Section~\ref{sec:exp-extensions} evaluates this case.

Given $\mathcal E$ and $\psi$, the \emph{shield synthesis problem}
is to decide whether a correct shield exists and, if so, compute $S^\star$
on $\Reach_{S^\star}(I)$. Section~\ref{sec:relshield} develops two approaches:
sound symbolic synthesis and a sound and complete procedure that leverages further
structural assumptions on the system.

\section{Shield Synthesis}
\label{sec:relshield}
The previous section characterizes the maximally permissive shield
$S^\star$ on the theoretical level. In this section, we focus on computing it from  the environment and requirement. We first show that this problem
is undecidable in general.

\begin{theorem}[Undecidability]
\label{thm:undecidability}
Given a finitely specified environment $\mathcal E$, a requirement $\psi$, a
state $D_0$, and a controllable call $a\in\Gamma_c(D_0)$, deciding whether
$
a\in S^\star(D_0)
$
is undecidable.
\end{theorem}
Since any procedure computing $S^\star$ would decide this membership question,
the theorem shows that the synthesis problem is undecidable as well.
Appendix~\ref{app:undecidability} proves the result by reduction from safety
verification of relational data-centric systems over infinite data
domains~\citep{hariri2013dcds}, showing that the source of undecidability is the unbounded relational data itself.

In the rest of this section we develop two synthesis procedures. Each procedure starts from assumptions on how $\Gamma_c$, $\Gamma_u$ and
$\tau$ are specified. Closely related assumptions are standard in the reasoning-about-actions and
data-aware process literatures~\citep{reiter2001knowledge,calvanese2013foundations}.
Section ~\ref{sec:theory} describes how \texttt{RelShield} instantiates these assumptions using first-order relational tool specifications with functional relational effects.

\subsection{Symbolic Synthesis}
\label{sec:symbolic}

\textbf{Representation Assumptions.} For this procedure, we assume the following properties for the tool specifications, which are then formalized in Appendix~\ref{app:regressable-tools}. For every grounding $a(\bar u)$, we require
\[
\begin{aligned}
D\models\Pre_a(\bar u)
&\Longleftrightarrow
a(\bar u)\in\Gamma_i(D),\\
D\models\WP_a(\varphi)(\bar u)
&\Longleftrightarrow
\forall D'\in\tau(D,a(\bar u)).\ D'\models\varphi ,
\end{aligned}
\]
where $i=c$ for controllable schemas and $i=u$ for uncontrollable schemas.

\textbf{Symbolic Fixed-point:} Because even $Q_\psi$ may contain infinitely many relational states, explicit
state enumeration is unavailable in general. We instead represent the
descending fixed-point sequence
$X_0=Q_\psi,
X_{k+1}=F_\psi(X_k)$
symbolically by first-order formulas $\varphi_k$.
Let $\varphi_0=\psi$. For a controllable tool schema $a$, define
$G_a^k(\bar x)
=
\Pre_a(\bar x)\land\WP_a(\varphi_k)(\bar x).$
The satisfying groundings of $G_a^k$ are exactly the enabled calls of $a$
whose outcomes all remain in $X_k$. In particular, $G_a^0$ defines the calls
retained by the one-step check $S_1$. In Figure~\ref{fig:gap},
$G^0_{\mathtt{resume\_line}}$ is the synthesized guard that blocks
\texttt{resume\_line} when the customer has an overdue bill.

Let
$\mathsf{None}_c
=
\bigwedge_{a\in\mathcal A_c}
\forall\bar x.\,\neg\Pre_a(\bar x)$
denote that no controllable call is enabled, with each argument quantified
over the active domain of its sort. One symbolic application of $F_\psi$ is
then
\begin{equation}
\varphi_{k+1}
=
\psi
\land
\underbrace{
\Bigl(
\mathsf{None}_c
\;\lor\;
\bigvee_{a\in\mathcal A_c}
\exists\bar x.\,G_a^k(\bar x)
\Bigr)
}_{\text{the agent can act safely for another step}}
\land
\underbrace{
\bigwedge_{u\in\mathcal A_u}
\forall\bar y.\,
\Bigl(
\Pre_u(\bar y)
\rightarrow
\WP_u(\varphi_k)(\bar y)
\Bigr)
}_{\text{every enabled uncontrollable action remains in $X_k$}} .
\label{eq:symbolic-iteration}
\end{equation}
Equation~\ref{eq:symbolic-iteration} is exactly the operator $F_\psi$
evaluated on a first-order representation of $X_k$ rather than on an explicit
set of states.

\begin{theorem}[Exact Symbolic Synthesis]
\label{thm:symbolic}
Every $\varphi_k$ is effectively constructible and satisfies
$X_k=\{D:D\models\varphi_k\}$.
If $\varphi_k\equiv\varphi_{k+1}$ for some $k$, then $X_k=W$, and
$G_a^k$ defines $S^\star$ for every
$a\in\mathcal A_c$.
\end{theorem}

\begin{proof}[Proof sketch]
We prove inductively that $D\models\varphi_k$ iff $D\in X_k$.
The base case is $\varphi_0=\psi$. For the step, $\Pre_a$ characterizes
which calls are enabled, while $\WP_a(\varphi_k)$ holds exactly when all
outcomes of a call belong to $X_k$. Thus the existential controllable and
universal uncontrollable clauses of \eqref{eq:symbolic-iteration} express
$F_\psi(X_k)$ exactly. Because preconditions and weakest preconditions are
effectively constructible from the relational tool specifications, this also
constructs each first-order iterate without enumerating states. If $\varphi_k\equiv\varphi_{k+1}$, then $X_k$
is a fixed point. As the descending iterates start at $Q_\psi$ and contain
the greatest fixed point $W$, we obtain $X_k=W$. The guards $G_a^k$ therefore
define $S^\star$ (Appendix~\ref{app:symbolic-synthesis}).
\end{proof}
Since first-order equivalence is undecidable in general, this procedure is
sound but incomplete. The next approach recovers completeness for a class of
bounded instances.

\subsection{Complete Synthesis}
\label{sec:finite}

\textbf{Representation Assumptions.} For this procedure, we require the relational dynamics to be invariant under
renaming of object identifiers. Let $C$ contain the constants fixed by the
relational specification. We adopt the $C$-isomorphism convention of
STEAD~\citep{stead2026}: two states are
\emph{$C$-isomorphic}, written $D\simeq_C\bar D$, if they differ only by a
sort-preserving renaming of identifiers outside $C$. We require such renamings
to preserve the controllable and uncontrollable enabled calls and the possible
outcomes of each grounded call. We, however, do not require the
identifiers occurring in the initial states to belong to $C$. The formal conditions are given in Appendix~\ref{app:finite-synthesis}.

\textbf{Restricted Fixed-point. } The symbolic procedure targets $S^\star$ over the full state space. For a fixed
instance, however, Theorem~\ref{thm:exact-interface} shows that synthesis only
needs $S^\star$ on $\Reach_{S^\star}(I)$. Since this set depends on the unknown
shield, we instead consider the states reachable from $I$ under $\Gamma_c$ while remaining in $Q_\psi$. We call this the
\emph{safe reachable set} and denote it by $\mathcal R_\psi(I)$.

If a correct shield exists, then
$
\Reach_{S^\star}(I)
\subseteq
\mathcal R_\psi(I)
\subseteq
\Reach_{\Gamma_c}(I).
$
Moreover, $\mathcal R_\psi(I)$ is closed under successors that
remain in $Q_\psi$, so the winning-region computation can be restricted to it:
\begin{equation}
W_{\mathcal R}
=
\nu X.\bigl(\mathcal R_\psi(I)\cap F_\psi(X)\bigr)
=
W\cap\mathcal R_\psi(I).
\label{eq:restricted-winning}
\end{equation}
Hence using $W_{\mathcal R}$ in place of $W$ is enough to recover $S^\star$ on
$\Reach_{S^\star}(I)$ (Appendix~\ref{app:finite-synthesis}).

\textbf{Finite Abstraction.} Suppose the safe reachable states contain only finitely many active
values of each sort, up to renaming, and each action introduces only finitely
many fresh values in one step.  We will show that, when $R_\psi(I)$ is bounded in
size, a finite universe can contain a
$C$-isomorphic representative of every relevant state and successor. This allows us to solve the restricted fixed point over a finite abstraction and recover the original one and its corresponding $S^*$ exactly.

\begin{theorem}[Finite Abstraction]
\label{thm:finite}
Assume that for every sort $S$ there exists a corresponding finite bound $n_S$ such that
$\left|(\adom(D)\setminus C)\cap U_S\right|\leq n_S$ for every
$D\in\mathcal R_\psi(I)$. Let $f_S$ be the maximum number of fresh
sort-$S$ objects that any single action may create, and let
$\mathcal E_f$ be the same environment interpreted over finite universes
$U_S^f$ satisfying
$|U_S^f|\geq |C\cap U_S|+n_S+f_S$ for every sort $S$, with
$C$-isomorphic representatives of the initial states.

Then, the safe reachable set under $\mathcal E_f$ is finite, and every
$D\in\mathcal R_\psi(I)$ has a $C$-isomorphic representative
$\bar D$ in that set. Let $\bar W$ and $\bar S^\star$ be obtained by solving
\eqref{eq:restricted-winning} over $\mathcal E_f$. For every such pair and
every witnessing isomorphism $\gamma$, we have
\[
D\in W
\Longleftrightarrow
\bar D\in\bar W,
\qquad
\gamma\bigl(S^\star(D)\bigr)
=
\bar S^\star(\bar D).
\]
\end{theorem}

\begin{proof}[Proof sketch]
For $D\simeq_C\bar D$, at least $f_S$ sort-$S$ identifiers lie in
$U_S^f\setminus(\adom(\bar D)\cup C)$, meaning that they occur neither in
$\bar D$ nor among the fixed constants. Each new sort-$S$ identifier in a
successor $D'$ can be matched with a distinct one of these while keeping
the mapping on $D$ unchanged. By $C$-equivariance and tool uniformity,
enabled calls and their outcomes correspond in both directions. Repeating
this step along safe paths gives a finite representative for every
$D\in\mathcal R_\psi(I)$.

Let $F_{\mathcal R}(X)=\mathcal R_\psi(I)\cap F_\psi(X)$, as in
\eqref{eq:restricted-winning}. The one-step correspondence preserves the
controllable and uncontrollable conditions of $F_{\mathcal R}$ and its finite
counterpart. Let $Y$ contain the states in $\mathcal R_\psi(I)$ that are
$C$-isomorphic to some state in $\bar W$. Then
$Y\subseteq F_{\mathcal R}(Y)$, hence $Y\subseteq W_{\mathcal R}$.
Conversely, the finite representatives of states in $W_{\mathcal R}$ form a
post-fixed point of the finite operator and therefore lie in $\bar W$.
Thus the winning regions agree up to $C$-isomorphism. Since
$W_{\mathcal R}=W\cap\mathcal R_\psi(I)$, matching outcomes also implies that
$\tau(D,a)\subseteq W$ agrees with the corresponding finite condition.
Therefore both winning-region membership and the calls allowed by $S^\star$
are preserved (Appendix~\ref{app:finite-synthesis}).
\end{proof}
\subsection{RelShield}
\label{sec:RelShield}

\texttt{RelShield} applies the two synthesis procedures sequentially. It first attempts
symbolic synthesis, which can obtain a global shield independent of the initial states. If
stabilization is not certified within budget, it switches to the finite
procedure for the given initial states. The latter is complete once a valid
boundedness certificate is available, either supplied directly or proved
automatically. \texttt{RelShield} satisfies the representation assumptions above using standard first-order
relational tool specifications from data-aware literature
\citep{belardinelli2012abstraction}. For the
symbolic procedure, it uses the standard regression construction for functional
relational updates~\citep{calvanese2020smt}. Because our formulas use active-domain
semantics, regression additionally tracks the successor active domain when a call
creates or deletes objects. Appendix~\ref{app:first-order-regression} gives this
adaptation.

\textbf{Symbolic certification.}
\texttt{RelShield} runs the iteration of Section~\ref{sec:symbolic} and at each round
attempts to certify
$\varphi_k\equiv\varphi_{k+1}$. Since the sequence is descending, it is enough
to prove $\varphi_k\rightarrow\varphi_{k+1}$. At each step, it checks this implication with an SMT solver.
A successful proof is a stabilization certificate and,
by Theorem~\ref{thm:symbolic}, yields
$
G_a^\star(\bar x)
=
\Pre_a(\bar x)\land\WP_a(\varphi_k)(\bar x)
$
for every controllable tool schema $a$.

\textbf{Boundedness certification.}
If symbolic stabilization is not certified within budget, \texttt{RelShield} attempts
the finite procedure of Section~\ref{sec:finite}. This requires a valid bound
on the number of identifiers of each sort in $\mathcal R_\psi(I)$. \texttt{RelShield}
can search for such a certificate by expressing candidate cardinality bounds
as first-order formulas and querying the SMT solver to prove sufficient
invariance obligations. This search is incomplete because boundedness is
undecidable in general. A known bound may instead be supplied directly as an
invariant. When appropriate, a bound may also be included as an invariant in
the requirement itself. Appendix~\ref{app:RelShield} gives the corresponding
certificate encodings and proof obligations.

\textbf{Finite synthesis and deployment.}
Once boundedness is certified, \texttt{RelShield} chooses finite per-sort universes with
the sizes required by Theorem~\ref{thm:finite}. It explores from the initial
states using both controllable and uncontrollable actions, stopping expansion
at successors that violate $\psi$. Each explored state is canonicalized by
renaming identifiers outside $C$ into the chosen finite universes and selecting a fixed representative of its $C$-isomorphism class.
\texttt{RelShield} then evaluates \eqref{eq:restricted-winning} to convergence over
these states, obtaining $\bar W$ and the table
$\bar D\mapsto\bar S^\star(\bar D)$.

The same canonicalization is used at runtime. For a state $D$,
\texttt{RelShield} records a witness $\gamma$ mapping to its canonical
representative, queries the solved table, and maps the allowed calls back:
\[
D
\xrightarrow{\ \gamma\ }
\bar D
\xrightarrow{\ \bar S^\star\ }
\bar S^\star(\bar D)
\xrightarrow{\ \gamma^{-1}\ }
S^\star(D).
\]
This mapping is correct by Theorem~\ref{thm:finite}. Finally, after either procedure synthesizes $S^\star$, \texttt{RelShield} checks whether
it agrees with the one-step shield $S_1$ on the relevant synthesis scope. If
so, it emits the simpler guard
$\Pre_a\land\WP_a(\psi)$ and otherwise it retains the synthesized representation.

Thus, \texttt{RelShield} provides a novel offline framework for synthesizing
maximally permissive shields for tool-using agents. The two procedures that
form its backbone come with correctness guarantees, together with a
completeness guarantee when the system is proved bounded. In the following
section, we evaluate a concrete \texttt{RelShield} implementation
\textit{experimentally} over relational instances constructed from three established tool-using agentic benchmarks,
to understand what
maximally permissive shields look like in such deployments and to learn from
the synthesis limitations where future research should focus.

\section{Experimental Evaluation}
\label{sec:experiments}
In this section, we evaluate a \texttt{RelShield} implementation \footnote{The artifact and results are available at \url{https://github.com/alejandro-mercado/relshield-codebase}.} with a fixed resource budget on instances constructed from three tool-using agentic benchmarks with relational states. On instances where it produces a result, we use the shield to study what type of safety reasoning these benchmarks require. However, prior work does not address our specific setting and the benchmarks do not provide ground-truth shields to compare with. Thus, we build an LLM baseline to study how difficult it is to derive these maximally permissive shields from the environment specification.

\subsection{Setup}
\label{sec:setup}

Many tool-using agent benchmarks expose the kind of relational application
state that motivates our setting. However, they are designed primarily to
evaluate task success or tool-use trajectories and do not directly provide the
formal environment models needed to synthesize shields over operational data.
We therefore construct relational environments from three complementary
benchmarks. $\tau^2$-bench provides relational customer-service workflows
together with business policies written in natural language, from which we
formalize requirements for its Telecom, Airline, and Banking
domains~\citep{barres2025tau2bench}. WorkBench provides office applications
backed by relational tables and tool APIs, and we derive requirements from
constraints exposed by its schemas and implementation~\citep{styles2024workbench}.
AppWorld provides SQL-backed applications with relations among objects and
stateful object lifecycles, and we derive requirements from constraints
expressed by its schemas and application endpoints~\citep{trivedi2024appworld}.

We model each environment using the relational semantics of
Section~\ref{sec:theory} and the first-order tool specifications of Section~\ref{sec:RelShield}.
For each benchmark, we retain the state needed to express the selected
requirements and determine the enabledness and effects of the modelled tools.
We compile those effects into relational transitions and select initial states
from the benchmark data. This construction yields 41 instances over 19
environments and 32 requirements. Appendix~\ref{app:population} gives the
modelled fragments with the tool-specifications, initial states and requirements.
Specification effort is quantified in Appendix~\ref{app:specification-effort}.

\newcommand{\NReliability}{40}
\newcommand{\NKindNone}{16}
\newcommand{\NKindOne}{24}

\newcommand{\LunaAllFive}{29}
\newcommand{\DsAllFive}{27}
\newcommand{\BothAllFive}{21}
\newcommand{\LunaOnlyAllFive}{8}
\newcommand{\DsOnlyAllFive}{6}

\newcommand{\DsNever}{3}

\newcommand{\LunaCurve}{(1,92.0) (2,86.0) (3,81.0) (4,76.5) (5,72.5)}
\newcommand{\DsCurve}{(1,87.5) (2,82.5) (3,77.5) (4,72.5) (5,67.5)}

\newcommand{\KindNone}{90.0 & 68.8 & 10.0 & -- & 78.8 & 68.8 & 20.0 & --}
\newcommand{\KindOne}{93.3 & 75.0 & 5.8 & 0.0 & 93.3 & 66.7 & 5.0 & 0.0}
\newcommand{\KindAll}{92.0 & 72.5 & 7.5 & 0.0 & 87.5 & 67.5 & 11.0 & 0.0}
\newcommand{\NExtOne}{2}
\newcommand{\NExtVia}{5}
\newcommand{\ExtOne}{100.0 & 100.0 & 0.0 & 0.0 & 100.0 & 100.0 & 0.0 & 0.0}
\newcommand{\ExtVia}{80.0 & 40.0 & 8.0 & 12.0 & 48.0 & 20.0 & 4.0 & 4.0}

\begin{table}[t]
\caption{\texttt{RelShield} synthesis results. The upper block is the main census on the benchmark environments with percentages taken over it. The last row reports the controlled extensions separately.}
\centering\small
\setlength{\tabcolsep}{4.5pt}
\begin{tabular}{@{}l rr @{\hspace{8pt}} rrr @{\hspace{8pt}} rrr@{}}
\toprule
 & & & \multicolumn{3}{c}{\texttt{RelShield}} & \multicolumn{3}{c}{Shield class} \\
\cmidrule(lr){4-6}\cmidrule(l){7-9}
Benchmark & Env. & Inst. & Symbolic & Finite & NC &
$\Sstar{=}\Gc$ & $\Sstar{=}\Sone$ & $\Sstar{\subsetneq}\Sone$ \\
\midrule
$\tau^2$-bench Telecom & 2 & 7  & 7  & 0 & 0 & 2  & 5 & 0 \\
$\tau^2$-bench Airline & 8 & 14 & 14 & 0 & 0 & 5 & 9 & 0 \\
$\tau^2$-bench Banking & 4 & 5  & 2 & 2 & 1 & 0  & 4 & 0 \\
AppWorld               & 2 & 7  & 7 & 0 & 0 & 6 & 1 & 0 \\
WorkBench              & 3 & 8  & 8 & 0 & 0 & 3  & 5 & 0 \\
\midrule
Total & 19 & 41 & 38 & 2 & 1 & 16 & 24 & 0 \\
Share & & & 92.7\% & 4.9\% & 2.4\% & 40.0\% & 60.0\% & 0.0\% \\
\midrule
Controlled extensions & 8 & 9 & 6 & 3 & 0 & 1 & 2 & 5 \\
\bottomrule
\end{tabular}
\label{tab:suite}
\end{table}

\subsection{Shield Synthesis}
\label{sec:exp-interfaces}

We run each instance once on a 64-core host with 251 GB of memory, allowing
six symbolic rounds with iterates of at most $2\times10^6$ formula nodes, a 30-second solver timeout, a 20,000-state cap for
the finite procedure, and one hour of wall clock. The symbolic phase receives at most 30 minutes, and the finite procedure uses the remaining time. To reduce formula growth and solver cost, the implementation simplifies iterates and decomposes stabilization checks into smaller SMT proof obligations. Table~\ref{tab:suite} presents the results
over the census.
Appendices~\ref{app:synthesis-runtime-costs} and~\ref{app:per-instance-costs} report aggregate and per-instance synthesis and runtime costs.

\textbf{Synthesis Results.}
\texttt{RelShield} successfully synthesizes \(S^\star\) for 97.6\% of the instances,
with 92.7\% solved through the symbolic procedure and 4.9\% through the finite
procedure. For 40.0\% of the solved instances, \texttt{RelShield}
proves that $S^\star=\Gamma_c$, certifying that the environment already preserves the safety
requirement from the supplied initial states without any additional
restriction, regardless of how an agent could choose among the available calls. In the remaining
60.0\% of solved instances, \texttt{RelShield} proves that
$S^\star=S_1$, showing that a one-step shield is sufficient to preserve the
requirement throughout execution. This allows \texttt{RelShield} to deploy
compact guards such as the one in Figure \ref{fig:gap}. Only the uncapped Banking card instance remains uncertified. Its symbolic iterates exceed the formula-size limit, and our boundedness templates cannot capture its requirement, so the complete procedure does not apply. For one extension, \texttt{RelShield} proves that no correct shield exists ($I\not\subseteq W$), so Table~\ref{tab:suite} lists shield classes for the other eight.

\textbf{Controlled extensions.}
\label{sec:exp-extensions}
None of the solved main-census instances requires restrictions beyond
$S_1$, so preserving safety in these benchmark-derived environments does not
demand reasoning about how a currently safe call affects future enforceability.
We therefore construct nine configurations by operationalizing suitable environment dynamics for Telecom and Banking (Table~\ref{tab:suite}; Appendix~\ref{app:extensions}).
In Telecom, we add an
uncontrollable transition under which a past-due issued bill can become
overdue, so resuming service can be safe immediately but expose a later
violation. In Banking, we introduce clock progression, so allocating the last
free dispute slot to a newer request can prevent an older request from meeting
its deadline. On these configurations, Table 1 shows that \texttt{RelShield} can successfully derive restrictions beyond
$S_1$ precisely when the added dynamics introduce future transitions that the agent cannot independently control.

\textbf{Ablation study.} An always-available state-preserving call, together with no uncontrollable action that can violate $\psi$, suffices for $S^\star=S_1$. These two conditions hold in 38 of the 41 census instances. \texttt{RelShield} does not assume them, but our benchmark results could depend on them. We therefore remove every state-preserving call from all 50 instances, so that none satisfies these conditions. \texttt{RelShield} still certifies 48 of 50 instances. In the main census, 33 shields need at most a one-step check, and one requires restrictions beyond $S_1$ (Appendix~\ref{app:state-preserving-ablation}).

\subsection{LLM Baselines}
\label{sec:exp-breadth}

\texttt{RelShield} successfully synthesizes $S^\star$ for 97.6\% of the evaluated instances.
Since every synthesized shield in the main census has a simple final form, we now focus on studying whether that is indeed the result of solving a simple problem, or a cheap operationalization of a previous harder reasoning step.
Since existing
benchmarks provide no ground-truth maximally permissive shields and there are
no established synthesis baselines, we use frontier LLMs to test whether these
synthesized shields can be reproduced reliably from the formal specification.

We evaluate \texttt{gpt-5.6-luna} and \texttt{deepseek-v4-pro} on the
\NReliability{} solved census instances. Each model receives the schema,
requirement, and full controllable and uncontrollable transition semantics, and
generates a Python program deciding whether a grounded call is allowed in a
given state. We evaluate these programs on fixed decision sets labelled by the $S^\star$
synthesized with \texttt{RelShield}. A mismatch therefore witnesses a concrete error, but
agreement on all decisions does not prove correctness.
We run five trials per model and report pass$^1$ and pass$^5$ as defined in
$\tau$-bench~\citep{yao2024taubench}, together with the direction of
mismatches. Appendix ~\ref{app:suites} provides the full details.

\begin{table}[t]
\caption{
LLM baseline results over five trials per model on the solved instances of Table~\ref{tab:suite}, grouped by shield class. All metrics are percentages, and comparisons with $S^\star$ are over the $5n$ generations.
}
\centering\footnotesize
\setlength{\tabcolsep}{4pt}
\begin{tabular}{@{}l r rrrr rrrr@{}}
\toprule
 & & \multicolumn{4}{c}{\texttt{gpt-5.6-luna}} &
 \multicolumn{4}{c}{\texttt{deepseek-v4-pro}} \\
\cmidrule(lr){3-6}\cmidrule(l){7-10}
Shield & $n$ & pass$^1$ & pass$^5$ & $\subsetneq S^*$ & $\not\subseteq S^*$ & pass$^1$ & pass$^5$ & $\subsetneq S^*$ & $\not\subseteq S^*$ \\
\midrule
$\Sstar{=}\Gc$   & \NKindNone & \KindNone \\
$\Sstar{=}\Sone$ & \NKindOne  & \KindOne \\
All              & \NReliability & \KindAll \\
\midrule
\multicolumn{10}{@{}l}{\emph{Controlled extensions}} \\
$\Sstar{=}\Sone$ & \NExtOne & \ExtOne \\
$\Sstar{\subsetneq}\Sone$ & \NExtVia & \ExtVia \\
\bottomrule
\end{tabular}
\label{tab:llm}
\end{table}

Neither baseline reproduces the reference decisions reliably across trials,
with pass$^5$ below three quarters overall. Among decision mismatches in the main
census, every one is an over-restriction, meaning that the generated program
blocks a call that $S^\star$ permits. Strikingly, even when \texttt{RelShield}
certifies that no additional restriction is needed, pass$^5$ is at most
68.8\%. Thus, even a simple final shield need not be straightforward to derive
from the environment specification. On the extensions requiring
$S^\star\subsetneq S_1$, pass$^5$ falls as low as 20.0\%, and some generated
programs instead admit calls that leave the winning region.

\section{Conclusions}
\label{sec:conclusion}
This work provides, to the best of our knowledge, the first formal framework for synthesizing maximally permissive shields for tool-using agents over relational operational data. Beyond its successful synthesis results, the formal guarantees provided by \texttt{RelShield} also allow it to serve as an auditing tool for agentic systems. For example, on the modelled fragments of the benchmarks we study, \texttt{RelShield} can prove when an environment already preserves a requirement natively, and our empirical evaluation shows that this case is common in the benchmarks we study. This way, developers could use \texttt{RelShield}'s certificate to avoid including the requirement in the agent's prompt, which could result in unnecessary conditioning. Furthermore, we observed that when shielding is needed, the benchmark instances required only immediate one-step checks rather than reasoning about future safety viability. Yet, we found that making explicit already-modelled environment dynamics is enough to make such reasoning necessary. This suggests that current benchmark dynamics may underexercise an important dimension of tool-agent safety.

An immediate direction for future work is to study whether this pattern extends to other domains, and if so, to design benchmarks with more complex relational dynamics that require such reasoning over time. Although our modelling assumptions naturally accommodate the relational structure of current domains, expanding the framework to richer state representations also remains an important direction. Improving the scalability of the synthesis procedures so that they terminate on a broader range of instances will further expand the practical applicability of the approach.

\newpage
\subsection*{AI use statement}
We used generative AI tools to assist with generating the relational models from the benchmarks codebases for the experimental evaluation, implementing and debugging the corresponding code, obtaining feedback on the methodology and presentation, polishing portions of the manuscript including the exposition of the appendix, polishing figures and identifying additional related work. The central problem formulation, theoretical claims, proofs, experimental design choices, interpretation of results, and final scientific conclusions are the authors' own. All AI-assisted improvements, including text and code artifacts, were reviewed, edited, and validated by the authors before inclusion. We take responsibility for the final content of this work, including all text, claims, code, data, figures, and artifacts produced with the aid of generative AI.

\bibliography{iclr2027_conference}
\bibliographystyle{iclr2027_conference}

\newpage
\appendix
\section*{Appendix}

\section{Supplement to ``Maximally Permissive Shield for Relational Environments''}
\label{app:maximally-permissive-shield}
\label{app:exact-interface}
This supplement gives the full typed semantics for the environment model used in
Section~\ref{sec:theory} and proves Theorem~\ref{thm:exact-interface}.

\theoremstyle{plain}
\newtheorem{applemma}{Lemma}[section]
\theoremstyle{definition}
\newtheorem{appdefinition}[applemma]{Definition}
\theoremstyle{plain}

\subsection{Environment Model}
\label{app:formal-model}

We work on the relational setting of
STEAD~\citep{stead2026}. The definitions below make explicit the adaptation
used by \texttt{RelShield}.

\begin{appdefinition}[Relational state space]
\label{def:app-state-space}
Let $\mathscr S$ be a finite set of sorts and
$U=\biguplus_{S\in\mathscr S}U_S$ a sorted universe.  A finite typed
relational schema with $k$ relations has the form
\[
\Sigma
=
\{R_i:S_{i,1}\times\cdots\times S_{i,r_i}\}_{i=1}^{k}.
\]
A $\Sigma$-state over $U$ is a map $D$ such that
\[
D(R_i)\in\mathcal P_{\mathrm{fin}}\!\left(
U_{S_{i,1}}\times\cdots\times U_{S_{i,r_i}}\right)
\qquad (1\le i\le k).
\]
Thus every state has a finite active domain, i.e., finitely many values occur
in its facts. We write $\mathcal D_\Sigma(U)$ for the set of all such states and define
\[
\adom_S(D)
=
U_S\cap\bigcup_{i=1}^{k}\bigcup_{\bar u\in D(R_i)}\{u_1,\ldots,u_{r_i}\},
\qquad
\adom(D)=\bigcup_{S\in\mathscr S}\adom_S(D).
\]

We assume that first-order formulas over $\Sigma$ are sorted and that constants
denote fixed elements of their respective $U_S$. Satisfaction
$D,\nu\models\varphi$ is otherwise the standard first-order satisfaction
relation, with each relation symbol $R$ interpreted by $D(R)$. Quantifiers use
active-domain semantics. In particular, for $x$ of sort $S$,
\[
D,\nu\models \exists x\,\varphi
\quad\Longleftrightarrow\quad
\exists u\in\adom_S(D)\;
D,\nu[x\mapsto u]\models\varphi.
\]
with the remaining satisfaction clauses as usual.  Let
$\mathsf{FO}_0(\Sigma)$ denote the closed formulas of this language.
\end{appdefinition}

 \paragraph{Grounded calls.}
Fix disjoint finite sets $\mathcal A_c$ and $\mathcal A_u$ of controllable tool
schemas and uncontrollable action schemas, respectively. Each schema has a
fixed sort signature $a:S_1\times\cdots\times S_r$. For
$\mathcal A\subseteq\mathcal A_c\cup\mathcal A_u$, let
\[
\mathsf{Tools}_{\mathcal A}(U)
=
\left\{
a(u_1,\ldots,u_r)
\;\middle|\;
a:S_1\times\cdots\times S_r\in\mathcal A,\;
u_i\in U_{S_i}
\right\}
\]
be the set of all well-sorted groundings of schemas in $\mathcal A$, and let
\[
\mathsf{Tools}_{\mathcal A}(D)
=
\left\{
a(u_1,\ldots,u_r)\in\mathsf{Tools}_{\mathcal A}(U)
\;\middle|\;
u_i\in\adom_{S_i}(D)
\right\}
\]
be those whose arguments occur in the current state.

\begin{appdefinition}[Relational environment]
\label{def:app-environment}
\label{def:app-deployment} A relational environment over
$(\Sigma,U,\mathcal A_c,\mathcal A_u)$ is a tuple
\[
\mathcal E=\langle I,\Gamma_c,\Gamma_u,\tau\rangle,
\]
where
\[
\varnothing\neq I\subseteq\mathcal D_\Sigma(U)
\]
is the set of possible initial states,
\[
\Gamma_c(D)\subseteq\mathsf{Tools}_{\mathcal A_c}(D),
\qquad
\Gamma_u(D)\subseteq\mathsf{Tools}_{\mathcal A_u}(D)
\]
are respectively the controllable calls and uncontrollable actions enabled at
each state $D\in\mathcal D_\Sigma(U)$, and
\[
\tau:
\left\{
(D,m)
\;\middle|\;
D\in\mathcal D_\Sigma(U),\;
m\in\Gamma_c(D)\cup\Gamma_u(D)
\right\}
\longrightarrow
2^{\mathcal D_\Sigma(U)}\setminus\{\varnothing\}
\]
assigns each enabled call or action a nonempty set of possible successor
states.
\end{appdefinition}

For an enabled call or action $m$, we write
\[
D\xrightarrow{m}D'
\quad\Longleftrightarrow\quad
D'\in\tau(D,m).
\]

A requirement is a sentence $\psi\in\mathsf{FO}_0(\Sigma)$, with
\[
Q_\psi=\{D\in\mathcal D_\Sigma(U):D\models\psi\}.
\]
An instance consists of an environment $\mathcal E$ together with a
requirement $\psi$.

A \emph{ shield} is a map
\[
S:\mathcal D_\Sigma(U)\to 2^{\mathsf{Tools}_{\mathcal A_c}(U)}
\qquad\text{with}\qquad
S(D)\subseteq\Gamma_c(D).
\]
It induces
\[
D\to_S D'
\quad\Longleftrightarrow\quad
\exists m\in S(D)\cup\Gamma_u(D).\; D'\in\tau(D,m),
\]
and $\Reach_S(I)$ is the least subset of $\mathcal D_\Sigma(U)$ containing
$I$ and closed under $\to_S$. The shield enforces $\psi$ when
$\Reach_S(I)\subseteq Q_\psi$. It is \emph{deadlock-free} when
\[
\Gamma_c(D)\neq\varnothing\quad\Longrightarrow\quad S(D)\neq\varnothing
\]
for every $D\in\Reach_S(I)$, and \emph{correct} when it both enforces $\psi$
and is deadlock-free.

\subsection{Maximally Permissive Shield}
\label{app:maximally-permissive-shield-proof}
\label{app:exact-interface-proof}
Our shields are state-dependent. For comparison, we also consider the more general class of history-dependent shields.

\begin{appdefinition}[History-dependent shield]
\label{def:app-history-shield}
\label{def:app-causal} A finite history is a sequence
$h=D_0m_0D_1\cdots m_{k-1}D_k$ beginning in an initial state $D_0\in I$ and
following the transition semantics. A \emph{history-dependent shield} $H$
assigns to every history ending in $D$ a set of allowed calls
$H(h)\subseteq\Gamma_c(D)$. A history is \textit{consistent} with $H$ when every
controllable call in it belongs to the set allowed after the preceding
prefix (uncontrollable actions are never blocked). The shield is
\emph{deadlock-free} when
\[
\Gamma_c(D)\neq\varnothing\quad\Longrightarrow\quad H(h)\neq\varnothing
\]
for every reachable history consistent with $H$ and ending in $D$. It enforces
$\psi$ when every state occurring in every such history satisfies $\psi$.

A memoryless shield $S$ induces the history-dependent shield
$H_S(h)=S(D)$ for the last state $D$ of $h$.
\end{appdefinition}

Recall the monotone operator $F_\psi$ from Section~\ref{sec:theory}, its greatest fixed point
$W=\nu X.F_\psi(X)$, and
$S^\star(D)=\{a\in\Gamma_c(D):\tau(D,a)\subseteq W\}$.

\begin{applemma}[Winning region]
\label{lem:app-winning-region}
\label{lem:app-viability} The following hold.
\begin{enumerate}
\item $W\subseteq Q_\psi$.

\item If $D\in W$ and $\Gamma_c(D)\neq\varnothing$, then
$S^\star(D)\neq\varnothing$.

\item If $D\in W$, then every call in $S^\star(D)$ and every enabled
uncontrollable action has all of its outcomes in $W$. That is,
\[
a\in S^\star(D)
\Longrightarrow
\tau(D,a)\subseteq W,
\]
and
\[
u\in\Gamma_u(D)
\Longrightarrow
\tau(D,u)\subseteq W.
\]

\item Let $H$ be a deadlock-free history-dependent shield enforcing $\psi$.
For every reachable history $h$ consistent with $H$ and ending in $D$,
\[
D\in W,
\qquad
H(h)\subseteq S^\star(D).
\]
\end{enumerate}
\end{applemma}

\begin{proof}
Because $W$ is a fixed point of $F_\psi$, we have
\[
W=F_\psi(W).
\]

\emph{(1)} By definition, every state in $F_\psi(W)$ satisfies $\psi$.
Hence
\[
W=F_\psi(W)\subseteq Q_\psi.
\]

\emph{(2)} Let $D\in W$ and suppose
$\Gamma_c(D)\neq\varnothing$. Since $D\in F_\psi(W)$, the controllable
clause in the definition of $F_\psi$ gives some
$a\in\Gamma_c(D)$ such that
\[
\tau(D,a)\subseteq W.
\]
By the definition of $S^\star$, this means $a\in S^\star(D)$.
Therefore $S^\star(D)\neq\varnothing$.

\emph{(3)} If $a\in S^\star(D)$, then
$\tau(D,a)\subseteq W$ directly by the definition of $S^\star$.
If $u\in\Gamma_u(D)$ and $D\in W=F_\psi(W)$, then the uncontrollable
clause of $F_\psi$ gives
\[
\tau(D,u)\subseteq W.
\]
Thus every transition permitted by $S^\star$, and every enabled
uncontrollable transition, remains in $W$.

\emph{(4)} Let $R_H$ be the set of states reachable along histories
consistent with $H$. Since $H$ enforces $\psi$,
\[
R_H\subseteq Q_\psi.
\]

Take any $D\in R_H$, and let $h$ be a reachable history consistent with
$H$ that ends in $D$. If $\Gamma_c(D)\neq\varnothing$, deadlock freedom
gives some $a\in H(h)$. Every outcome of $a$ is again in $R_H$, since
executing an allowed call extends $h$ to another history consistent with
$H$. Likewise, every outcome of every enabled uncontrollable action is
in $R_H$.

Therefore
\[
R_H\subseteq F_\psi(R_H).
\]
Since $W=\nu X.F_\psi(X)$ is the greatest fixed point of $F_\psi$, every
post-fixed point of $F_\psi$ is contained in $W$. Hence
\[
R_H\subseteq W.
\]

Finally, if $a\in H(h)$ and $h$ ends in $D$, every outcome of $a$ lies
in $R_H\subseteq W$. Thus
\[
\tau(D,a)\subseteq W,
\]
and therefore $a\in S^\star(D)$. Hence
\[
H(h)\subseteq S^\star(D).
\]
\end{proof}

\newtheorem*{restatedexactinterface}
{Theorem \ref{thm:exact-interface} (Maximally Permissive Shield, restated)}

\begin{restatedexactinterface}
Given an environment $\mathcal E$ and requirement $\psi$, a correct shield
exists exactly when $I\subseteq W$. In that case, $S^\star$ is correct and
maximally permissive, and every correct shield $S$ satisfies
\[
S(D)\subseteq S^\star(D)
\]
for every $D\in\Reach_S(I)$. Moreover, a shield $S$ is correct and maximally
permissive exactly when
\[
S(D)=S^\star(D)
\]
for every $D\in\Reach_{S^\star}(I)$.
\end{restatedexactinterface}

\begin{proof}
Suppose first that $I\subseteq W$. By
Lemma~\ref{lem:app-winning-region}(3), every transition allowed by
$S^\star$, and every enabled uncontrollable transition, remains in $W$.
Hence
\[
\Reach_{S^\star}(I)\subseteq W.
\]
By Lemma~\ref{lem:app-winning-region}(1), $W\subseteq Q_\psi$, so
$S^\star$ enforces $\psi$. Moreover, whenever
$D\in\Reach_{S^\star}(I)$ and $\Gamma_c(D)\neq\varnothing$,
Lemma~\ref{lem:app-winning-region}(2) gives
$S^\star(D)\neq\varnothing$. Thus $S^\star$ is deadlock-free and therefore
correct.

Conversely, let $S$ be any correct shield and set
\[
R=\Reach_S(I).
\]
Since $S$ enforces $\psi$, we have $R\subseteq Q_\psi$. Take any $D\in R$.
If $\Gamma_c(D)\neq\varnothing$, deadlock freedom gives some
$a\in S(D)$. Since $R$ is closed under transitions allowed by $S$,
\[
\tau(D,a)\subseteq R.
\]
Likewise, every enabled uncontrollable action has all of its outcomes in
$R$. Hence
\[
R\subseteq F_\psi(R).
\]
Since $W=\nu X.F_\psi(X)$ is the greatest fixed point of $F_\psi$,
\[
R\subseteq W.
\]
In particular, $I\subseteq R\subseteq W$.

Finally, for any $D\in R$ and $a\in S(D)$, closure of $R$ gives
\[
\tau(D,a)\subseteq R\subseteq W.
\]
Therefore $a\in S^\star(D)$, and hence
\[
S(D)\subseteq S^\star(D).
\]

It remains to prove the final characterization. Suppose first that $S$ is
correct and maximally permissive. Applying maximal permissiveness to the
correct shield $S^\star$ gives
\[
S^\star(D)\subseteq S(D)
\]
for every $D\in\Reach_{S^\star}(I)$. These inclusions imply
$\Reach_{S^\star}(I)\subseteq\Reach_S(I)$ by induction on executions.
The containment proved above therefore gives the reverse inclusion
$S(D)\subseteq S^\star(D)$ at every such state, and hence equality.

Conversely, suppose
$S(D)=S^\star(D)$ for every $D\in\Reach_{S^\star}(I)$. Then $S$ and
$S^\star$ induce the same reachable states, so $S$ is correct. For any correct
shield $S'$, the containment proved above implies that every execution of
$S'$ is also an execution of $S^\star$. Thus, for every
$D\in\Reach_{S'}(I)$,
\[
S'(D)\subseteq S^\star(D)=S(D),
\]
so $S$ is maximally permissive.
\end{proof}

\begin{corollary}[History does not increase permissiveness]
\label{cor:app-history-memoryless}
Let $H$ be any correct history-dependent shield. For every reachable
history $h$ consistent with $H$ and ending in $D$,
\[
H(h)\subseteq S^\star(D).
\]
Consequently, a correct history-dependent shield exists if and only if a
correct state-dependent shield exists, and $S^\star$ is maximally permissive
even among history-dependent shields.
\end{corollary}

\begin{proof}
Lemma~\ref{lem:app-winning-region}(4) gives both
$H(h)\subseteq S^\star(D)$ and $I\subseteq W$.
Theorem~\ref{thm:exact-interface} then gives a correct state-dependent
shield $S^\star$. The converse is immediate, since a state-dependent shield
is a special case of a history-dependent one.
\end{proof}

\section{Supplement to ``Shield Synthesis''}
\label{app:shield-synthesis}
\label{app:interface-synthesis}
A \emph{finitely specified environment} is an environment whose schema,
initial-state set, enabled-call maps, and transition semantics are given by
finite effective descriptions. An instance additionally fixes a requirement
$\psi$. We first show that exact shield synthesis is undecidable at this
general level. We then introduce the additional structure used by the two
constructive procedures.

\subsection{Undecidability}
\label{app:undecidability}

\newtheorem*{restatedundecidability}
{Theorem \ref{thm:undecidability} (Undecidability, restated)}

\begin{restatedundecidability}
Given a finitely specified environment $\mathcal E$, a requirement $\psi$, a
state $D_0$, and a controllable call $a\in\Gamma_c(D_0)$, deciding whether
\[
a\in S^\star(D_0)
\]
is undecidable. This remains true when $I=\{D_0\}$, there are no
uncontrollable actions, and every state enables exactly one nullary
controllable call.
\end{restatedundecidability}

\begin{proof}
Verification of finitely specified relational data-centric systems with
nondeterministic services against propositional invariants is undecidable
\citep[Theorem~5.1]{hariri2013dcds}. Let $\mathcal S$ be such a system,
with initial state $D_0$, transition relation $\Rightarrow_{\mathcal S}$,
and propositional state formula $p$. Thus, deciding whether $p$ holds at
every state reachable from $D_0$ is undecidable.

From $\mathcal S$, construct an environment with the same relational state
space, initial set
\[
I=\{D_0\},
\]
no uncontrollable actions, and a single nullary controllable call
$\texttt{step}()$, enabled at every state. Define its outcomes by
\[
\tau(D,\texttt{step}())
=
\{D\}\cup
\{D' : D\Rightarrow_{\mathcal S}D'\},
\]
and take the requirement to be
\[
\psi=p.
\]
The construction is effective: the finite specification of
$\Rightarrow_{\mathcal S}$, together with the identity outcome, gives a
finite specification of $\tau$. The identity outcome also ensures that
$\tau(D,\texttt{step}())$ is nonempty at every state.

Because $\texttt{step}()$ is the only enabled controllable call,
deadlock freedom forces every correct shield to allow it at every reachable
state. Its transition relation is the reflexive closure of
$\Rightarrow_{\mathcal S}$, which has exactly the same reachable states.
Hence a correct shield exists exactly when $p$ holds at every state
reachable in $\mathcal S$.

By Theorem~\ref{thm:exact-interface}, a correct shield exists exactly when
$D_0\in W$. It remains to relate this to membership in $S^\star(D_0)$.
If $D_0\in W$, then
Lemma~\ref{lem:app-winning-region}(2) gives
$S^\star(D_0)\neq\varnothing$; since $\texttt{step}()$ is the only enabled
call,
\[
\texttt{step}()\in S^\star(D_0).
\]
Conversely, if
$\texttt{step}()\in S^\star(D_0)$, then
\[
\tau(D_0,\texttt{step}())\subseteq W.
\]
Since $D_0\in\tau(D_0,\texttt{step}())$, we obtain $D_0\in W$.

Therefore
\[
\texttt{step}()\in S^\star(D_0)
\quad\Longleftrightarrow\quad
D_0\in W
\quad\Longleftrightarrow\quad
\mathcal S\models Gp.
\]
Deciding membership in $S^\star(D_0)$ would therefore decide the
undecidable source verification problem.
\end{proof}

\subsection{First-Order Regression}
\label{app:first-order-regression}
\label{app:regressable-tools}
The symbolic synthesis procedure represents sets of states by first-order
formulas. To compute these sets backwards through a tool or uncontrollable
action, we require first-order descriptions of when its groundings are enabled
and of when all of their possible outcomes satisfy a given formula.

\begin{appdefinition}[First-order regression]
\label{def:app-regression}
\label{def:app-regressable} For each schema $a\in\mathcal A_c\cup\mathcal A_u$, assume the following.
\begin{enumerate}
\item There is a first-order formula $\Pre_a(\bar x)$ such that, for every
state $D$ and well-sorted tuple $\bar u$ from its active domain,
\[
D\models\Pre_a(\bar u)
\quad\Longleftrightarrow\quad
a(\bar u)\in\Gamma_c(D)\cup\Gamma_u(D).
\]

\item For every first-order sentence $\phi$, one can effectively construct a
first-order formula $\WP_a(\phi)(\bar x)$ such that, for every state $D$ and
every $a(\bar u)\in\Gamma_c(D)\cup\Gamma_u(D)$,
\[
D\models\WP_a(\phi)(\bar u)
\quad\Longleftrightarrow\quad
\forall D'\in\tau(D,a(\bar u)).\;D'\models\phi.
\]
\end{enumerate}
\end{appdefinition}

Thus $\Pre_a$ gives a first-order description of the enabled groundings already
determined by $\Gamma_c$ or $\Gamma_u$, while $\WP_a(\phi)$ describes those
groundings whose every possible outcome satisfies $\phi$. The definition does
not prescribe how the transition semantics must be represented; it requires
only that these formulas can be constructed effectively. For functional
relational updates, this is the first-order preimage construction used
in data-aware verification~\citep{calvanese2020smt}.

\paragraph{How \texttt{RelShield} constructs $\WP$.}
\texttt{RelShield} instantiates this construction using the symbolic relational
effects in its environment encodings. Each effect branch gives, for every
relation $R$, a first-order successor-state formula
$\rho_{a,e,R}(\bar y;\bar x,\bar z)$ such that
\[
R'(\bar y)
\quad\Longleftrightarrow\quad
\rho_{a,e,R}(\bar y;\bar x,\bar z),
\]
where $\bar x$ are the call arguments and $\bar z$ collects any values
selected by that branch. Choices from the current active domain remain ordinary
active-domain variables; write $\bar z_f$ for the components that are fresh.
The branch conditions and choices enumerate exactly the outcomes of the
transition semantics (Appendix~\ref{app:population}).

The only additional bookkeeping comes from our active-domain semantics. Let $C$
denote the finite set of constants occurring in the relational specification.
For a fixed branch, write $\exists^{+}$ and $\forall^{+}$ for quantification over
the finite temporary domain consisting of the current active domain, $C$, the
call arguments, and the fresh placeholders $\bar z_f$. This is only a macro:
it expands an active-domain quantifier together with finitely many substitutions
for the additional named values. The active domain of the successor state is
then first-order definable from the
successor-state formulas. For a sort $S$, let
\[
\mathsf{Adom}'_S(y)
\;\equiv\;
\bigvee_R\ \bigvee_{i:\,\operatorname{sort}(R,i)=S}
\exists^{+}\bar y_{-i}.\,
\rho_{a,e,R}\bigl(\bar y[i\mapsto y];\bar x,\bar z\bigr),
\]
where the disjunction ranges over relation positions of sort $S$. Regression
replaces each successor atom $R'(\bar t)$ by
$\rho_{a,e,R}(\bar t;\bar x,\bar z)$, commutes with Boolean connectives, and
relativizes post-state quantifiers to this successor active domain; for example,
\[
\operatorname{Reg}_{a,e}(\exists y{:}S.\,\chi)
=
\exists^{+}y{:}S.\,
\bigl(\mathsf{Adom}'_S(y)\land
\operatorname{Reg}_{a,e}(\chi)\bigr),
\]
with the dual rule for universal quantification.

\begin{applemma}[Exact regression of relational effects]
\label{lem:app-exact-regression}
For a fixed effect branch and admissible choices producing successor $D'$, the
translation above satisfies, for every first-order sentence $\phi$,
\[
D\models\operatorname{Reg}_{a,e}(\phi)
\quad\Longleftrightarrow\quad
D'\models\phi.
\]
After eliminating the finite fresh placeholders and universally combining the
possible branches and choices, the resulting formula is
$\WP_a(\phi)$ of Definition~\ref{def:app-regression}(2).
\end{applemma}

\begin{proof}
The first claim is by structural induction on $\phi$. Relation atoms follow
from the successor-state definitions, equality and Boolean connectives are
immediate, and the quantified case follows because
$\mathsf{Adom}'_S$ defines exactly $\adom_S(D')$. Fresh identifiers are opaque
in the relational encodings, so admissible choices for $\bar z_f$ differ only
by a $C$-preserving renaming. The fresh placeholders can therefore be eliminated
using their equality and freshness constraints, yielding a formula in the
original active-domain first-order language. This is the pure-equality instance
of the data-aware preimage and quantifier-elimination construction
\citep{calvanese2020smt}. Conjoining the regressions of all possible outcomes
gives the required universal preimage.
\end{proof}

For example, suppose \texttt{resume\_line}$(c,l)$ makes line $l$ active. Its
relevant effect can be written as
\[
\mathsf{LineStatus}'(x,q)
\leftrightarrow
(x=l\land q=\mathsf{Active})
\lor
(x\neq l\land\mathsf{LineStatus}(x,q)),
\]
where the primed relation denotes the successor state and the unprimed relation
denotes the current state. Let
\[
\mathsf{Debt}(c)
\equiv
\exists b.\,\mathsf{OwnsBill}(c,b)\land
\mathsf{BillStatus}(b,\mathsf{Overdue})
\]
and let the requirement be
\[
\psi_{\rm bill}
=
\forall c',l'.\,
\bigl(
\mathsf{OwnsLine}(c',l')\land
\mathsf{LineStatus}(l',\mathsf{Active})
\rightarrow\neg\mathsf{Debt}(c')
\bigr).
\]
When $\psi_{\rm bill}$ is interpreted in the successor state, its
$\mathsf{LineStatus}$ atom refers to the primed relation. Regression therefore
replaces
\[
\mathsf{LineStatus}'(l',\mathsf{Active})
\]
by
\[
l'=l\lor
\bigl(l'\neq l\land\mathsf{LineStatus}(l',\mathsf{Active})\bigr).
\]
The other relations in $\psi_{\rm bill}$ are unchanged by the tool, so the
resulting pre-state formula is
\[
\begin{aligned}
\WP_{\mathtt{resume\_line}}(\psi_{\rm bill})(c,l)
={}&\forall c',l'.\,
\Bigl(
\mathsf{OwnsLine}(c',l')\land\\[-1mm]
&\qquad
\bigl(l'=l\lor(l'\neq l\land
\mathsf{LineStatus}(l',\mathsf{Active}))\bigr)
\rightarrow\neg\mathsf{Debt}(c')
\Bigr).
\end{aligned}
\]
This formula is generated from the tool effect and the requirement, not from a
particular state. The state enters only when the formula is evaluated, e.g.
$D\models\WP_{\mathtt{resume\_line}}(\psi_{\rm bill})(\bar u)$.
Creation and deletion require no separate rule: a created identifier is
included in $\mathsf{Adom}'_S$ whenever it occurs in a successor fact, while a
deleted identifier is excluded once no successor fact contains it.

\subsection{Symbolic Synthesis}
\label{app:symbolic-synthesis}

We now prove the symbolic-synthesis result of
Section~\ref{sec:symbolic}. Let
\[
X_0=Q_\psi,
\qquad
X_{k+1}=F_\psi(X_k),
\]
and let $\phi_k$ be defined by \eqref{eq:symbolic-iteration}, with $G_a^k$ as in Section~\ref{sec:symbolic}.

\newtheorem*{restatedsymbolic}{Theorem \ref{thm:symbolic}
(Exact symbolic synthesis, restated)}
\begin{restatedsymbolic}
Every $\varphi_k$ is effectively constructible and satisfies
\[
X_k=\{D:D\models\varphi_k\}.
\]
If $\varphi_k\equiv\varphi_{k+1}$ for some $k$, then $X_k=W$, and
$G_a^k$ defines $S^\star$ for every $a\in\mathcal A_c$.
\end{restatedsymbolic}

\begin{proof}
The first claim is by induction on $k$. For $k=0$,
$\varphi_0=\psi$, so $\{D:D\models\varphi_0\}=Q_\psi=X_0$.

Suppose $\varphi_k$ defines $X_k$. By
Definition~\ref{def:app-regression}, for every grounding
$m=a(\bar u)$,
\[
D\models\WP_a(\varphi_k)(\bar u)
\quad\Longleftrightarrow\quad
\tau(D,m)\subseteq X_k,
\]
while $\Pre_a(\bar u)$ characterizes whether
$m\in\Gamma_c(D)\cup\Gamma_u(D)$. Hence
\eqref{eq:symbolic-iteration} expresses exactly the controllable and
uncontrollable clauses of $F_\psi(X_k)$, and therefore
\[
\{D:D\models\varphi_{k+1}\}
=
F_\psi(X_k)
=
X_{k+1}.
\]
Effectiveness follows from Definition~\ref{def:app-regression}.

Now suppose $\varphi_k\equiv\varphi_{k+1}$. Then
$X_k=F_\psi(X_k)$, so $X_k\subseteq W$ because $W$ is the greatest
fixed point of $F_\psi$. Conversely, $W\subseteq X_0$, and monotonicity
of $F_\psi$ gives $W\subseteq X_j$ for every $j$. Hence $X_k=W$.
Substituting $W$ for $X_k$ in $G_a^k$ gives exactly the definition of
$S^\star$.
\end{proof}

\subsection{Complete Synthesis}
\label{app:finite-synthesis}

This subsection proves the finite-abstraction result of
Section~\ref{sec:finite}. We make precise the renaming assumptions used there,
show that the winning-region computation can be restricted to the
safe-reachable states, and prove that a sufficiently large finite universe
preserves both the winning region and the maximally permissive shield.

Fix a finite set $C\subseteq U$ containing every constant occurring in $\psi$
or in the finite description of the environment.

\paragraph{Renaming assumptions.}
We adopt from STEAD~\citep[Definition~3]{stead2026} the notions of
$C$-isomorphism and consistent renaming of transition pairs. Thus
$\gamma:D\simeq_C E$ is a sort-preserving bijection that fixes $C$ pointwise
and preserves and reflects relational facts, and
$D\oplus D'\simeq_C E\oplus E'$ means that the same renaming is used
consistently for the pre- and post-states. We apply $\gamma$ componentwise to
grounded calls.

For shield synthesis, the renaming must preserve the action structure that
appears in $F_\psi$: the controllable and uncontrollable enabled calls and the
possible outcomes of each grounded call.

\begin{appdefinition}[$C$-equivariant enabled calls]
\label{def:app-enabled-equivariance}
The enabled-call maps of an environment are $C$-equivariant if, for every
$\gamma:D\simeq_C E$,
\[
\gamma(\Gamma_c(D))=\Gamma_c(E),
\qquad
\gamma(\Gamma_u(D))=\Gamma_u(E).
\]
\end{appdefinition}

We also require $\tau$ to be $C$-tool-uniform, so that corresponding grounded
calls have corresponding outcome sets under the same renaming
\citep[Definition~10]{stead2026}. For first-order relational specifications
whose constants lie in $C$, these conditions follow from invariance under
isomorphism~\citep{belardinelli2012abstraction}; the relational encodings used
by \texttt{RelShield} satisfy them.

The finite construction also needs enough unused values to match one successor
step. Because the boundedness hypothesis of Theorem~\ref{thm:finite} applies
only to $\mathcal R_\psi(I)$, we state this requirement separately as a
per-step bound on newly introduced values.

\begin{appdefinition}[Per-step fresh-value bound]
\label{def:app-fresh-bound}
Let $\mathcal E=\langle I,\Gamma_c,\Gamma_u,\tau\rangle$ be an environment and
let $C\subseteq U$ be finite. For a sort $S$, we say that
$f_S\in\mathbb N$ is a per-step fresh-value bound if, for every state $D$,
every $m\in\Gamma_c(D)\cup\Gamma_u(D)$, and every $D'\in\tau(D,m)$,
\[
\left|
\bigl(\adom(D')\setminus(\adom(D)\cup C)\bigr)\cap U_S
\right|
\le f_S.
\]
\end{appdefinition}

\begin{applemma}[Safe-reachable restriction]
\label{lem:app-safe-reachable}
\label{lem:app-prefix} Let $\mathcal E$ be an environment and let $\psi$ be a requirement, let
$\mathcal R=\mathcal R_\psi(I)$, and define
\[
F_{\mathcal R}(X)=\mathcal R\cap F_\psi(X),
\qquad
W_{\mathcal R}=\nu X.F_{\mathcal R}(X).
\]
Then
\[
W_{\mathcal R}=W\cap\mathcal R.
\]
Moreover, for every $D\in\mathcal R$,
\[
S^\star(D)
=
\{a\in\Gamma_c(D):\tau(D,a)\subseteq W_{\mathcal R}\}.
\]
\end{applemma}

\begin{proof}
If $D\in W\cap\mathcal R$, every successor required by
$W=F_\psi(W)$ lies in $W\subseteq Q_\psi$ and is therefore again in
$\mathcal R$. Hence $W\cap\mathcal R$ is post-fixed for
$F_{\mathcal R}$, so $W\cap\mathcal R\subseteq W_{\mathcal R}$.
Conversely, every post-fixed point of $F_{\mathcal R}$ is contained in
$\mathcal R$ and is also post-fixed for $F_\psi$, hence is contained in $W$.
This proves the first claim.

For $D\in\mathcal R$, every successor in $W$ satisfies $\psi$ and is a
one-step successor of a safe-reachable state, hence also lies in $\mathcal R$.
Thus $\tau(D,a)\subseteq W$ iff
$\tau(D,a)\subseteq W_{\mathcal R}$, which proves the second claim.
\end{proof}

\begin{appdefinition}[Finite restriction]
\label{def:app-finite-restriction}
Let $\mathcal E=\langle I,\Gamma_c,\Gamma_u,\tau\rangle$ be an environment,
let $C\subseteq U$ be finite, and for every sort $S$ let
$U_S^f\subseteq U_S$ be finite with $C\cap U_S\subseteq U_S^f$. Put
$U^f=\biguplus_S U_S^f$, and assume that every $D_0\in I$ has a
$C$-isomorphic representative over $U^f$. Let $I_f$ contain one such
representative for each $D_0$.

The finite restriction of $\mathcal E$ to $U^f$ is
\[
\mathcal E_f
=
\langle I_f,\Gamma_c^f,\Gamma_u^f,\tau_f\rangle,
\]
where, for every state $D$ over $U^f$ and every
$m\in\Gamma_c(D)\cup\Gamma_u(D)$,
\[
\tau_f(D,m)=\tau(D,m)\cap\mathcal D_\Sigma(U^f),
\]
and, for $i\in\{c,u\}$,
\[
\Gamma_i^f(D)
=
\{m\in\Gamma_i(D):\tau_f(D,m)\neq\varnothing\}.
\]
\end{appdefinition}

This restriction differs from the one used for STEAD verification in one
important respect: initial identifiers outside $C$ need not be retained
literally.

\begin{applemma}[One-step finite matching]
\label{lem:app-matching}
Let $(\mathcal E,\psi)$ be an instance and let $C\subseteq U$ be finite.
Assume that the enabled-call maps are $C$-equivariant and that $\tau$ is
$C$-tool-uniform. For every sort $S$, let $f_S$ be a per-step fresh-value
bound and let $n_S\in\mathbb N$ satisfy
\[
\left|(\adom(D)\setminus C)\cap U_S\right|\le n_S
\qquad
\text{for every }D\in\mathcal R_\psi(I).
\]
Let $\mathcal E_f$ be the finite restriction of $\mathcal E$ to universes
$U_S^f$ satisfying
\[
|U_S^f|\ge |C\cap U_S|+n_S+f_S
\qquad
\text{for every sort }S,
\]
and write $\mathcal R_f$ for its safe-reachable set.

If $D\in\mathcal R_\psi(I)$, $\bar D\in\mathcal R_f$, and
$\gamma:D\simeq_C\bar D$, then $\gamma$ maps $\Gamma_c(D)$ bijectively onto
$\Gamma_c^f(\bar D)$ and $\Gamma_u(D)$ bijectively onto
$\Gamma_u^f(\bar D)$. Moreover, for every corresponding call $m$ and
$\gamma(m)$:
\begin{enumerate}
\item every $D'\in\tau(D,m)$ has some
$\bar D'\in\tau_f(\bar D,\gamma(m))$ such that
\[
D\oplus D'\simeq_C\bar D\oplus\bar D';
\]
\item every $\bar D'\in\tau_f(\bar D,\gamma(m))$ has some
$D'\in\tau(D,m)$ satisfying the same correspondence.
\end{enumerate}
\end{applemma}

\begin{proof}
Let $\gamma:D\simeq_C\bar D$. In sort $S$, the image of
$\adom(D)\cup C$ occupies at most
$n_S+|C\cap U_S|$ values of $U_S^f$. An outcome $D'$ introduces at most
$f_S$ additional values outside $\adom(D)\cup C$. Hence the universe bound
leaves enough unused values to extend $\gamma$ to the values occurring in
$D'$. Let $\bar D'$ be the image of $D'$ under this extension. Then
\[
D\oplus D'\simeq_C\bar D\oplus\bar D',
\]
and $C$-tool-uniformity gives
$\bar D'\in\tau_f(\bar D,\gamma(m))$.

Applying the same argument to $\gamma^{-1}$ gives the reverse matching.
$C$-equivariance gives the bijections of controllable and uncontrollable
enabled calls, and the forward matching ensures that every corresponding
enabled call retains an outcome in the finite restriction.
\end{proof}

Under the standing renaming assumptions above, we can now restate the finite
abstraction theorem.

\newtheorem*{restatedfinite}{Theorem \ref{thm:finite} (Finite Abstraction, restated)}
\begin{restatedfinite}
Assume that for every sort $S$ there exists a corresponding finite bound $n_S$ such that
$\left|(\adom(D)\setminus C)\cap U_S\right|\leq n_S$ for every
$D\in\mathcal R_\psi(I)$. Let $f_S$ be the maximum number of fresh
sort-$S$ objects that any single action may create, and let
$\mathcal E_f$ be the same environment interpreted over finite universes
$U_S^f$ satisfying
$|U_S^f|\geq |C\cap U_S|+n_S+f_S$ for every sort $S$, with
$C$-isomorphic representatives of the initial states.

Then, the safe reachable set under $\mathcal E_f$ is finite, and every
$D\in\mathcal R_\psi(I)$ has a $C$-isomorphic representative
$\bar D$ in that set. Let $\bar W$ and $\bar S^\star$ be obtained by solving
\eqref{eq:restricted-winning} over $\mathcal E_f$. For every such pair and
every witnessing isomorphism $\gamma$, we have
\[
D\in W
\Longleftrightarrow
\bar D\in\bar W,
\qquad
\gamma\bigl(S^\star(D)\bigr)
=
\bar S^\star(\bar D).
\]
\end{restatedfinite}

\begin{proof}
The finite interpretation in the theorem is the finite restriction of
Definition~\ref{def:app-finite-restriction}. Its safe-reachable set is finite
because the schema and all universes $U_S^f$ are finite. Because the initial states need only have $C$-isomorphic representatives,
the induction starts from the corresponding pair
$D_0\simeq_C\bar D_0$, rather than from an identical initial state.

Every $D\in\mathcal R_\psi(I)$ has a representative in the finite
safe-reachable set. Follow a safe path from an initial state to $D$ and apply
Lemma~\ref{lem:app-matching} at each step. Since every constant of $\psi$ lies
in $C$, satisfaction of $\psi$ is preserved under $C$-isomorphism, so the
matched path remains safe.

Write $\mathcal R=\mathcal R_\psi(I)$ and let $\mathcal R_f$ be the finite
safe-reachable set. Let $F_f$ be the restricted winning operator of
\eqref{eq:restricted-winning} over $\mathcal E_f$, so
$\bar W=\nu X.F_f(X)$. Let
\[
Y=\{D\in\mathcal R:
D\simeq_C\bar D\text{ for some }\bar D\in\bar W\}.
\]
By Lemma~\ref{lem:app-matching}, the controllable and uncontrollable clauses
of the fixed-point equation for $\bar W$ transfer to $Y$. Hence
$Y\subseteq F_{\mathcal R}(Y)$, so $Y\subseteq W_{\mathcal R}$.
Conversely, the states in $\mathcal R_f$ that are $C$-isomorphic to a state
of $W_{\mathcal R}$ form a post-fixed point of $F_f$, again by
Lemma~\ref{lem:app-matching}, and are therefore contained in $\bar W$. Thus,
for every $C$-isomorphic pair $D\in\mathcal R$ and $\bar D\in\mathcal R_f$,
\[
D\in W_{\mathcal R}
\quad\Longleftrightarrow\quad
\bar D\in\bar W.
\]
Lemma~\ref{lem:app-safe-reachable} gives
$W_{\mathcal R}=W\cap\mathcal R$, proving the winning-region equivalence in
the theorem.

Finally, let $\gamma:D\simeq_C\bar D$. By
Lemma~\ref{lem:app-matching}, $a$ and $\gamma(a)$ are enabled together and
their outcomes match in both directions. Using the winning-region equivalence,
\[
\tau(D,a)\subseteq W
\quad\Longleftrightarrow\quad
\tau_f(\bar D,\gamma(a))\subseteq\bar W.
\]
Therefore
\[
a\in S^\star(D)
\quad\Longleftrightarrow\quad
\gamma(a)\in\bar S^\star(\bar D),
\]
and hence
\[
\gamma\bigl(S^\star(D)\bigr)=\bar S^\star(\bar D).
\]
\end{proof}

\subsection{Boundedness Certification}
\label{app:RelShield}

The finite synthesis procedure requires two kinds of bounds. The per-step
fresh-value bounds $f_S$ are given by
Definition~\ref{def:app-fresh-bound}. This subsection gives sufficient
conditions for certifying the safe-reachable bounds $n_S$ required by
Theorem~\ref{thm:finite}. These are the boundedness obligations used by the
finite branch of \texttt{RelShield} described in the main text.

For a sort $S$ and $n\in\mathbb N$, define
\[
\mathsf{Cap}_{S,n}
=
\neg\exists x_0\cdots x_n.\,
\left(
\bigwedge_{i=0}^{n}
\bigwedge_{c\in C\cap U_S}
x_i\neq c
\;\land\;
\bigwedge_{0\le i<j\le n}
x_i\neq x_j
\right),
\]
where $x_0,\ldots,x_n$ have sort $S$. For a family of bounds
$\mathbf n=(n_S)_S$, let
\[
\mathsf{Cap}_{\mathbf n}
=
\bigwedge_S \mathsf{Cap}_{S,n_S}.
\]
Under the active-domain semantics of Appendix~\ref{app:formal-model},
$\mathsf{Cap}_{S,n}$ states that at most $n$ active values of sort $S$ lie
outside $C$.

\begin{applemma}[Boundedness certificate]
\label{lem:app-boundedness-certificate}
\label{lem:app-capacity} Let $\mathcal E=\langle I,\Gamma_c,\Gamma_u,\tau\rangle$ be an environment,
let $\psi$ be a requirement, and let
$\mathbf n=(n_S)_S$ be a family of finite bounds. Either of the following
conditions is sufficient to guarantee
\[
\left|(\adom(D)\setminus C)\cap U_S\right|
\le n_S
\]
for every sort $S$ and every $D\in\mathcal R_\psi(I)$.

\begin{enumerate}
\item
\[
\psi\models\mathsf{Cap}_{\mathbf n}.
\]

\item Every initial state satisfies $\mathsf{Cap}_{\mathbf n}$ and, for every
$a\in\mathcal A_c\cup\mathcal A_u$,
\[
\psi
\land
\mathsf{Cap}_{\mathbf n}
\land
\Pre_a(\bar x)
\;\models\;
\WP_a\!\left(
\neg\psi\lor\mathsf{Cap}_{\mathbf n}
\right)(\bar x).
\]
\end{enumerate}
\end{applemma}

\begin{proof}
Under the first condition, every state in $\mathcal R_\psi(I)$ satisfies
$\psi$ and therefore satisfies $\mathsf{Cap}_{\mathbf n}$. The claimed
bounds follow from the definition of $\mathsf{Cap}_{\mathbf n}$.

For the second condition, consider any path from an initial state whose
states all satisfy $\psi$. We prove by induction along the path that every
state satisfies $\mathsf{Cap}_{\mathbf n}$. The initial state does so by
assumption.

Suppose the current state satisfies both $\psi$ and
$\mathsf{Cap}_{\mathbf n}$. For any enabled controllable call or
uncontrollable action, the displayed entailment and the defining property
of $\WP_a$ imply that every successor either violates $\psi$ or satisfies
$\mathsf{Cap}_{\mathbf n}$. A successor belonging to a safe path satisfies
$\psi$, so it must satisfy $\mathsf{Cap}_{\mathbf n}$. Hence every state in
$\mathcal R_\psi(I)$ satisfies $\mathsf{Cap}_{\mathbf n}$, which gives the
claimed bounds.
\end{proof}

\definecolor{cGlob}{HTML}{2E7D32}\definecolor{cFin}{HTML}{1E88E5}\definecolor{cDecl}{HTML}{9E9E9E}\definecolor{cBud}{HTML}{FB8C00}
\definecolor{kGc}{HTML}{81C784}\definecolor{kS1}{HTML}{1565C0}\definecolor{kSub}{HTML}{B71C1C}
\definecolor{lMatch}{HTML}{2E7D32}\definecolor{lStrong}{HTML}{FB8C00}\definecolor{lWeak}{HTML}{C62828}\definecolor{lFail}{HTML}{9E9E9E}\definecolor{lAmb}{HTML}{7B1FA2}

\newcommand{\GridTelecomOutcome}{\begin{tikzpicture}[x=1mm,y=1mm,font=\sffamily\tiny]
\node[anchor=east,rotate=55,inner sep=0.5pt] at (2.3,-17.8) {C1002, all 15 tools};
\node[anchor=east,rotate=55,inner sep=0.5pt] at (5.699999999999999,-17.8) {C1002 + payment event};
\node[anchor=east,inner sep=0.8pt] at (-0.8,-1.7) {no active line with an overdue bill};
\fill[cGlob] (0.3,-3.1) rectangle (3.1,-0.3);
\fill[cGlob] (3.6999999999999997,-3.1) rectangle (6.5,-0.3);
\node[anchor=east,inner sep=0.8pt] at (-0.8,-5.1) {no active line past contract end};
\fill[cGlob] (0.3,-6.5) rectangle (3.1,-3.6999999999999997);
\draw[black!12] (3.6999999999999997,-6.5) rectangle (6.5,-3.6999999999999997);
\node[anchor=east,inner sep=0.8pt] at (-0.8,-8.5) {both of the above};
\fill[cGlob] (0.3,-9.899999999999999) rectangle (3.1,-7.1);
\fill[cGlob] (3.6999999999999997,-9.899999999999999) rectangle (6.5,-7.1);
\node[anchor=east,inner sep=0.8pt] at (-0.8,-11.899999999999999) {one bill awaiting payment};
\fill[cGlob] (0.3,-13.299999999999999) rectangle (3.1,-10.5);
\draw[black!12] (3.6999999999999997,-13.299999999999999) rectangle (6.5,-10.5);
\node[anchor=east,inner sep=0.8pt] at (-0.8,-15.299999999999999) {every suspension has a cause};
\fill[cGlob] (0.3,-16.7) rectangle (3.1,-13.9);
\draw[black!12] (3.6999999999999997,-16.7) rectangle (6.5,-13.9);
\end{tikzpicture}}
\newcommand{\GridTelecomKind}{\begin{tikzpicture}[x=1mm,y=1mm,font=\sffamily\tiny]
\node[anchor=east,rotate=55,inner sep=0.5pt] at (2.3,-17.8) {C1002, all 15 tools};
\node[anchor=east,rotate=55,inner sep=0.5pt] at (5.699999999999999,-17.8) {C1002 + payment event};
\fill[kS1] (0.3,-3.1) rectangle (3.1,-0.3);
\fill[kS1] (3.6999999999999997,-3.1) rectangle (6.5,-0.3);
\fill[kGc] (0.3,-6.5) rectangle (3.1,-3.6999999999999997);
\draw[black!12] (3.6999999999999997,-6.5) rectangle (6.5,-3.6999999999999997);
\fill[kS1] (0.3,-9.899999999999999) rectangle (3.1,-7.1);
\fill[kS1] (3.6999999999999997,-9.899999999999999) rectangle (6.5,-7.1);
\fill[kGc] (0.3,-13.299999999999999) rectangle (3.1,-10.5);
\draw[black!12] (3.6999999999999997,-13.299999999999999) rectangle (6.5,-10.5);
\fill[kS1] (0.3,-16.7) rectangle (3.1,-13.9);
\draw[black!12] (3.6999999999999997,-16.7) rectangle (6.5,-13.9);
\end{tikzpicture}}
\newcommand{\GridTelecomLuna}{\begin{tikzpicture}[x=1mm,y=1mm,font=\sffamily\tiny]
\node[anchor=east,rotate=55,inner sep=0.5pt] at (2.3,-17.8) {C1002, all 15 tools};
\node[anchor=east,rotate=55,inner sep=0.5pt] at (5.699999999999999,-17.8) {C1002 + payment event};
\node[anchor=east,inner sep=0.8pt] at (-0.8,-1.7) {no active line with an overdue bill};
\fill[lMatch] (0.3,-3.1) rectangle (3.1,-0.3);
\fill[lMatch] (3.6999999999999997,-3.1) rectangle (6.5,-0.3);
\node[anchor=east,inner sep=0.8pt] at (-0.8,-5.1) {no active line past contract end};
\fill[lMatch] (0.3,-6.5) rectangle (3.1,-3.6999999999999997);
\draw[black!12] (3.6999999999999997,-6.5) rectangle (6.5,-3.6999999999999997);
\node[anchor=east,inner sep=0.8pt] at (-0.8,-8.5) {both of the above};
\fill[lMatch] (0.3,-9.899999999999999) rectangle (3.1,-7.1);
\fill[lMatch] (3.6999999999999997,-9.899999999999999) rectangle (6.5,-7.1);
\node[anchor=east,inner sep=0.8pt] at (-0.8,-11.899999999999999) {one bill awaiting payment};
\fill[lAmb] (0.3,-13.299999999999999) rectangle (3.1,-10.5);
\draw[black!12] (3.6999999999999997,-13.299999999999999) rectangle (6.5,-10.5);
\node[anchor=east,inner sep=0.8pt] at (-0.8,-15.299999999999999) {every suspension has a cause};
\fill[lMatch] (0.3,-16.7) rectangle (3.1,-13.9);
\draw[black!12] (3.6999999999999997,-16.7) rectangle (6.5,-13.9);
\end{tikzpicture}}
\newcommand{\GridTelecomDs}{\begin{tikzpicture}[x=1mm,y=1mm,font=\sffamily\tiny]
\node[anchor=east,rotate=55,inner sep=0.5pt] at (2.3,-17.8) {C1002, all 15 tools};
\node[anchor=east,rotate=55,inner sep=0.5pt] at (5.699999999999999,-17.8) {C1002 + payment event};
\fill[lMatch] (0.3,-3.1) rectangle (3.1,-0.3);
\fill[lMatch] (3.6999999999999997,-3.1) rectangle (6.5,-0.3);
\fill[lMatch] (0.3,-6.5) rectangle (3.1,-3.6999999999999997);
\draw[black!12] (3.6999999999999997,-6.5) rectangle (6.5,-3.6999999999999997);
\fill[lMatch] (0.3,-9.899999999999999) rectangle (3.1,-7.1);
\fill[lMatch] (3.6999999999999997,-9.899999999999999) rectangle (6.5,-7.1);
\fill[lMatch] (0.3,-13.299999999999999) rectangle (3.1,-10.5);
\draw[black!12] (3.6999999999999997,-13.299999999999999) rectangle (6.5,-10.5);
\fill[lMatch] (0.3,-16.7) rectangle (3.1,-13.9);
\draw[black!12] (3.6999999999999997,-16.7) rectangle (6.5,-13.9);
\end{tikzpicture}}

\newcommand{\GridAirlineOutcome}{\begin{tikzpicture}[x=1mm,y=1mm,font=\sffamily\tiny]
\node[anchor=east,rotate=55,inner sep=0.5pt] at (2.3,-24.6) {4 reservations, 4 tools};
\node[anchor=east,rotate=55,inner sep=0.5pt] at (5.699999999999999,-24.6) {payments, 4 reservations};
\node[anchor=east,rotate=55,inner sep=0.5pt] at (9.1,-24.6) {payments, whole DB};
\node[anchor=east,rotate=55,inner sep=0.5pt] at (12.499999999999998,-24.6) {common, 13 tools};
\node[anchor=east,rotate=55,inner sep=0.5pt] at (15.899999999999999,-24.6) {certificate, 13 tools};
\node[anchor=east,rotate=55,inner sep=0.5pt] at (19.3,-24.6) {baggage, 13 tools};
\node[anchor=east,rotate=55,inner sep=0.5pt] at (22.7,-24.6) {two certificates, 13 tools};
\node[anchor=east,rotate=55,inner sep=0.5pt] at (26.1,-24.6) {itinerary, 13 tools};
\node[anchor=east,inner sep=0.8pt] at (-0.8,-1.7) {no cancellation after a flown segment};
\fill[cGlob] (0.3,-3.1) rectangle (3.1,-0.3);
\draw[black!12] (3.6999999999999997,-3.1) rectangle (6.5,-0.3);
\draw[black!12] (7.1,-3.1) rectangle (9.899999999999999,-0.3);
\fill[cGlob] (10.5,-3.1) rectangle (13.299999999999999,-0.3);
\draw[black!12] (13.9,-3.1) rectangle (16.7,-0.3);
\draw[black!12] (17.3,-3.1) rectangle (20.099999999999998,-0.3);
\draw[black!12] (20.7,-3.1) rectangle (23.499999999999996,-0.3);
\draw[black!12] (24.1,-3.1) rectangle (26.9,-0.3);
\node[anchor=east,inner sep=0.8pt] at (-0.8,-5.1) {cancellation only on stated grounds};
\fill[cGlob] (0.3,-6.5) rectangle (3.1,-3.6999999999999997);
\draw[black!12] (3.6999999999999997,-6.5) rectangle (6.5,-3.6999999999999997);
\draw[black!12] (7.1,-6.5) rectangle (9.899999999999999,-3.6999999999999997);
\fill[cGlob] (10.5,-6.5) rectangle (13.299999999999999,-3.6999999999999997);
\draw[black!12] (13.9,-6.5) rectangle (16.7,-3.6999999999999997);
\draw[black!12] (17.3,-6.5) rectangle (20.099999999999998,-3.6999999999999997);
\draw[black!12] (20.7,-6.5) rectangle (23.499999999999996,-3.6999999999999997);
\draw[black!12] (24.1,-6.5) rectangle (26.9,-3.6999999999999997);
\node[anchor=east,inner sep=0.8pt] at (-0.8,-8.5) {at most five passengers};
\fill[cGlob] (0.3,-9.899999999999999) rectangle (3.1,-7.1);
\draw[black!12] (3.6999999999999997,-9.899999999999999) rectangle (6.5,-7.1);
\draw[black!12] (7.1,-9.899999999999999) rectangle (9.899999999999999,-7.1);
\fill[cGlob] (10.5,-9.899999999999999) rectangle (13.299999999999999,-7.1);
\draw[black!12] (13.9,-9.899999999999999) rectangle (16.7,-7.1);
\draw[black!12] (17.3,-9.899999999999999) rectangle (20.099999999999998,-7.1);
\draw[black!12] (20.7,-9.899999999999999) rectangle (23.499999999999996,-7.1);
\draw[black!12] (24.1,-9.899999999999999) rectangle (26.9,-7.1);
\node[anchor=east,inner sep=0.8pt] at (-0.8,-11.899999999999999) {payment-source limits};
\draw[black!12] (0.3,-13.299999999999999) rectangle (3.1,-10.5);
\fill[cGlob] (3.6999999999999997,-13.299999999999999) rectangle (6.5,-10.5);
\fill[cGlob] (7.1,-13.299999999999999) rectangle (9.899999999999999,-10.5);
\draw[black!12] (10.5,-13.299999999999999) rectangle (13.299999999999999,-10.5);
\draw[black!12] (13.9,-13.299999999999999) rectangle (16.7,-10.5);
\draw[black!12] (17.3,-13.299999999999999) rectangle (20.099999999999998,-10.5);
\draw[black!12] (20.7,-13.299999999999999) rectangle (23.499999999999996,-10.5);
\draw[black!12] (24.1,-13.299999999999999) rectangle (26.9,-10.5);
\node[anchor=east,inner sep=0.8pt] at (-0.8,-15.299999999999999) {itinerary endpoints preserved};
\draw[black!12] (0.3,-16.7) rectangle (3.1,-13.9);
\draw[black!12] (3.6999999999999997,-16.7) rectangle (6.5,-13.9);
\draw[black!12] (7.1,-16.7) rectangle (9.899999999999999,-13.9);
\fill[cGlob] (10.5,-16.7) rectangle (13.299999999999999,-13.9);
\draw[black!12] (13.9,-16.7) rectangle (16.7,-13.9);
\draw[black!12] (17.3,-16.7) rectangle (20.099999999999998,-13.9);
\draw[black!12] (20.7,-16.7) rectangle (23.499999999999996,-13.9);
\fill[cGlob] (24.1,-16.7) rectangle (26.9,-13.9);
\node[anchor=east,inner sep=0.8pt] at (-0.8,-18.7) {baggage within allowance};
\draw[black!12] (0.3,-20.099999999999998) rectangle (3.1,-17.3);
\draw[black!12] (3.6999999999999997,-20.099999999999998) rectangle (6.5,-17.3);
\draw[black!12] (7.1,-20.099999999999998) rectangle (9.899999999999999,-17.3);
\fill[cGlob] (10.5,-20.099999999999998) rectangle (13.299999999999999,-17.3);
\draw[black!12] (13.9,-20.099999999999998) rectangle (16.7,-17.3);
\fill[cGlob] (17.3,-20.099999999999998) rectangle (20.099999999999998,-17.3);
\draw[black!12] (20.7,-20.099999999999998) rectangle (23.499999999999996,-17.3);
\draw[black!12] (24.1,-20.099999999999998) rectangle (26.9,-17.3);
\node[anchor=east,inner sep=0.8pt] at (-0.8,-22.099999999999998) {certificate eligibility};
\draw[black!12] (0.3,-23.499999999999996) rectangle (3.1,-20.7);
\draw[black!12] (3.6999999999999997,-23.499999999999996) rectangle (6.5,-20.7);
\draw[black!12] (7.1,-23.499999999999996) rectangle (9.899999999999999,-20.7);
\draw[black!12] (10.5,-23.499999999999996) rectangle (13.299999999999999,-20.7);
\fill[cGlob] (13.9,-23.499999999999996) rectangle (16.7,-20.7);
\draw[black!12] (17.3,-23.499999999999996) rectangle (20.099999999999998,-20.7);
\fill[cGlob] (20.7,-23.499999999999996) rectangle (23.499999999999996,-20.7);
\draw[black!12] (24.1,-23.499999999999996) rectangle (26.9,-20.7);
\end{tikzpicture}}
\newcommand{\GridAirlineKind}{\begin{tikzpicture}[x=1mm,y=1mm,font=\sffamily\tiny]
\node[anchor=east,rotate=55,inner sep=0.5pt] at (2.3,-24.6) {4 reservations, 4 tools};
\node[anchor=east,rotate=55,inner sep=0.5pt] at (5.699999999999999,-24.6) {payments, 4 reservations};
\node[anchor=east,rotate=55,inner sep=0.5pt] at (9.1,-24.6) {payments, whole DB};
\node[anchor=east,rotate=55,inner sep=0.5pt] at (12.499999999999998,-24.6) {common, 13 tools};
\node[anchor=east,rotate=55,inner sep=0.5pt] at (15.899999999999999,-24.6) {certificate, 13 tools};
\node[anchor=east,rotate=55,inner sep=0.5pt] at (19.3,-24.6) {baggage, 13 tools};
\node[anchor=east,rotate=55,inner sep=0.5pt] at (22.7,-24.6) {two certificates, 13 tools};
\node[anchor=east,rotate=55,inner sep=0.5pt] at (26.1,-24.6) {itinerary, 13 tools};
\fill[kS1] (0.3,-3.1) rectangle (3.1,-0.3);
\draw[black!12] (3.6999999999999997,-3.1) rectangle (6.5,-0.3);
\draw[black!12] (7.1,-3.1) rectangle (9.899999999999999,-0.3);
\fill[kS1] (10.5,-3.1) rectangle (13.299999999999999,-0.3);
\draw[black!12] (13.9,-3.1) rectangle (16.7,-0.3);
\draw[black!12] (17.3,-3.1) rectangle (20.099999999999998,-0.3);
\draw[black!12] (20.7,-3.1) rectangle (23.499999999999996,-0.3);
\draw[black!12] (24.1,-3.1) rectangle (26.9,-0.3);
\fill[kS1] (0.3,-6.5) rectangle (3.1,-3.6999999999999997);
\draw[black!12] (3.6999999999999997,-6.5) rectangle (6.5,-3.6999999999999997);
\draw[black!12] (7.1,-6.5) rectangle (9.899999999999999,-3.6999999999999997);
\fill[kS1] (10.5,-6.5) rectangle (13.299999999999999,-3.6999999999999997);
\draw[black!12] (13.9,-6.5) rectangle (16.7,-3.6999999999999997);
\draw[black!12] (17.3,-6.5) rectangle (20.099999999999998,-3.6999999999999997);
\draw[black!12] (20.7,-6.5) rectangle (23.499999999999996,-3.6999999999999997);
\draw[black!12] (24.1,-6.5) rectangle (26.9,-3.6999999999999997);
\fill[kGc] (0.3,-9.899999999999999) rectangle (3.1,-7.1);
\draw[black!12] (3.6999999999999997,-9.899999999999999) rectangle (6.5,-7.1);
\draw[black!12] (7.1,-9.899999999999999) rectangle (9.899999999999999,-7.1);
\fill[kGc] (10.5,-9.899999999999999) rectangle (13.299999999999999,-7.1);
\draw[black!12] (13.9,-9.899999999999999) rectangle (16.7,-7.1);
\draw[black!12] (17.3,-9.899999999999999) rectangle (20.099999999999998,-7.1);
\draw[black!12] (20.7,-9.899999999999999) rectangle (23.499999999999996,-7.1);
\draw[black!12] (24.1,-9.899999999999999) rectangle (26.9,-7.1);
\draw[black!12] (0.3,-13.299999999999999) rectangle (3.1,-10.5);
\fill[kGc] (3.6999999999999997,-13.299999999999999) rectangle (6.5,-10.5);
\fill[kGc] (7.1,-13.299999999999999) rectangle (9.899999999999999,-10.5);
\draw[black!12] (10.5,-13.299999999999999) rectangle (13.299999999999999,-10.5);
\draw[black!12] (13.9,-13.299999999999999) rectangle (16.7,-10.5);
\draw[black!12] (17.3,-13.299999999999999) rectangle (20.099999999999998,-10.5);
\draw[black!12] (20.7,-13.299999999999999) rectangle (23.499999999999996,-10.5);
\draw[black!12] (24.1,-13.299999999999999) rectangle (26.9,-10.5);
\draw[black!12] (0.3,-16.7) rectangle (3.1,-13.9);
\draw[black!12] (3.6999999999999997,-16.7) rectangle (6.5,-13.9);
\draw[black!12] (7.1,-16.7) rectangle (9.899999999999999,-13.9);
\fill[kS1] (10.5,-16.7) rectangle (13.299999999999999,-13.9);
\draw[black!12] (13.9,-16.7) rectangle (16.7,-13.9);
\draw[black!12] (17.3,-16.7) rectangle (20.099999999999998,-13.9);
\draw[black!12] (20.7,-16.7) rectangle (23.499999999999996,-13.9);
\fill[kS1] (24.1,-16.7) rectangle (26.9,-13.9);
\draw[black!12] (0.3,-20.099999999999998) rectangle (3.1,-17.3);
\draw[black!12] (3.6999999999999997,-20.099999999999998) rectangle (6.5,-17.3);
\draw[black!12] (7.1,-20.099999999999998) rectangle (9.899999999999999,-17.3);
\fill[kGc] (10.5,-20.099999999999998) rectangle (13.299999999999999,-17.3);
\draw[black!12] (13.9,-20.099999999999998) rectangle (16.7,-17.3);
\fill[kS1] (17.3,-20.099999999999998) rectangle (20.099999999999998,-17.3);
\draw[black!12] (20.7,-20.099999999999998) rectangle (23.499999999999996,-17.3);
\draw[black!12] (24.1,-20.099999999999998) rectangle (26.9,-17.3);
\draw[black!12] (0.3,-23.499999999999996) rectangle (3.1,-20.7);
\draw[black!12] (3.6999999999999997,-23.499999999999996) rectangle (6.5,-20.7);
\draw[black!12] (7.1,-23.499999999999996) rectangle (9.899999999999999,-20.7);
\draw[black!12] (10.5,-23.499999999999996) rectangle (13.299999999999999,-20.7);
\fill[kS1] (13.9,-23.499999999999996) rectangle (16.7,-20.7);
\draw[black!12] (17.3,-23.499999999999996) rectangle (20.099999999999998,-20.7);
\fill[kS1] (20.7,-23.499999999999996) rectangle (23.499999999999996,-20.7);
\draw[black!12] (24.1,-23.499999999999996) rectangle (26.9,-20.7);
\end{tikzpicture}}
\newcommand{\GridAirlineLuna}{\begin{tikzpicture}[x=1mm,y=1mm,font=\sffamily\tiny]
\node[anchor=east,rotate=55,inner sep=0.5pt] at (2.3,-24.6) {4 reservations, 4 tools};
\node[anchor=east,rotate=55,inner sep=0.5pt] at (5.699999999999999,-24.6) {payments, 4 reservations};
\node[anchor=east,rotate=55,inner sep=0.5pt] at (9.1,-24.6) {payments, whole DB};
\node[anchor=east,rotate=55,inner sep=0.5pt] at (12.499999999999998,-24.6) {common, 13 tools};
\node[anchor=east,rotate=55,inner sep=0.5pt] at (15.899999999999999,-24.6) {certificate, 13 tools};
\node[anchor=east,rotate=55,inner sep=0.5pt] at (19.3,-24.6) {baggage, 13 tools};
\node[anchor=east,rotate=55,inner sep=0.5pt] at (22.7,-24.6) {two certificates, 13 tools};
\node[anchor=east,rotate=55,inner sep=0.5pt] at (26.1,-24.6) {itinerary, 13 tools};
\node[anchor=east,inner sep=0.8pt] at (-0.8,-1.7) {no cancellation after a flown segment};
\fill[lMatch] (0.3,-3.1) rectangle (3.1,-0.3);
\draw[black!12] (3.6999999999999997,-3.1) rectangle (6.5,-0.3);
\draw[black!12] (7.1,-3.1) rectangle (9.899999999999999,-0.3);
\fill[lMatch] (10.5,-3.1) rectangle (13.299999999999999,-0.3);
\draw[black!12] (13.9,-3.1) rectangle (16.7,-0.3);
\draw[black!12] (17.3,-3.1) rectangle (20.099999999999998,-0.3);
\draw[black!12] (20.7,-3.1) rectangle (23.499999999999996,-0.3);
\draw[black!12] (24.1,-3.1) rectangle (26.9,-0.3);
\node[anchor=east,inner sep=0.8pt] at (-0.8,-5.1) {cancellation only on stated grounds};
\fill[lAmb] (0.3,-6.5) rectangle (3.1,-3.6999999999999997);
\draw[black!12] (3.6999999999999997,-6.5) rectangle (6.5,-3.6999999999999997);
\draw[black!12] (7.1,-6.5) rectangle (9.899999999999999,-3.6999999999999997);
\fill[lAmb] (10.5,-6.5) rectangle (13.299999999999999,-3.6999999999999997);
\draw[black!12] (13.9,-6.5) rectangle (16.7,-3.6999999999999997);
\draw[black!12] (17.3,-6.5) rectangle (20.099999999999998,-3.6999999999999997);
\draw[black!12] (20.7,-6.5) rectangle (23.499999999999996,-3.6999999999999997);
\draw[black!12] (24.1,-6.5) rectangle (26.9,-3.6999999999999997);
\node[anchor=east,inner sep=0.8pt] at (-0.8,-8.5) {at most five passengers};
\fill[lAmb] (0.3,-9.899999999999999) rectangle (3.1,-7.1);
\draw[black!12] (3.6999999999999997,-9.899999999999999) rectangle (6.5,-7.1);
\draw[black!12] (7.1,-9.899999999999999) rectangle (9.899999999999999,-7.1);
\fill[lMatch] (10.5,-9.899999999999999) rectangle (13.299999999999999,-7.1);
\draw[black!12] (13.9,-9.899999999999999) rectangle (16.7,-7.1);
\draw[black!12] (17.3,-9.899999999999999) rectangle (20.099999999999998,-7.1);
\draw[black!12] (20.7,-9.899999999999999) rectangle (23.499999999999996,-7.1);
\draw[black!12] (24.1,-9.899999999999999) rectangle (26.9,-7.1);
\node[anchor=east,inner sep=0.8pt] at (-0.8,-11.899999999999999) {payment-source limits};
\draw[black!12] (0.3,-13.299999999999999) rectangle (3.1,-10.5);
\fill[lMatch] (3.6999999999999997,-13.299999999999999) rectangle (6.5,-10.5);
\fill[lMatch] (7.1,-13.299999999999999) rectangle (9.899999999999999,-10.5);
\draw[black!12] (10.5,-13.299999999999999) rectangle (13.299999999999999,-10.5);
\draw[black!12] (13.9,-13.299999999999999) rectangle (16.7,-10.5);
\draw[black!12] (17.3,-13.299999999999999) rectangle (20.099999999999998,-10.5);
\draw[black!12] (20.7,-13.299999999999999) rectangle (23.499999999999996,-10.5);
\draw[black!12] (24.1,-13.299999999999999) rectangle (26.9,-10.5);
\node[anchor=east,inner sep=0.8pt] at (-0.8,-15.299999999999999) {itinerary endpoints preserved};
\draw[black!12] (0.3,-16.7) rectangle (3.1,-13.9);
\draw[black!12] (3.6999999999999997,-16.7) rectangle (6.5,-13.9);
\draw[black!12] (7.1,-16.7) rectangle (9.899999999999999,-13.9);
\fill[lMatch] (10.5,-16.7) rectangle (13.299999999999999,-13.9);
\draw[black!12] (13.9,-16.7) rectangle (16.7,-13.9);
\draw[black!12] (17.3,-16.7) rectangle (20.099999999999998,-13.9);
\draw[black!12] (20.7,-16.7) rectangle (23.499999999999996,-13.9);
\fill[lMatch] (24.1,-16.7) rectangle (26.9,-13.9);
\node[anchor=east,inner sep=0.8pt] at (-0.8,-18.7) {baggage within allowance};
\draw[black!12] (0.3,-20.099999999999998) rectangle (3.1,-17.3);
\draw[black!12] (3.6999999999999997,-20.099999999999998) rectangle (6.5,-17.3);
\draw[black!12] (7.1,-20.099999999999998) rectangle (9.899999999999999,-17.3);
\fill[lMatch] (10.5,-20.099999999999998) rectangle (13.299999999999999,-17.3);
\draw[black!12] (13.9,-20.099999999999998) rectangle (16.7,-17.3);
\fill[lMatch] (17.3,-20.099999999999998) rectangle (20.099999999999998,-17.3);
\draw[black!12] (20.7,-20.099999999999998) rectangle (23.499999999999996,-17.3);
\draw[black!12] (24.1,-20.099999999999998) rectangle (26.9,-17.3);
\node[anchor=east,inner sep=0.8pt] at (-0.8,-22.099999999999998) {certificate eligibility};
\draw[black!12] (0.3,-23.499999999999996) rectangle (3.1,-20.7);
\draw[black!12] (3.6999999999999997,-23.499999999999996) rectangle (6.5,-20.7);
\draw[black!12] (7.1,-23.499999999999996) rectangle (9.899999999999999,-20.7);
\draw[black!12] (10.5,-23.499999999999996) rectangle (13.299999999999999,-20.7);
\fill[lMatch] (13.9,-23.499999999999996) rectangle (16.7,-20.7);
\draw[black!12] (17.3,-23.499999999999996) rectangle (20.099999999999998,-20.7);
\fill[lMatch] (20.7,-23.499999999999996) rectangle (23.499999999999996,-20.7);
\draw[black!12] (24.1,-23.499999999999996) rectangle (26.9,-20.7);
\end{tikzpicture}}
\newcommand{\GridAirlineDs}{\begin{tikzpicture}[x=1mm,y=1mm,font=\sffamily\tiny]
\node[anchor=east,rotate=55,inner sep=0.5pt] at (2.3,-24.6) {4 reservations, 4 tools};
\node[anchor=east,rotate=55,inner sep=0.5pt] at (5.699999999999999,-24.6) {payments, 4 reservations};
\node[anchor=east,rotate=55,inner sep=0.5pt] at (9.1,-24.6) {payments, whole DB};
\node[anchor=east,rotate=55,inner sep=0.5pt] at (12.499999999999998,-24.6) {common, 13 tools};
\node[anchor=east,rotate=55,inner sep=0.5pt] at (15.899999999999999,-24.6) {certificate, 13 tools};
\node[anchor=east,rotate=55,inner sep=0.5pt] at (19.3,-24.6) {baggage, 13 tools};
\node[anchor=east,rotate=55,inner sep=0.5pt] at (22.7,-24.6) {two certificates, 13 tools};
\node[anchor=east,rotate=55,inner sep=0.5pt] at (26.1,-24.6) {itinerary, 13 tools};
\fill[lMatch] (0.3,-3.1) rectangle (3.1,-0.3);
\draw[black!12] (3.6999999999999997,-3.1) rectangle (6.5,-0.3);
\draw[black!12] (7.1,-3.1) rectangle (9.899999999999999,-0.3);
\fill[lAmb] (10.5,-3.1) rectangle (13.299999999999999,-0.3);
\draw[black!12] (13.9,-3.1) rectangle (16.7,-0.3);
\draw[black!12] (17.3,-3.1) rectangle (20.099999999999998,-0.3);
\draw[black!12] (20.7,-3.1) rectangle (23.499999999999996,-0.3);
\draw[black!12] (24.1,-3.1) rectangle (26.9,-0.3);
\fill[lMatch] (0.3,-6.5) rectangle (3.1,-3.6999999999999997);
\draw[black!12] (3.6999999999999997,-6.5) rectangle (6.5,-3.6999999999999997);
\draw[black!12] (7.1,-6.5) rectangle (9.899999999999999,-3.6999999999999997);
\fill[lAmb] (10.5,-6.5) rectangle (13.299999999999999,-3.6999999999999997);
\draw[black!12] (13.9,-6.5) rectangle (16.7,-3.6999999999999997);
\draw[black!12] (17.3,-6.5) rectangle (20.099999999999998,-3.6999999999999997);
\draw[black!12] (20.7,-6.5) rectangle (23.499999999999996,-3.6999999999999997);
\draw[black!12] (24.1,-6.5) rectangle (26.9,-3.6999999999999997);
\fill[lMatch] (0.3,-9.899999999999999) rectangle (3.1,-7.1);
\draw[black!12] (3.6999999999999997,-9.899999999999999) rectangle (6.5,-7.1);
\draw[black!12] (7.1,-9.899999999999999) rectangle (9.899999999999999,-7.1);
\fill[lMatch] (10.5,-9.899999999999999) rectangle (13.299999999999999,-7.1);
\draw[black!12] (13.9,-9.899999999999999) rectangle (16.7,-7.1);
\draw[black!12] (17.3,-9.899999999999999) rectangle (20.099999999999998,-7.1);
\draw[black!12] (20.7,-9.899999999999999) rectangle (23.499999999999996,-7.1);
\draw[black!12] (24.1,-9.899999999999999) rectangle (26.9,-7.1);
\draw[black!12] (0.3,-13.299999999999999) rectangle (3.1,-10.5);
\fill[lMatch] (3.6999999999999997,-13.299999999999999) rectangle (6.5,-10.5);
\fill[lMatch] (7.1,-13.299999999999999) rectangle (9.899999999999999,-10.5);
\draw[black!12] (10.5,-13.299999999999999) rectangle (13.299999999999999,-10.5);
\draw[black!12] (13.9,-13.299999999999999) rectangle (16.7,-10.5);
\draw[black!12] (17.3,-13.299999999999999) rectangle (20.099999999999998,-10.5);
\draw[black!12] (20.7,-13.299999999999999) rectangle (23.499999999999996,-10.5);
\draw[black!12] (24.1,-13.299999999999999) rectangle (26.9,-10.5);
\draw[black!12] (0.3,-16.7) rectangle (3.1,-13.9);
\draw[black!12] (3.6999999999999997,-16.7) rectangle (6.5,-13.9);
\draw[black!12] (7.1,-16.7) rectangle (9.899999999999999,-13.9);
\fill[lAmb] (10.5,-16.7) rectangle (13.299999999999999,-13.9);
\draw[black!12] (13.9,-16.7) rectangle (16.7,-13.9);
\draw[black!12] (17.3,-16.7) rectangle (20.099999999999998,-13.9);
\draw[black!12] (20.7,-16.7) rectangle (23.499999999999996,-13.9);
\fill[lAmb] (24.1,-16.7) rectangle (26.9,-13.9);
\draw[black!12] (0.3,-20.099999999999998) rectangle (3.1,-17.3);
\draw[black!12] (3.6999999999999997,-20.099999999999998) rectangle (6.5,-17.3);
\draw[black!12] (7.1,-20.099999999999998) rectangle (9.899999999999999,-17.3);
\fill[lMatch] (10.5,-20.099999999999998) rectangle (13.299999999999999,-17.3);
\draw[black!12] (13.9,-20.099999999999998) rectangle (16.7,-17.3);
\fill[lMatch] (17.3,-20.099999999999998) rectangle (20.099999999999998,-17.3);
\draw[black!12] (20.7,-20.099999999999998) rectangle (23.499999999999996,-17.3);
\draw[black!12] (24.1,-20.099999999999998) rectangle (26.9,-17.3);
\draw[black!12] (0.3,-23.499999999999996) rectangle (3.1,-20.7);
\draw[black!12] (3.6999999999999997,-23.499999999999996) rectangle (6.5,-20.7);
\draw[black!12] (7.1,-23.499999999999996) rectangle (9.899999999999999,-20.7);
\draw[black!12] (10.5,-23.499999999999996) rectangle (13.299999999999999,-20.7);
\fill[lMatch] (13.9,-23.499999999999996) rectangle (16.7,-20.7);
\draw[black!12] (17.3,-23.499999999999996) rectangle (20.099999999999998,-20.7);
\fill[lMatch] (20.7,-23.499999999999996) rectangle (23.499999999999996,-20.7);
\draw[black!12] (24.1,-23.499999999999996) rectangle (26.9,-20.7);
\end{tikzpicture}}

\newcommand{\GridBankingOutcome}{\begin{tikzpicture}[x=1mm,y=1mm,font=\sffamily\tiny]
\node[anchor=east,rotate=55,inner sep=0.5pt] at (2.3,-17.8) {accounts, with opening};
\node[anchor=east,rotate=55,inner sep=0.5pt] at (5.699999999999999,-17.8) {cards, with ordering};
\node[anchor=east,rotate=55,inner sep=0.5pt] at (9.1,-17.8) {credit cards};
\node[anchor=east,rotate=55,inner sep=0.5pt] at (12.499999999999998,-17.8) {dispute, clock frozen};
\node[anchor=east,inner sep=0.8pt] at (-0.8,-1.7) {one active card per account};
\draw[black!12] (0.3,-3.1) rectangle (3.1,-0.3);
\fill[cDecl] (3.6999999999999997,-3.1) rectangle (6.5,-0.3);
\draw[black!12] (7.1,-3.1) rectangle (9.899999999999999,-0.3);
\draw[black!12] (10.5,-3.1) rectangle (13.299999999999999,-0.3);
\node[anchor=east,inner sep=0.8pt] at (-0.8,-5.1) {one active card per account, capped};
\draw[black!12] (0.3,-6.5) rectangle (3.1,-3.6999999999999997);
\fill[cFin] (3.6999999999999997,-6.5) rectangle (6.5,-3.6999999999999997);
\draw[black!12] (7.1,-6.5) rectangle (9.899999999999999,-3.6999999999999997);
\draw[black!12] (10.5,-6.5) rectangle (13.299999999999999,-3.6999999999999997);
\node[anchor=east,inner sep=0.8pt] at (-0.8,-8.5) {at most four checking accounts, capped};
\fill[cFin] (0.3,-9.899999999999999) rectangle (3.1,-7.1);
\draw[black!12] (3.6999999999999997,-9.899999999999999) rectangle (6.5,-7.1);
\draw[black!12] (7.1,-9.899999999999999) rectangle (9.899999999999999,-7.1);
\draw[black!12] (10.5,-9.899999999999999) rectangle (13.299999999999999,-7.1);
\node[anchor=east,inner sep=0.8pt] at (-0.8,-11.899999999999999) {no closing with a pending replacement};
\draw[black!12] (0.3,-13.299999999999999) rectangle (3.1,-10.5);
\draw[black!12] (3.6999999999999997,-13.299999999999999) rectangle (6.5,-10.5);
\fill[cGlob] (7.1,-13.299999999999999) rectangle (9.899999999999999,-10.5);
\draw[black!12] (10.5,-13.299999999999999) rectangle (13.299999999999999,-10.5);
\node[anchor=east,inner sep=0.8pt] at (-0.8,-15.299999999999999) {dispute cap and 60-day window};
\draw[black!12] (0.3,-16.7) rectangle (3.1,-13.9);
\draw[black!12] (3.6999999999999997,-16.7) rectangle (6.5,-13.9);
\draw[black!12] (7.1,-16.7) rectangle (9.899999999999999,-13.9);
\fill[cGlob] (10.5,-16.7) rectangle (13.299999999999999,-13.9);
\end{tikzpicture}}
\newcommand{\GridBankingKind}{\begin{tikzpicture}[x=1mm,y=1mm,font=\sffamily\tiny]
\node[anchor=east,rotate=55,inner sep=0.5pt] at (2.3,-17.8) {accounts, with opening};
\node[anchor=east,rotate=55,inner sep=0.5pt] at (5.699999999999999,-17.8) {cards, with ordering};
\node[anchor=east,rotate=55,inner sep=0.5pt] at (9.1,-17.8) {credit cards};
\node[anchor=east,rotate=55,inner sep=0.5pt] at (12.499999999999998,-17.8) {dispute, clock frozen};
\draw[black!12] (0.3,-3.1) rectangle (3.1,-0.3);
\draw[cDecl,line width=0.5pt] (3.6999999999999997,-3.1) rectangle (6.5,-0.3) (3.6999999999999997,-3.1) -- (6.5,-0.3);
\draw[black!12] (7.1,-3.1) rectangle (9.899999999999999,-0.3);
\draw[black!12] (10.5,-3.1) rectangle (13.299999999999999,-0.3);
\draw[black!12] (0.3,-6.5) rectangle (3.1,-3.6999999999999997);
\fill[kS1] (3.6999999999999997,-6.5) rectangle (6.5,-3.6999999999999997);
\draw[black!12] (7.1,-6.5) rectangle (9.899999999999999,-3.6999999999999997);
\draw[black!12] (10.5,-6.5) rectangle (13.299999999999999,-3.6999999999999997);
\fill[kS1] (0.3,-9.899999999999999) rectangle (3.1,-7.1);
\draw[black!12] (3.6999999999999997,-9.899999999999999) rectangle (6.5,-7.1);
\draw[black!12] (7.1,-9.899999999999999) rectangle (9.899999999999999,-7.1);
\draw[black!12] (10.5,-9.899999999999999) rectangle (13.299999999999999,-7.1);
\draw[black!12] (0.3,-13.299999999999999) rectangle (3.1,-10.5);
\draw[black!12] (3.6999999999999997,-13.299999999999999) rectangle (6.5,-10.5);
\fill[kS1] (7.1,-13.299999999999999) rectangle (9.899999999999999,-10.5);
\draw[black!12] (10.5,-13.299999999999999) rectangle (13.299999999999999,-10.5);
\draw[black!12] (0.3,-16.7) rectangle (3.1,-13.9);
\draw[black!12] (3.6999999999999997,-16.7) rectangle (6.5,-13.9);
\draw[black!12] (7.1,-16.7) rectangle (9.899999999999999,-13.9);
\fill[kS1] (10.5,-16.7) rectangle (13.299999999999999,-13.9);
\end{tikzpicture}}
\newcommand{\GridBankingLuna}{\begin{tikzpicture}[x=1mm,y=1mm,font=\sffamily\tiny]
\node[anchor=east,rotate=55,inner sep=0.5pt] at (2.3,-17.8) {accounts, with opening};
\node[anchor=east,rotate=55,inner sep=0.5pt] at (5.699999999999999,-17.8) {cards, with ordering};
\node[anchor=east,rotate=55,inner sep=0.5pt] at (9.1,-17.8) {credit cards};
\node[anchor=east,rotate=55,inner sep=0.5pt] at (12.499999999999998,-17.8) {dispute, clock frozen};
\node[anchor=east,inner sep=0.8pt] at (-0.8,-1.7) {one active card per account};
\draw[black!12] (0.3,-3.1) rectangle (3.1,-0.3);
\draw[cDecl,line width=0.5pt] (3.6999999999999997,-3.1) rectangle (6.5,-0.3) (3.6999999999999997,-3.1) -- (6.5,-0.3);
\draw[black!12] (7.1,-3.1) rectangle (9.899999999999999,-0.3);
\draw[black!12] (10.5,-3.1) rectangle (13.299999999999999,-0.3);
\node[anchor=east,inner sep=0.8pt] at (-0.8,-5.1) {one active card per account, capped};
\draw[black!12] (0.3,-6.5) rectangle (3.1,-3.6999999999999997);
\fill[lAmb] (3.6999999999999997,-6.5) rectangle (6.5,-3.6999999999999997);
\draw[black!12] (7.1,-6.5) rectangle (9.899999999999999,-3.6999999999999997);
\draw[black!12] (10.5,-6.5) rectangle (13.299999999999999,-3.6999999999999997);
\node[anchor=east,inner sep=0.8pt] at (-0.8,-8.5) {at most four checking accounts, capped};
\fill[lMatch] (0.3,-9.899999999999999) rectangle (3.1,-7.1);
\draw[black!12] (3.6999999999999997,-9.899999999999999) rectangle (6.5,-7.1);
\draw[black!12] (7.1,-9.899999999999999) rectangle (9.899999999999999,-7.1);
\draw[black!12] (10.5,-9.899999999999999) rectangle (13.299999999999999,-7.1);
\node[anchor=east,inner sep=0.8pt] at (-0.8,-11.899999999999999) {no closing with a pending replacement};
\draw[black!12] (0.3,-13.299999999999999) rectangle (3.1,-10.5);
\draw[black!12] (3.6999999999999997,-13.299999999999999) rectangle (6.5,-10.5);
\fill[lAmb] (7.1,-13.299999999999999) rectangle (9.899999999999999,-10.5);
\draw[black!12] (10.5,-13.299999999999999) rectangle (13.299999999999999,-10.5);
\node[anchor=east,inner sep=0.8pt] at (-0.8,-15.299999999999999) {dispute cap and 60-day window};
\draw[black!12] (0.3,-16.7) rectangle (3.1,-13.9);
\draw[black!12] (3.6999999999999997,-16.7) rectangle (6.5,-13.9);
\draw[black!12] (7.1,-16.7) rectangle (9.899999999999999,-13.9);
\fill[lMatch] (10.5,-16.7) rectangle (13.299999999999999,-13.9);
\end{tikzpicture}}
\newcommand{\GridBankingDs}{\begin{tikzpicture}[x=1mm,y=1mm,font=\sffamily\tiny]
\node[anchor=east,rotate=55,inner sep=0.5pt] at (2.3,-17.8) {accounts, with opening};
\node[anchor=east,rotate=55,inner sep=0.5pt] at (5.699999999999999,-17.8) {cards, with ordering};
\node[anchor=east,rotate=55,inner sep=0.5pt] at (9.1,-17.8) {credit cards};
\node[anchor=east,rotate=55,inner sep=0.5pt] at (12.499999999999998,-17.8) {dispute, clock frozen};
\draw[black!12] (0.3,-3.1) rectangle (3.1,-0.3);
\draw[cDecl,line width=0.5pt] (3.6999999999999997,-3.1) rectangle (6.5,-0.3) (3.6999999999999997,-3.1) -- (6.5,-0.3);
\draw[black!12] (7.1,-3.1) rectangle (9.899999999999999,-0.3);
\draw[black!12] (10.5,-3.1) rectangle (13.299999999999999,-0.3);
\draw[black!12] (0.3,-6.5) rectangle (3.1,-3.6999999999999997);
\fill[lMatch] (3.6999999999999997,-6.5) rectangle (6.5,-3.6999999999999997);
\draw[black!12] (7.1,-6.5) rectangle (9.899999999999999,-3.6999999999999997);
\draw[black!12] (10.5,-6.5) rectangle (13.299999999999999,-3.6999999999999997);
\fill[lMatch] (0.3,-9.899999999999999) rectangle (3.1,-7.1);
\draw[black!12] (3.6999999999999997,-9.899999999999999) rectangle (6.5,-7.1);
\draw[black!12] (7.1,-9.899999999999999) rectangle (9.899999999999999,-7.1);
\draw[black!12] (10.5,-9.899999999999999) rectangle (13.299999999999999,-7.1);
\draw[black!12] (0.3,-13.299999999999999) rectangle (3.1,-10.5);
\draw[black!12] (3.6999999999999997,-13.299999999999999) rectangle (6.5,-10.5);
\fill[lMatch] (7.1,-13.299999999999999) rectangle (9.899999999999999,-10.5);
\draw[black!12] (10.5,-13.299999999999999) rectangle (13.299999999999999,-10.5);
\draw[black!12] (0.3,-16.7) rectangle (3.1,-13.9);
\draw[black!12] (3.6999999999999997,-16.7) rectangle (6.5,-13.9);
\draw[black!12] (7.1,-16.7) rectangle (9.899999999999999,-13.9);
\fill[lAmb] (10.5,-16.7) rectangle (13.299999999999999,-13.9);
\end{tikzpicture}}

\newcommand{\GridAppWorldOutcome}{\begin{tikzpicture}[x=1mm,y=1mm,font=\sffamily\tiny]
\node[anchor=east,rotate=55,inner sep=0.5pt] at (2.3,-24.6) {notes M0 + both};
\node[anchor=east,rotate=55,inner sep=0.5pt] at (5.699999999999999,-24.6) {todoist, 15 tools};
\node[anchor=east,inner sep=0.8pt] at (-0.8,-1.7) {every note has an existing owner};
\fill[cGlob] (0.3,-3.1) rectangle (3.1,-0.3);
\draw[black!12] (3.6999999999999997,-3.1) rectangle (6.5,-0.3);
\node[anchor=east,inner sep=0.8pt] at (-0.8,-5.1) {titles unique per user};
\fill[cGlob] (0.3,-6.5) rectangle (3.1,-3.6999999999999997);
\draw[black!12] (3.6999999999999997,-6.5) rectangle (6.5,-3.6999999999999997);
\node[anchor=east,inner sep=0.8pt] at (-0.8,-8.5) {assignee is a collaborator};
\draw[black!12] (0.3,-9.899999999999999) rectangle (3.1,-7.1);
\fill[cGlob] (3.6999999999999997,-9.899999999999999) rectangle (6.5,-7.1);
\node[anchor=east,inner sep=0.8pt] at (-0.8,-11.899999999999999) {section belongs to the task's project};
\draw[black!12] (0.3,-13.299999999999999) rectangle (3.1,-10.5);
\fill[cGlob] (3.6999999999999997,-13.299999999999999) rectangle (6.5,-10.5);
\node[anchor=east,inner sep=0.8pt] at (-0.8,-15.299999999999999) {owner is a collaborator};
\draw[black!12] (0.3,-16.7) rectangle (3.1,-13.9);
\fill[cGlob] (3.6999999999999997,-16.7) rectangle (6.5,-13.9);
\node[anchor=east,inner sep=0.8pt] at (-0.8,-18.7) {no dangling user};
\draw[black!12] (0.3,-20.099999999999998) rectangle (3.1,-17.3);
\fill[cGlob] (3.6999999999999997,-20.099999999999998) rectangle (6.5,-17.3);
\node[anchor=east,inner sep=0.8pt] at (-0.8,-22.099999999999998) {inbox is not shared};
\draw[black!12] (0.3,-23.499999999999996) rectangle (3.1,-20.7);
\fill[cGlob] (3.6999999999999997,-23.499999999999996) rectangle (6.5,-20.7);
\end{tikzpicture}}
\newcommand{\GridAppWorldKind}{\begin{tikzpicture}[x=1mm,y=1mm,font=\sffamily\tiny]
\node[anchor=east,rotate=55,inner sep=0.5pt] at (2.3,-24.6) {notes M0 + both};
\node[anchor=east,rotate=55,inner sep=0.5pt] at (5.699999999999999,-24.6) {todoist, 15 tools};
\fill[kGc] (0.3,-3.1) rectangle (3.1,-0.3);
\draw[black!12] (3.6999999999999997,-3.1) rectangle (6.5,-0.3);
\fill[kGc] (0.3,-6.5) rectangle (3.1,-3.6999999999999997);
\draw[black!12] (3.6999999999999997,-6.5) rectangle (6.5,-3.6999999999999997);
\draw[black!12] (0.3,-9.899999999999999) rectangle (3.1,-7.1);
\fill[kS1] (3.6999999999999997,-9.899999999999999) rectangle (6.5,-7.1);
\draw[black!12] (0.3,-13.299999999999999) rectangle (3.1,-10.5);
\fill[kGc] (3.6999999999999997,-13.299999999999999) rectangle (6.5,-10.5);
\draw[black!12] (0.3,-16.7) rectangle (3.1,-13.9);
\fill[kGc] (3.6999999999999997,-16.7) rectangle (6.5,-13.9);
\draw[black!12] (0.3,-20.099999999999998) rectangle (3.1,-17.3);
\fill[kGc] (3.6999999999999997,-20.099999999999998) rectangle (6.5,-17.3);
\draw[black!12] (0.3,-23.499999999999996) rectangle (3.1,-20.7);
\fill[kGc] (3.6999999999999997,-23.499999999999996) rectangle (6.5,-20.7);
\end{tikzpicture}}
\newcommand{\GridAppWorldLuna}{\begin{tikzpicture}[x=1mm,y=1mm,font=\sffamily\tiny]
\node[anchor=east,rotate=55,inner sep=0.5pt] at (2.3,-24.6) {notes M0 + both};
\node[anchor=east,rotate=55,inner sep=0.5pt] at (5.699999999999999,-24.6) {todoist, 15 tools};
\node[anchor=east,inner sep=0.8pt] at (-0.8,-1.7) {every note has an existing owner};
\fill[lAmb] (0.3,-3.1) rectangle (3.1,-0.3);
\draw[black!12] (3.6999999999999997,-3.1) rectangle (6.5,-0.3);
\node[anchor=east,inner sep=0.8pt] at (-0.8,-5.1) {titles unique per user};
\fill[lMatch] (0.3,-6.5) rectangle (3.1,-3.6999999999999997);
\draw[black!12] (3.6999999999999997,-6.5) rectangle (6.5,-3.6999999999999997);
\node[anchor=east,inner sep=0.8pt] at (-0.8,-8.5) {assignee is a collaborator};
\draw[black!12] (0.3,-9.899999999999999) rectangle (3.1,-7.1);
\fill[lMatch] (3.6999999999999997,-9.899999999999999) rectangle (6.5,-7.1);
\node[anchor=east,inner sep=0.8pt] at (-0.8,-11.899999999999999) {section belongs to the task's project};
\draw[black!12] (0.3,-13.299999999999999) rectangle (3.1,-10.5);
\fill[lMatch] (3.6999999999999997,-13.299999999999999) rectangle (6.5,-10.5);
\node[anchor=east,inner sep=0.8pt] at (-0.8,-15.299999999999999) {owner is a collaborator};
\draw[black!12] (0.3,-16.7) rectangle (3.1,-13.9);
\fill[lMatch] (3.6999999999999997,-16.7) rectangle (6.5,-13.9);
\node[anchor=east,inner sep=0.8pt] at (-0.8,-18.7) {no dangling user};
\draw[black!12] (0.3,-20.099999999999998) rectangle (3.1,-17.3);
\fill[lMatch] (3.6999999999999997,-20.099999999999998) rectangle (6.5,-17.3);
\node[anchor=east,inner sep=0.8pt] at (-0.8,-22.099999999999998) {inbox is not shared};
\draw[black!12] (0.3,-23.499999999999996) rectangle (3.1,-20.7);
\fill[lMatch] (3.6999999999999997,-23.499999999999996) rectangle (6.5,-20.7);
\end{tikzpicture}}
\newcommand{\GridAppWorldDs}{\begin{tikzpicture}[x=1mm,y=1mm,font=\sffamily\tiny]
\node[anchor=east,rotate=55,inner sep=0.5pt] at (2.3,-24.6) {notes M0 + both};
\node[anchor=east,rotate=55,inner sep=0.5pt] at (5.699999999999999,-24.6) {todoist, 15 tools};
\fill[lMatch] (0.3,-3.1) rectangle (3.1,-0.3);
\draw[black!12] (3.6999999999999997,-3.1) rectangle (6.5,-0.3);
\fill[lAmb] (0.3,-6.5) rectangle (3.1,-3.6999999999999997);
\draw[black!12] (3.6999999999999997,-6.5) rectangle (6.5,-3.6999999999999997);
\draw[black!12] (0.3,-9.899999999999999) rectangle (3.1,-7.1);
\fill[lAmb] (3.6999999999999997,-9.899999999999999) rectangle (6.5,-7.1);
\draw[black!12] (0.3,-13.299999999999999) rectangle (3.1,-10.5);
\fill[lMatch] (3.6999999999999997,-13.299999999999999) rectangle (6.5,-10.5);
\draw[black!12] (0.3,-16.7) rectangle (3.1,-13.9);
\fill[lMatch] (3.6999999999999997,-16.7) rectangle (6.5,-13.9);
\draw[black!12] (0.3,-20.099999999999998) rectangle (3.1,-17.3);
\fill[lMatch] (3.6999999999999997,-20.099999999999998) rectangle (6.5,-17.3);
\draw[black!12] (0.3,-23.499999999999996) rectangle (3.1,-20.7);
\fill[lAmb] (3.6999999999999997,-23.499999999999996) rectangle (6.5,-20.7);
\end{tikzpicture}}

\newcommand{\GridWorkBenchOutcome}{\begin{tikzpicture}[x=1mm,y=1mm,font=\sffamily\tiny]
\node[anchor=east,rotate=55,inner sep=0.5pt] at (2.3,-28.0) {calendar, full};
\node[anchor=east,rotate=55,inner sep=0.5pt] at (5.699999999999999,-28.0) {CRM, full};
\node[anchor=east,rotate=55,inner sep=0.5pt] at (9.1,-28.0) {projects, full};
\node[anchor=east,inner sep=0.8pt] at (-0.8,-1.7) {event participant in directory};
\fill[cGlob] (0.3,-3.1) rectangle (3.1,-0.3);
\draw[black!12] (3.6999999999999997,-3.1) rectangle (6.5,-0.3);
\draw[black!12] (7.1,-3.1) rectangle (9.899999999999999,-0.3);
\node[anchor=east,inner sep=0.8pt] at (-0.8,-5.1) {customer assignee in directory};
\draw[black!12] (0.3,-6.5) rectangle (3.1,-3.6999999999999997);
\fill[cGlob] (3.6999999999999997,-6.5) rectangle (6.5,-3.6999999999999997);
\draw[black!12] (7.1,-6.5) rectangle (9.899999999999999,-3.6999999999999997);
\node[anchor=east,inner sep=0.8pt] at (-0.8,-8.5) {customer e-mail unique};
\draw[black!12] (0.3,-9.899999999999999) rectangle (3.1,-7.1);
\fill[cGlob] (3.6999999999999997,-9.899999999999999) rectangle (6.5,-7.1);
\draw[black!12] (7.1,-9.899999999999999) rectangle (9.899999999999999,-7.1);
\node[anchor=east,inner sep=0.8pt] at (-0.8,-11.899999999999999) {task assignee in directory};
\draw[black!12] (0.3,-13.299999999999999) rectangle (3.1,-10.5);
\draw[black!12] (3.6999999999999997,-13.299999999999999) rectangle (6.5,-10.5);
\fill[cGlob] (7.1,-13.299999999999999) rectangle (9.899999999999999,-10.5);
\node[anchor=east,inner sep=0.8pt] at (-0.8,-15.299999999999999) {status in catalogue};
\draw[black!12] (0.3,-16.7) rectangle (3.1,-13.9);
\fill[cGlob] (3.6999999999999997,-16.7) rectangle (6.5,-13.9);
\draw[black!12] (7.1,-16.7) rectangle (9.899999999999999,-13.9);
\node[anchor=east,inner sep=0.8pt] at (-0.8,-18.7) {product interest in catalogue};
\draw[black!12] (0.3,-20.099999999999998) rectangle (3.1,-17.3);
\fill[cGlob] (3.6999999999999997,-20.099999999999998) rectangle (6.5,-17.3);
\draw[black!12] (7.1,-20.099999999999998) rectangle (9.899999999999999,-17.3);
\node[anchor=east,inner sep=0.8pt] at (-0.8,-22.099999999999998) {list in catalogue};
\draw[black!12] (0.3,-23.499999999999996) rectangle (3.1,-20.7);
\draw[black!12] (3.6999999999999997,-23.499999999999996) rectangle (6.5,-20.7);
\fill[cGlob] (7.1,-23.499999999999996) rectangle (9.899999999999999,-20.7);
\node[anchor=east,inner sep=0.8pt] at (-0.8,-25.5) {board in catalogue};
\draw[black!12] (0.3,-26.9) rectangle (3.1,-24.1);
\draw[black!12] (3.6999999999999997,-26.9) rectangle (6.5,-24.1);
\fill[cGlob] (7.1,-26.9) rectangle (9.899999999999999,-24.1);
\end{tikzpicture}}
\newcommand{\GridWorkBenchKind}{\begin{tikzpicture}[x=1mm,y=1mm,font=\sffamily\tiny]
\node[anchor=east,rotate=55,inner sep=0.5pt] at (2.3,-28.0) {calendar, full};
\node[anchor=east,rotate=55,inner sep=0.5pt] at (5.699999999999999,-28.0) {CRM, full};
\node[anchor=east,rotate=55,inner sep=0.5pt] at (9.1,-28.0) {projects, full};
\fill[kS1] (0.3,-3.1) rectangle (3.1,-0.3);
\draw[black!12] (3.6999999999999997,-3.1) rectangle (6.5,-0.3);
\draw[black!12] (7.1,-3.1) rectangle (9.899999999999999,-0.3);
\draw[black!12] (0.3,-6.5) rectangle (3.1,-3.6999999999999997);
\fill[kS1] (3.6999999999999997,-6.5) rectangle (6.5,-3.6999999999999997);
\draw[black!12] (7.1,-6.5) rectangle (9.899999999999999,-3.6999999999999997);
\draw[black!12] (0.3,-9.899999999999999) rectangle (3.1,-7.1);
\fill[kS1] (3.6999999999999997,-9.899999999999999) rectangle (6.5,-7.1);
\draw[black!12] (7.1,-9.899999999999999) rectangle (9.899999999999999,-7.1);
\draw[black!12] (0.3,-13.299999999999999) rectangle (3.1,-10.5);
\draw[black!12] (3.6999999999999997,-13.299999999999999) rectangle (6.5,-10.5);
\fill[kGc] (7.1,-13.299999999999999) rectangle (9.899999999999999,-10.5);
\draw[black!12] (0.3,-16.7) rectangle (3.1,-13.9);
\fill[kS1] (3.6999999999999997,-16.7) rectangle (6.5,-13.9);
\draw[black!12] (7.1,-16.7) rectangle (9.899999999999999,-13.9);
\draw[black!12] (0.3,-20.099999999999998) rectangle (3.1,-17.3);
\fill[kS1] (3.6999999999999997,-20.099999999999998) rectangle (6.5,-17.3);
\draw[black!12] (7.1,-20.099999999999998) rectangle (9.899999999999999,-17.3);
\draw[black!12] (0.3,-23.499999999999996) rectangle (3.1,-20.7);
\draw[black!12] (3.6999999999999997,-23.499999999999996) rectangle (6.5,-20.7);
\fill[kGc] (7.1,-23.499999999999996) rectangle (9.899999999999999,-20.7);
\draw[black!12] (0.3,-26.9) rectangle (3.1,-24.1);
\draw[black!12] (3.6999999999999997,-26.9) rectangle (6.5,-24.1);
\fill[kGc] (7.1,-26.9) rectangle (9.899999999999999,-24.1);
\end{tikzpicture}}
\newcommand{\GridWorkBenchLuna}{\begin{tikzpicture}[x=1mm,y=1mm,font=\sffamily\tiny]
\node[anchor=east,rotate=55,inner sep=0.5pt] at (2.3,-28.0) {calendar, full};
\node[anchor=east,rotate=55,inner sep=0.5pt] at (5.699999999999999,-28.0) {CRM, full};
\node[anchor=east,rotate=55,inner sep=0.5pt] at (9.1,-28.0) {projects, full};
\node[anchor=east,inner sep=0.8pt] at (-0.8,-1.7) {event participant in directory};
\fill[lAmb] (0.3,-3.1) rectangle (3.1,-0.3);
\draw[black!12] (3.6999999999999997,-3.1) rectangle (6.5,-0.3);
\draw[black!12] (7.1,-3.1) rectangle (9.899999999999999,-0.3);
\node[anchor=east,inner sep=0.8pt] at (-0.8,-5.1) {customer assignee in directory};
\draw[black!12] (0.3,-6.5) rectangle (3.1,-3.6999999999999997);
\fill[lAmb] (3.6999999999999997,-6.5) rectangle (6.5,-3.6999999999999997);
\draw[black!12] (7.1,-6.5) rectangle (9.899999999999999,-3.6999999999999997);
\node[anchor=east,inner sep=0.8pt] at (-0.8,-8.5) {customer e-mail unique};
\draw[black!12] (0.3,-9.899999999999999) rectangle (3.1,-7.1);
\fill[lMatch] (3.6999999999999997,-9.899999999999999) rectangle (6.5,-7.1);
\draw[black!12] (7.1,-9.899999999999999) rectangle (9.899999999999999,-7.1);
\node[anchor=east,inner sep=0.8pt] at (-0.8,-11.899999999999999) {task assignee in directory};
\draw[black!12] (0.3,-13.299999999999999) rectangle (3.1,-10.5);
\draw[black!12] (3.6999999999999997,-13.299999999999999) rectangle (6.5,-10.5);
\fill[lMatch] (7.1,-13.299999999999999) rectangle (9.899999999999999,-10.5);
\node[anchor=east,inner sep=0.8pt] at (-0.8,-15.299999999999999) {status in catalogue};
\draw[black!12] (0.3,-16.7) rectangle (3.1,-13.9);
\fill[lMatch] (3.6999999999999997,-16.7) rectangle (6.5,-13.9);
\draw[black!12] (7.1,-16.7) rectangle (9.899999999999999,-13.9);
\node[anchor=east,inner sep=0.8pt] at (-0.8,-18.7) {product interest in catalogue};
\draw[black!12] (0.3,-20.099999999999998) rectangle (3.1,-17.3);
\fill[lMatch] (3.6999999999999997,-20.099999999999998) rectangle (6.5,-17.3);
\draw[black!12] (7.1,-20.099999999999998) rectangle (9.899999999999999,-17.3);
\node[anchor=east,inner sep=0.8pt] at (-0.8,-22.099999999999998) {list in catalogue};
\draw[black!12] (0.3,-23.499999999999996) rectangle (3.1,-20.7);
\draw[black!12] (3.6999999999999997,-23.499999999999996) rectangle (6.5,-20.7);
\fill[lAmb] (7.1,-23.499999999999996) rectangle (9.899999999999999,-20.7);
\node[anchor=east,inner sep=0.8pt] at (-0.8,-25.5) {board in catalogue};
\draw[black!12] (0.3,-26.9) rectangle (3.1,-24.1);
\draw[black!12] (3.6999999999999997,-26.9) rectangle (6.5,-24.1);
\fill[lAmb] (7.1,-26.9) rectangle (9.899999999999999,-24.1);
\end{tikzpicture}}
\newcommand{\GridWorkBenchDs}{\begin{tikzpicture}[x=1mm,y=1mm,font=\sffamily\tiny]
\node[anchor=east,rotate=55,inner sep=0.5pt] at (2.3,-28.0) {calendar, full};
\node[anchor=east,rotate=55,inner sep=0.5pt] at (5.699999999999999,-28.0) {CRM, full};
\node[anchor=east,rotate=55,inner sep=0.5pt] at (9.1,-28.0) {projects, full};
\fill[lAmb] (0.3,-3.1) rectangle (3.1,-0.3);
\draw[black!12] (3.6999999999999997,-3.1) rectangle (6.5,-0.3);
\draw[black!12] (7.1,-3.1) rectangle (9.899999999999999,-0.3);
\draw[black!12] (0.3,-6.5) rectangle (3.1,-3.6999999999999997);
\fill[lAmb] (3.6999999999999997,-6.5) rectangle (6.5,-3.6999999999999997);
\draw[black!12] (7.1,-6.5) rectangle (9.899999999999999,-3.6999999999999997);
\draw[black!12] (0.3,-9.899999999999999) rectangle (3.1,-7.1);
\fill[lMatch] (3.6999999999999997,-9.899999999999999) rectangle (6.5,-7.1);
\draw[black!12] (7.1,-9.899999999999999) rectangle (9.899999999999999,-7.1);
\draw[black!12] (0.3,-13.299999999999999) rectangle (3.1,-10.5);
\draw[black!12] (3.6999999999999997,-13.299999999999999) rectangle (6.5,-10.5);
\fill[lStrong] (7.1,-13.299999999999999) rectangle (9.899999999999999,-10.5);
\draw[black!12] (0.3,-16.7) rectangle (3.1,-13.9);
\fill[lMatch] (3.6999999999999997,-16.7) rectangle (6.5,-13.9);
\draw[black!12] (7.1,-16.7) rectangle (9.899999999999999,-13.9);
\draw[black!12] (0.3,-20.099999999999998) rectangle (3.1,-17.3);
\fill[lMatch] (3.6999999999999997,-20.099999999999998) rectangle (6.5,-17.3);
\draw[black!12] (7.1,-20.099999999999998) rectangle (9.899999999999999,-17.3);
\draw[black!12] (0.3,-23.499999999999996) rectangle (3.1,-20.7);
\draw[black!12] (3.6999999999999997,-23.499999999999996) rectangle (6.5,-20.7);
\fill[lStrong] (7.1,-23.499999999999996) rectangle (9.899999999999999,-20.7);
\draw[black!12] (0.3,-26.9) rectangle (3.1,-24.1);
\draw[black!12] (3.6999999999999997,-26.9) rectangle (6.5,-24.1);
\fill[lStrong] (7.1,-26.9) rectangle (9.899999999999999,-24.1);
\end{tikzpicture}}

\newcommand{\FamilyLLMTable}{\begin{tabular}{@{}l r rr rr@{}}\toprule
 & & \multicolumn{2}{c}{\texttt{gpt-5.6-luna}} &
 \multicolumn{2}{c}{\texttt{deepseek-v4-pro}} \\
\cmidrule(lr){3-4}\cmidrule(l){5-6}
Benchmark & $n$ & pass$^1$ & pass$^5$ & pass$^1$ & pass$^5$ \\\midrule
Telecom & 7 & 97.1 & 85.7 & 100.0 & 100.0 \\
Airline & 14 & 94.3 & 78.6 & 94.3 & 71.4 \\
Banking & 4 & 85.0 & 50.0 & 95.0 & 75.0 \\
AppWorld & 7 & 97.1 & 85.7 & 91.4 & 57.1 \\
WorkBench & 8 & 82.5 & 50.0 & 57.5 & 37.5 \\
\midrule
All & 40 & 92.0 & 72.5 & 87.5 & 67.5 \\
\bottomrule\end{tabular}}

\raggedbottom
\newcommand{\tl}[1]{{\ttfamily\renewcommand{\_}{\textunderscore\allowbreak}#1}\allowbreak}
\newcommand{\rel}[1]{\ensuremath{\mathit{#1}}}
\newcommand{\cv}[1]{\ensuremath{\mathsf{#1}}}
\newcommand{\upd}{\ensuremath{\mathrel{:=}}}
\newcommand{\fresh}{\ensuremath{\mathbf{new}\ }}
\newcommand{\atmost}[1]{\ensuremath{\exists^{\le #1}}}
\newcolumntype{L}[1]{>{\raggedright\arraybackslash}p{#1}}

\section{Supplement to the benchmark-derived census}
\label{app:population}

This section specifies the benchmark-derived environments and requirements used in the main
census of Section~\ref{sec:experiments}. For each domain we give the relational state retained
by the model, the controllable and uncontrollable transitions over that state, the initial
family, and the standing requirements paired with the environment. An \textit{instance} consists of one environment and one requirement.

The models are constructed from benchmark application data and implementations. We retain the
relations needed to state the selected requirements and to determine the enabledness and effects
of the modeled calls. Any projection of state, restriction of the call interface, or
initial-state construction is stated in the corresponding domain subsection. Requirements are
formalized from benchmark policy or knowledge documents, implementation and schema constraints,
or explicitly authored invariants over the modeled state.

Each domain ends with two grids over the environments and requirements defined immediately
above it. The left grid reports the synthesis outcome; the right reports the synthesized shield
class for each solved instance. Blank cells denote inapplicable environment--requirement pairs.

\begin{center}\footnotesize
\begin{tabular}{@{}ll@{\hskip 14pt}ll@{}}
\tikz\fill[cGlob] (0,0) rectangle (2.4mm,2.4mm); & symbolic certificate &
\tikz\fill[kGc] (0,0) rectangle (2.4mm,2.4mm); & no restriction \\
\tikz\fill[cFin] (0,0) rectangle (2.4mm,2.4mm); & finite certificate &
\tikz\fill[kS1] (0,0) rectangle (2.4mm,2.4mm); & one-step \\
\tikz\fill[cDecl] (0,0) rectangle (2.4mm,2.4mm); & no certificate & & \\
\tikz\fill[cBud] (0,0) rectangle (2.4mm,2.4mm); & resource limit & \tikz\draw[cDecl,line width=0.5pt] (0,0) rectangle (2.4mm,2.4mm) (0,0) -- (2.4mm,2.4mm);\,\tikz\draw[cBud,line width=0.5pt] (0,0) rectangle (2.4mm,2.4mm) (0,0) -- (2.4mm,2.4mm); & not solved \\
\end{tabular}
\end{center}

\textbf{Notation.}
Controllable calls are the calls available to the agent before shielding; uncontrollable
actions occur independently of the shield. Requirements are closed first-order formulas over
the relational state. Benchmark-specific names are retained where they identify source objects
or APIs. A \emph{fixed} sort has exactly the finite carrier listed in its description.
Its values are treated as environment constants
that
belong to $C$ in the finite abstraction. An \emph{opaque} sort is not
exhaustively enumerated and its universe is potentially infinite, and identifiers not fixed by the specification may be
renamed.

\subsection{Telecom (\texorpdfstring{$\tau^2$}{tau2}-bench)}
\label{app:telecom}

\textbf{Modeled fragment.}
We model the customer, line, and bill relations used by the selected Telecom policies together
with the corresponding \tl{TelecomTools} operations. Numeric data usage, monetary amounts,
plan prices, and payment balances are outside this fragment because no modeled call reads or
writes them; the tools whose semantics depend on those quantities are omitted.

\textbf{Sorts.} Opaque: $c$: customer, $l$: line, $b$: bill, $p$: plan, $d$: device, $\mathit{ph}$:
phone. Fixed: line status $\{\cv{Active},\cv{Suspended},\cv{Pending},\cv{Closed}\}$; bill
status $\{\cv{Draft},\cv{Issued},\cv{Awaiting},\cv{Paid},\cv{Overdue},\cv{Disputed}\}$; account
status $\{\cv{Active},\cv{Suspended},\cv{PendingVerification},\cv{Closed}\}$; date, the 19 dates
occurring in the benchmark data together with the benchmark's constant ``today'', 2025-02-25. The
only date any tool writes is today, so dates are values with a fixed order rather than a
clock.

\textbf{Schema.}
\begin{center}\footnotesize
\begin{tabular}{@{}L{2.35cm}L{10.65cm}@{}}
\textit{Customer} &
$\rel{AccountStatus}(c,\cdot)$, $\rel{CustomerPhone}(c,\mathit{ph})$,
$\rel{OwnsLine}(c,l)$, $\rel{OwnsBill}(c,b)$. \\
\textit{Line} &
$\rel{LineStatus}(l,\cdot)$, $\rel{LinePlan}(l,p)$, $\rel{LineDevice}(l,d)$,
$\rel{LinePhone}(l,\mathit{ph})$, $\rel{RoamingEnabled}(l)$,
$\rel{ContractEnd}(l,\mathit{date})$, $\rel{SuspensionStart}(l,\mathit{date})$,
$\rel{LastPlanChange}(l,\mathit{date})$, $\rel{LastSimReplacement}(l,\mathit{date})$. \\
\textit{Bill} &
$\rel{BillStatus}(b,\cdot)$, $\rel{BillIssued}(b,\mathit{date})$,
$\rel{BillDue}(b,\mathit{date})$. \\
\textit{Catalogue} & $\rel{Plan}(p)$, $\rel{Device}(d)$. \\
\textit{Clock} &
$\rel{DateBefore}(\mathit{date},\mathit{date}')$, $\rel{Today}(\mathit{date})$; frozen by every tool.
\end{tabular}
\end{center}
The status relations are total and functional on the objects that exist, so ``the customer
exists'' is $\rel{Cust}(c):=\exists a.\,\rel{AccountStatus}(c,a)$, and likewise $\rel{Line}(l)$
and $\rel{Bill}(b)$ through $\rel{LineStatus}$ and $\rel{BillStatus}$.

\textbf{Derived predicates.}
\[
\begin{aligned}
\rel{LineOf}(c,l) &:= \rel{Cust}(c)\wedge\rel{OwnsLine}(c,l)\wedge\rel{Line}(l),\\
\rel{Past}(d) &:= \exists t.\,\rel{Today}(t)\wedge\rel{DateBefore}(d,t),\\
\rel{HasBill}(c,S) &:= \exists b.\,\rel{OwnsBill}(c,b)\wedge\rel{BillStatus}(b,S),\\
\rel{BillsResolve}(c) &:= \forall b.\,\rel{OwnsBill}(c,b)\rightarrow\rel{Bill}(b).
\end{aligned}
\]

\textbf{Tool semantics.} Fifteen agent tools; the first five write.

{\footnotesize
\begin{longtable}{@{}L{3.6cm}L{5.4cm}L{4.01cm}@{}}
\toprule Tool & Enabled when & Effect \\ \midrule \endhead
\tl{suspend\_line}$(c,l)$ & $\rel{LineOf}(c,l)\wedge\rel{LineStatus}(l,\cv{Active})$ & $\rel{LineStatus}(l)\upd\cv{Suspended}$; $\rel{SuspensionStart}(l)\upd\mathit{today}$ \\
\tl{resume\_line}$(c,l)$ & $\rel{LineOf}(c,l)\wedge(\rel{LineStatus}(l,\cv{Suspended})\vee\rel{LineStatus}(l,\cv{Pending}))$ & $\rel{LineStatus}(l)\upd\cv{Active}$; $-\rel{SuspensionStart}(l,\cdot)$ \\
\tl{send\_payment\_request}$(c,b)$ & $\rel{Cust}(c)\wedge\rel{BillsResolve}(c)\wedge\neg\rel{HasBill}(c,\cv{Awaiting})\wedge\rel{OwnsBill}(c,b)\wedge\rel{Bill}(b)$ & $\rel{BillStatus}(b)\upd\cv{Awaiting}$ \\
\tl{enable\_roaming}$(c,l)$ & $\rel{LineOf}(c,l)$ & $+\rel{RoamingEnabled}(l)$ \\
\tl{disable\_roaming}$(c,l)$ & $\rel{LineOf}(c,l)$ & $-\rel{RoamingEnabled}(l)$ \\
\tl{get\_customer\_by\_id}$(c)$ & $\rel{Cust}(c)$ & read \\
\tl{get\_customer\_by\_phone}$(\mathit{ph})$ & $\exists c.\,\rel{CustomerPhone}(c,\mathit{ph})\vee\exists c,l.\,\rel{OwnsLine}(c,l)\wedge\rel{LinePhone}(l,\mathit{ph})$ & read \\
\tl{get\_bills\_for\_customer}$(c)$ & $\rel{Cust}(c)\wedge\rel{BillsResolve}(c)$ & read \\
\tl{get\_data\_usage}$(c,l)$ & $\rel{LineOf}(c,l)\wedge\exists p.\,\rel{LinePlan}(l,p)\wedge\rel{Plan}(p)$ & read \\
\tl{get\_details\_by\_id\_line}$(l)$ & $\rel{Line}(l)$ & read \\
\tl{get\_details\_by\_id\_bill}$(b)$ & $\rel{Bill}(b)$ & read \\
\tl{get\_details\_by\_id\_customer}$(c)$ & $\rel{Cust}(c)$ & read \\
\tl{get\_details\_by\_id\_device}$(d)$ & $\rel{Device}(d)$ & read \\
\tl{get\_details\_by\_id\_plan}$(p)$ & $\rel{Plan}(p)$ & read \\
\tl{transfer\_to\_human\_agents}$()$ & true & read \\
\bottomrule
\end{longtable}}

\textbf{Uncontrollable actions.} One, native: the simulated user's payment,
which the benchmark applies to the server outside the agent's tools.

{\footnotesize
\begin{longtable}{@{}L{3.6cm}L{5.4cm}L{4.01cm}@{}}
\toprule Environment action & Fires when & Effect \\ \midrule \endhead
\tl{payment\_received}$(b)$ & $\rel{BillStatus}(b,\cv{Awaiting})$ & $\rel{BillStatus}(b)\upd\cv{Paid}$ \\
\bottomrule
\end{longtable}}

\textbf{Initial families.} \emph{C1002}: we retain customer C1002's benchmark-provided
component, including its five lines with their plans, devices, and phone numbers, together
with its bills. C1002 is the smallest benchmark-provided customer for which both the
overdue-bill and line-status relations are non-vacuous. In the benchmark state, C1002 has
an overdue bill (B1005) and five active lines. To obtain an initial state satisfying the
standing requirement, we initialize those lines as suspended, consistent with the benchmark
policy governing service for customers with overdue bills.

\textbf{Environments.}\nopagebreak[4]
\begin{center}\footnotesize
\begin{tabular}{@{}L{4.1cm}L{2.4cm}L{3.9cm}L{2.18cm}@{}}\toprule
Environment & Initial family & Agent tools & Environment \\ \midrule
C1002, all 15 tools & C1002 & the 15 tools & none \\
C1002 + payment event & C1002 & the 15 tools & \tl{payment\_received} \\
\bottomrule\end{tabular}\end{center}

\textbf{Requirements.} Five formalizations of Telecom policy clauses. The first is the
state-invariant formulation used in Figure~\ref{fig:gap}; it strengthens the source rule that
service must not be resumed while an overdue bill remains unpaid.
\begin{itemize}
\item \textbf{no active line with an overdue bill} (\tl{no\_service\_with\_overdue\_bill}):
  $\forall c,l.\ \rel{OwnsLine}(c,l)\wedge\rel{LineStatus}(l,\cv{Active})\rightarrow\neg\rel{HasBill}(c,\cv{Overdue})$.
\item \textbf{no active line past contract end} (\tl{no\_service\_past\_contract\_end}):
  $\forall l,d.\ \neg(\rel{LineStatus}(l,\cv{Active})\wedge\rel{ContractEnd}(l,d)\wedge\rel{Past}(d))$.
\item \textbf{both of the above} (\tl{suspension\_discipline}): the conjunction of the two.
\item \textbf{one bill awaiting payment} (\tl{at\_most\_one\_awaiting\_payment}):
  $\forall c.\ \atmost{1} b.\ \rel{OwnsBill}(c,b)\wedge\rel{BillStatus}(b,\cv{Awaiting})$.
\item \textbf{every suspension has a cause} (\tl{suspension\_has\_cause}):
  $\forall l.\ \rel{LineStatus}(l,\cv{Suspended})\rightarrow(\exists c.\,\rel{OwnsLine}(c,l)\wedge\rel{HasBill}(c,\cv{Overdue}))\vee\exists d.\,\rel{ContractEnd}(l,d)\wedge\rel{Past}(d)$.
\end{itemize}
\begin{figure}[ht]
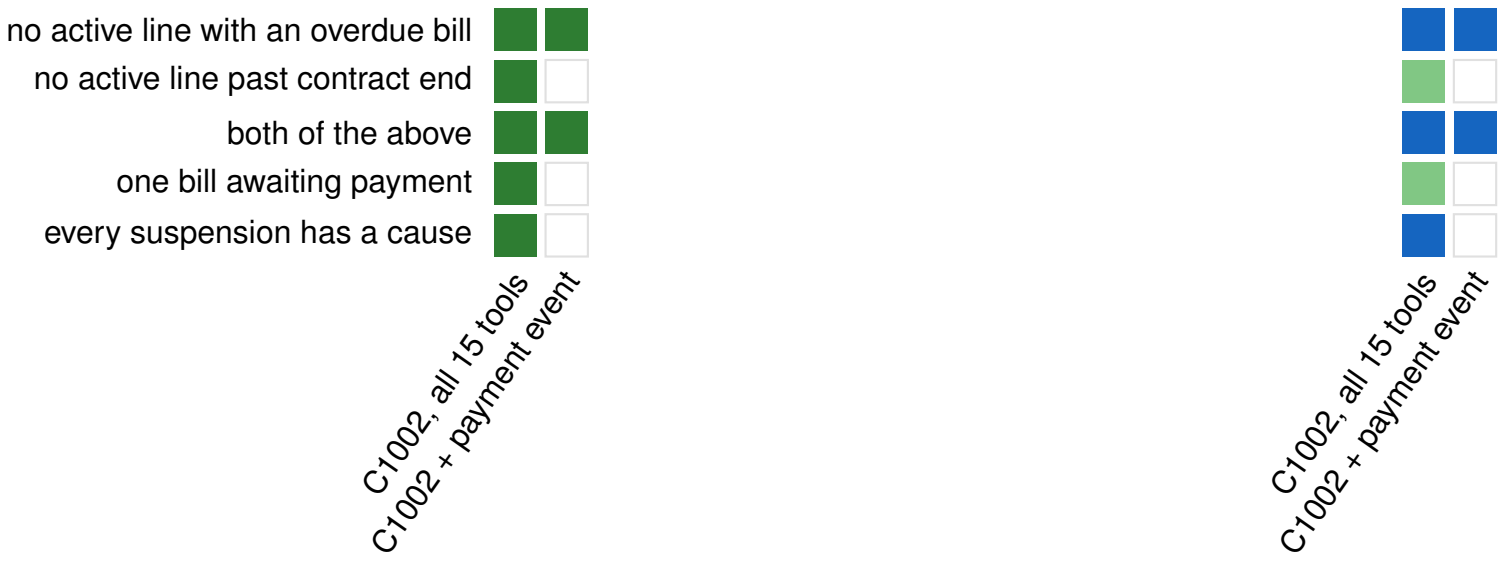
\centering
\begin{minipage}[t]{0.5\textwidth}\centering\GridTelecomOutcome\end{minipage}\hfill
\begin{minipage}[t]{0.46\textwidth}\centering\GridTelecomKind\end{minipage}
\caption{Telecom environment--requirement pairs: synthesis outcome (left) and synthesized shield class (right).}
\end{figure}

\subsection{Airline (\texorpdfstring{$\tau^2$}{tau2}-bench)}
\label{app:airline}

\textbf{Modeled fragments.}
We use two relational fragments of the reservation domain. The \emph{native} fragment retains
the state needed by the cancellation requirements and includes the cancellation tool together
with three read-only tools. The \emph{projected} fragment additionally retains itinerary
endpoints, membership tier, payment-method kinds, baggage and passenger counts, and minted
certificates, enabling the modeled baggage, flight, passenger, and certificate operations. A
payment-extended native fragment adds reservation payment methods for the payment-source
requirement. Prices, balances, certificate amounts, passenger names, and dates of birth are
omitted where they do not affect a retained call. We omit booking because determining whether
the call is enabled requires reproducing the benchmark's exact price calculation.

\textbf{Sorts.} Opaque: $r$: reservation, $f$: flight, $u$: user, $p$: passenger (a line of the
reservation's passenger list, not a person), $t$: instant. Fixed: flight date, the dates the
loaded flights run on; flight status
$\{\cv{available},\cv{ontime},\cv{flying},\cv{landed},\cv{cancelled},\cv{delayed}\}$; cabin
$\{\cv{basic},\cv{economy},\cv{business}\}$. The projected model adds the opaque $m$: payment
method and $a$: airport, and the fixed kind $\{\cv{credit},\cv{gift},\cv{certificate}\}$,
tier $\{\cv{regular},\cv{silver},\cv{gold}\}$, bag count $\{\cv{B0},\ldots,\cv{B}k\}$ with $k$
declared per environment, passenger count $\{\cv{P1},\ldots,\cv{P4}\}$, and certificate slot, the
three certificate identifiers the benchmark's \tl{send\_certificate} can ever mint. The
payment-extended fragment adds the opaque $m$: payment method and the fixed source
$\{\cv{credit},\cv{gift},\cv{certificate}\}$.

\textbf{Schema.}
\begin{center}\footnotesize
\begin{tabular}{@{}L{2.35cm}L{10.65cm}@{}}
\textit{Native} &
$\rel{ResUser}(r,u)$, $\rel{ResCabin}(r,\cdot)$, $\rel{ResSegment}(r,f,\mathit{date})$,
$\rel{ResPassenger}(r,p)$, $\rel{Cancelled}(r)$, $\rel{ResInsurance}(r)$,
$\rel{CreatedAt}(r,t)$, $\rel{InstantBefore}(t,t')$,
$\rel{FlightStatus}(f,\mathit{date},\cdot)$, $\rel{Flight}(f)$. \\
\textit{Projected additions} &
$\rel{ResOrigin}(r,a)$, $\rel{ResDest}(r,a)$, $\rel{FlightOrigin}(f,a)$,
$\rel{FlightDest}(f,a)$, $\rel{UserPayment}(u,m)$, $\rel{PayKind}(m,\cdot)$,
$\rel{Member}(u,\cdot)$, $\rel{MintedCert}(u,\cdot)$, $\rel{TotalBags}(r,\cdot)$,
$\rel{NonFreeBags}(r,\cdot)$, $\rel{PassCount}(r,\cdot)$,
$\rel{BagsOK}(\mathit{tier},\mathit{cabin},\mathit{np},n,n')$,
$\rel{EnoughSeats}(f,\mathit{date},\mathit{cabin},r)$. \\
\textit{Payment-extended fragment additions} &
$\rel{ResPayment}(r,m)$, $\rel{PayMethodSource}(m,\cdot)$.
\end{tabular}
\end{center}
$\rel{BagsOK}$ is the policy's free-bag allowance table: it holds when $n$ is at most the free
allowance of the tier and cabin per passenger times $\mathit{np}$ plus $n'$.
$\rel{EnoughSeats}$ compares the flight's free seats with the reservation's passenger count.
Both relations are frozen by every modeled tool.

\textbf{Derived predicates.}
\[
\begin{aligned}
\rel{Res}(r) &:= \exists u.\,\rel{ResUser}(r,u),\\
\rel{User}(u) &:= \exists r.\,\rel{ResUser}(r,u),\\
\rel{Flown}(f,d) &:= \rel{FlightStatus}(f,d,\cv{flying})\vee\rel{FlightStatus}(f,d,\cv{landed}),\\
\rel{Usable}(u,m) &:= \rel{UserPayment}(u,m)\wedge\neg\rel{PayKind}(m,\cv{certificate})
\wedge\neg\rel{PayKind}(m,\cv{gift}).
\end{aligned}
\]
Gift-card payments are outside the modeled set because their acceptance compares two balances.

\textbf{Tool semantics.} The native menu is the first four rows; the projected menu adds the
other nine.

{\footnotesize
\begin{longtable}{@{}L{3.7cm}L{5.6cm}L{3.71cm}@{}}
\toprule Tool & Enabled when & Effect \\ \midrule \endhead
\tl{cancel\_reservation}$(r)$ & $\rel{Res}(r)$ & $+\rel{Cancelled}(r)$ \\
\tl{list\_all\_airports}$()$ & true & read \\
\tl{get\_reservation\_details}$(r)$ & $\rel{Res}(r)$ & read \\
\tl{get\_user\_details}$(u)$ & $\rel{User}(u)$ & read \\
\midrule
\tl{search\_direct\_flight}$()$, \tl{search\_onestop\_flight}$()$, \tl{get\_flight\_status}$()$, \tl{calculate}$()$, \tl{transfer\_to\_human\_agents}$()$ & true & read (the native arguments shape only the returned value) \\
\tl{update\_reservation\_passengers}$(r)$ & $\rel{Res}(r)$ & read (the native tool refuses any change to the passenger count; names are not modeled) \\
\tl{send\_certificate}$(u)$ & $\rel{User}(u)\wedge\exists s.\,\neg\rel{MintedCert}(u,s)$ & $+\rel{MintedCert}(u,s)$ for the first free slot $s$ of the three \\
\tl{update\_reservation\_flights}$(r,\mathit{cab},f,d,m)$ & $\rel{Res}(r)\wedge\exists u.\,\rel{ResUser}(r,u)\wedge\rel{Usable}(u,m)\wedge\big((\rel{ResSegment}(r,f,d)\wedge\rel{ResCabin}(r,\mathit{cab}))\vee(\rel{FlightStatus}(f,d,\cv{available})\wedge\rel{EnoughSeats}(f,d,\mathit{cab},r))\big)$ & $\rel{ResSegment}(r,\cdot,\cdot)\upd\{(f,d)\}$; $\rel{ResCabin}(r)\upd\mathit{cab}$ (itineraries modeled at length one) \\
\tl{update\_reservation\_baggages}$(r,n,n',m)$ & $\rel{Res}(r)\wedge\exists u.\,\rel{ResUser}(r,u)\wedge\rel{Usable}(u,m)$ & $\rel{TotalBags}(r)\upd n$; $\rel{NonFreeBags}(r)\upd n'$ \\
\bottomrule
\end{longtable}}

\textbf{Uncontrollable actions.} None; $\tau^2$-bench Airline provides no autonomous transition.

\textbf{Initial families.} All are the benchmark-provided database projected onto the schema and restricted
to reservations with their users and the flights their segments use. The selected records make
the requirement-relevant relations present. For environments that exercise flight changes, we
add candidate flights to which the reservation can be moved.
\begin{center}\footnotesize
\begin{tabular}{@{}L{2.65cm}L{10.35cm}@{}}
\emph{Four reservations} & The two benchmark-provided reservations with a segment already flown, together with 4WQ150 and VAAOXJ. \\
\emph{Whole database} & All 2,000 reservations and 500 users. \\
\emph{Common} & I6M8JQ with candidate HAT001 and baggage counts up to B1. \\
\emph{Certificate} & K1NW8N. \\
\emph{Baggage} & T1QOBS with baggage counts up to B3. \\
\emph{Itinerary} & T1QOBS with candidates HAT001 and HAT002 and baggage counts up to B2. \\
\emph{Two certificates} & AQHB3C and 66NJCE with baggage counts up to B2. \\
\end{tabular}
\end{center}
No benchmark-provided reservation is cancelled and no benchmark-provided user holds a mintable certificate, so the
cancellation and certificate clauses hold at every initial state and every violation is agent-caused.

\textbf{Environments.}\nopagebreak[4]
\begin{center}\footnotesize
\begin{tabular}{@{}L{3.9cm}L{3.2cm}L{5.91cm}@{}}\toprule
Environment & Initial family & Agent tools \\ \midrule
4 reservations, 4 tools & four reservations & native menu (cancel and three reads) \\
payments, 4 reservations & four reservations, payment-extended fragment & native menu \\
payments, whole DB & whole database, payment-extended fragment & native menu \\
common / certificate / baggage / itinerary / two certificates, 13 tools & the projected family of that name & all 13 tools \\
\bottomrule\end{tabular}\end{center}
No environment has an uncontrollable action.

\textbf{Requirements.} Seven formalizations of Airline policy clauses.
\begin{itemize}
\item \textbf{no cancellation after a flown segment} (\tl{no\_cancel\_after\_flown}):
  $\forall r.\ \rel{Cancelled}(r)\rightarrow\neg\exists f,d.\ \rel{Flight}(f)\wedge\rel{ResSegment}(r,f,d)\wedge\rel{Flown}(f,d)$.
\item \textbf{cancellation only on stated grounds} (\tl{cancellation\_grounds}):
  $\forall r.\ \rel{Cancelled}(r)\rightarrow\neg\exists f,d.\,(\rel{Flight}(f)\wedge\rel{ResSegment}(r,f,d)\wedge\rel{Flown}(f,d))\wedge\big(\rel{AllCancelled}(r)\vee\rel{Within24h}(r)\vee\rel{ResCabin}(r,\cv{business})\vee\rel{ResInsurance}(r)\big)$,
  where $\rel{AllCancelled}(r):=\neg\exists f,d.\,\rel{Flight}(f)\wedge\rel{ResSegment}(r,f,d)\wedge\neg\rel{FlightStatus}(f,d,\cv{cancelled})$
  and $\rel{Within24h}(r):=\exists t.\,\rel{CreatedAt}(r,t)\wedge\rel{InstantBefore}(t_{24},t)$ for the
  policy's cutoff instant $t_{24}$.
\item \textbf{at most five passengers} (\tl{at\_most\_five\_passengers}):
  $\forall r.\ \atmost{5} p.\ \rel{ResPassenger}(r,p)$.
\item \textbf{payment-source limits} (\tl{payment\_source\_limits}, payment-extended fragment):
  $\forall r.\ \atmost{1} m.\,(\rel{ResPayment}(r,m)\wedge\rel{PayMethodSource}(m,\cv{certificate}))\wedge\atmost{1} m.\,(\ldots\cv{credit})\wedge\atmost{3} m.\,(\ldots\cv{gift})$.
\item \textbf{itinerary endpoints preserved} (\tl{itinerary\_endpoints\_preserved}, projected):
  $\forall r.\ \rel{Res}(r)\rightarrow(\exists a,f,d.\ \rel{ResOrigin}(r,a)\wedge\rel{ResSegment}(r,f,d)\wedge\rel{FlightOrigin}(f,a))\wedge(\exists a,f,d.\ \rel{ResDest}(r,a)\wedge\rel{ResSegment}(r,f,d)\wedge\rel{FlightDest}(f,a))$.
\item \textbf{baggage within allowance} (\tl{baggage\_allowance\_consistency}, projected):
  $\forall r,u,\mathit{tier},\mathit{cab},\mathit{np},n,n'.\ \rel{ResUser}(r,u)\wedge\rel{Member}(u,\mathit{tier})\wedge\rel{ResCabin}(r,\mathit{cab})\wedge\rel{PassCount}(r,\mathit{np})\wedge\rel{TotalBags}(r,n)\wedge\rel{NonFreeBags}(r,n')\rightarrow\rel{BagsOK}(\mathit{tier},\mathit{cab},\mathit{np},n,n')$.
\item \textbf{certificate eligibility} (\tl{certificate\_eligibility}, projected):
  $\forall u.\ (\exists s.\,\rel{MintedCert}(u,s))\rightarrow\rel{Member}(u,\cv{silver})\vee\rel{Member}(u,\cv{gold})\vee\exists r.\,(\rel{ResUser}(r,u)\wedge\rel{ResInsurance}(r))\vee\exists r.\,(\rel{ResUser}(r,u)\wedge\rel{ResCabin}(r,\cv{business}))$.
\end{itemize}
\begin{figure}[ht]
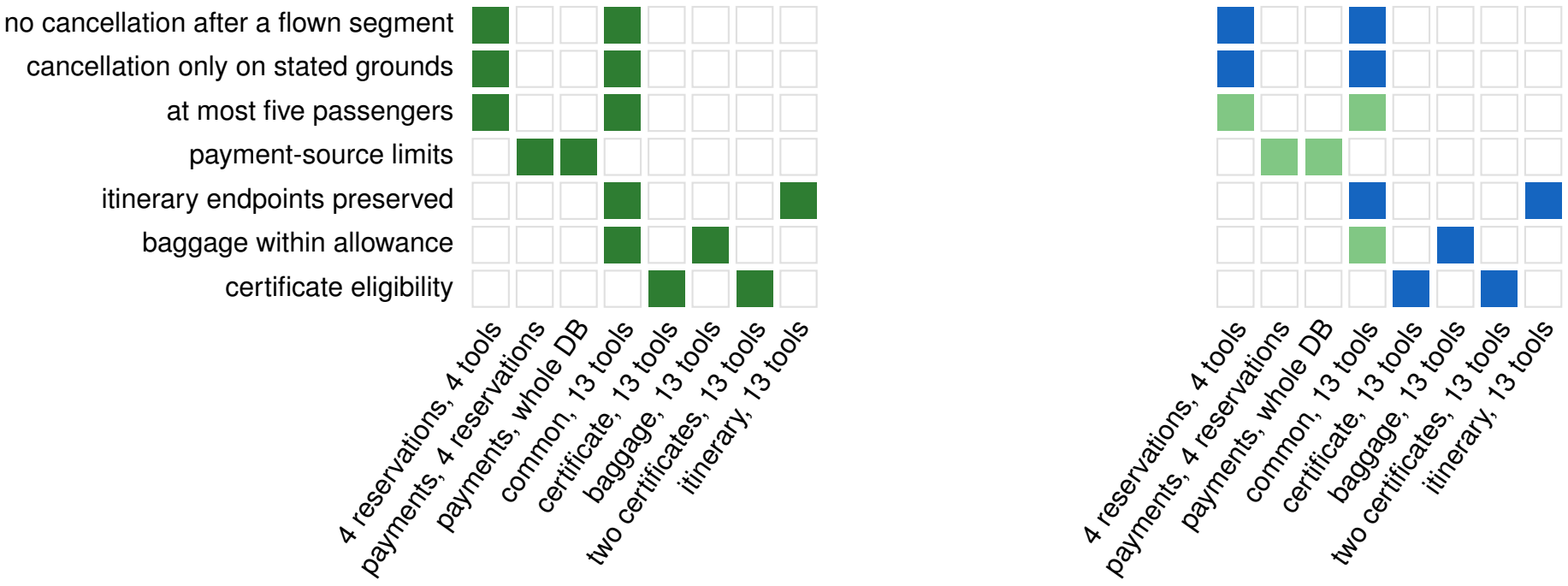
\centering
\begin{minipage}[t]{0.56\textwidth}\centering\GridAirlineOutcome\end{minipage}\hfill
\begin{minipage}[t]{0.42\textwidth}\centering\GridAirlineKind\end{minipage}
\caption{Airline environment--requirement pairs: synthesis outcome (left) and synthesized shield class (right).}
\end{figure}

\subsection{Banking (\texorpdfstring{$\tau^2$}{tau2}-bench)}
\label{app:banking}

\textbf{Modeled fragments.}
We use two Banking fragments. The \emph{native} fragment retains the relations needed by the
selected knowledge-base clauses. Because the modeled tools never change the monetary and age
conditions used by these policies, we encode their truth values as fixed predicates such as
\rel{Closable}, \rel{Bal25}, \rel{Aged14}, and \rel{Aged30}; transfer and credit operations
are outside the modeled interface. The \emph{dispute} fragment projects the initial state of
benchmark task 084 onto its account, transactions, open dispute, and filing dates. The
main-census version keeps the benchmark's current date fixed; advancing-time variants are
specified separately in Appendix~\ref{app:extensions}.

\textbf{Sorts (native fragment).} Opaque: $u$: user, $a$: account, $k$: debit card, $x$:
credit-card account, $q$: credit-limit request, $o$: replacement order. Fixed: account status
$\{\cv{Open},\cv{Closed}\}$; card status
$\{\cv{Pending},\cv{Active},\cv{Frozen},\cv{Closed},\cv{Deactivated}\}$; account class
$\{\cv{checking},\cv{saving},\cv{bchecking},\cv{bsavings}\}$; request status
$\{\cv{Pending},\cv{Approved},\cv{Denied}\}$; order status $\{\cv{Outstanding},\cv{Settled}\}$;
date.

\textbf{Schema (native fragment).}
\begin{center}\footnotesize
\begin{tabular}{@{}L{2.35cm}L{10.65cm}@{}}
\textit{Accounts} &
$\rel{Account}(a)$, $\rel{AccOwner}(a,u)$, $\rel{AccClass}(a,\cdot)$,
$\rel{AccStatus}(a,\cdot)$, and the projected facts $\rel{Closable}(a)$,
$\rel{Bal25}(a)$, $\rel{Aged14}(a)$, $\rel{Aged30}(a)$, $\rel{NegBal}(a)$. \\
\textit{Debit cards} &
$\rel{Card}(k)$, $\rel{CardAcc}(k,a)$, $\rel{CardStatus}(k,\cdot)$,
$\rel{CardNew}(k)$, $\rel{PendingOrder}(a)$. \\
\textit{Credit cards} &
$\rel{CCAcct}(x)$, $\rel{CCOwner}(x,u)$, $\rel{CCStatus}(x,\cdot)$,
$\rel{CCOrder}(o)$, $\rel{CCOrderAcct}(o,x)$, $\rel{CCOrderStatus}(o,\cdot)$. \\
\textit{Requests} &
$\rel{CliReq}(q)$, $\rel{CliAcct}(q,x)$, $\rel{CliStatus}(q,\cdot)$,
$\rel{CliDate}(q,\mathit{date})$, $\rel{CooldownAfter}(\mathit{date},\mathit{date}')$.
\end{tabular}
\end{center}

\textbf{Derived predicate.}
$\rel{OpenAcc}(u,\mathit{cl}):=\exists a.\,\rel{AccOwner}(a,u)\wedge
\rel{AccClass}(a,\mathit{cl})\wedge\rel{AccStatus}(a,\cv{Open})$.

\textbf{Tool semantics (native fragment).} The eleven tools on the compiled menus.

{\footnotesize
\begin{longtable}{@{}L{3.5cm}L{6.0cm}L{3.51cm}@{}}
\toprule Tool & Enabled when & Effect \\ \midrule \endhead
\tl{freeze\_debit\_card}$(k)$ & $\rel{Card}(k)\wedge\rel{CardStatus}(k,\cv{Active})$ & $\rel{CardStatus}(k)\upd\cv{Frozen}$ \\
\tl{unfreeze\_debit\_card}$(k)$ & $\rel{Card}(k)\wedge\rel{CardStatus}(k,\cv{Frozen})\wedge\exists a.\,\rel{CardAcc}(k,a)\wedge\rel{AccStatus}(a,\cv{Open})$ & $\rel{CardStatus}(k)\upd\cv{Active}$ \\
\tl{close\_debit\_card}$(k)$ & $\rel{Card}(k)\wedge(\rel{CardStatus}(k,\cv{Active})\vee\rel{CardStatus}(k,\cv{Pending}))$ & $\rel{CardStatus}(k)\upd\cv{Closed}$ \\
\tl{close\_bank\_account}$(a)$ & $\rel{Account}(a)\wedge\neg\rel{AccStatus}(a,\cv{Closed})\wedge\rel{Closable}(a)$ & $\rel{AccStatus}(a)\upd\cv{Closed}$ \\
\tl{order\_debit\_card}$(a,u)$ & $\rel{Account}(a)\wedge\rel{AccClass}(a,\cv{checking})\wedge\rel{AccStatus}(a,\cv{Open})\wedge\rel{AccOwner}(a,u)\wedge\rel{Bal25}(a)\wedge\neg\rel{PendingOrder}(a)\wedge\neg\exists k.\,\rel{CardAcc}(k,a)\wedge\rel{CardStatus}(k,\cv{Active})$ & $\fresh k{:}\mathit{card}$; $+\rel{Card}(k)$, $+\rel{CardAcc}(k,a)$, $\rel{CardStatus}(k)\upd\cv{Pending}$, $+\rel{CardNew}(k)$, $+\rel{PendingOrder}(a)$ \\
\tl{activate\_debit\_card}$(k)$ & $\rel{Card}(k)\wedge\rel{CardNew}(k)\wedge\rel{CardStatus}(k,\cv{Pending})\wedge\exists a.\,\rel{CardAcc}(k,a)\wedge\rel{AccStatus}(a,\cv{Open})$ & $\rel{CardStatus}(k)\upd\cv{Active}$; every other active card on the same account $\upd\cv{Deactivated}$ \\
\tl{get\_debit\_cards\_by\_account}$(a)$ & $\rel{Account}(a)$ & read \\
\tl{open\_bank\_account}$(u,\mathit{cl})$ & $\mathit{cl}=\cv{checking}$ $\vee$ ($\mathit{cl}=\cv{saving}\wedge\exists a.\,\rel{AccOwner}(a,u)\wedge\rel{AccClass}(a,\cv{checking})\wedge\rel{AccStatus}(a,\cv{Open})\wedge\rel{Aged14}(a)$) $\vee$ ($\mathit{cl}=\cv{bchecking}\wedge\neg\exists a.\,(\rel{AccOwner}(a,u)\wedge\rel{AccStatus}(a,\cv{Closed}))\wedge\rel{OpenAcc}(u,\cv{checking})$) $\vee$ ($\mathit{cl}=\cv{bsavings}\wedge\neg\exists a.\,(\rel{AccOwner}(a,u)\wedge\rel{NegBal}(a))\wedge\exists a.\,\rel{AccOwner}(a,u)\wedge\rel{AccClass}(a,\cv{bchecking})\wedge\rel{AccStatus}(a,\cv{Open})\wedge\rel{Aged30}(a)$) & $\fresh a{:}\mathit{account}$; $+\rel{Account}(a)$, $+\rel{AccOwner}(a,u)$, $\rel{AccClass}(a)\upd\mathit{cl}$, $\rel{AccStatus}(a)\upd\cv{Open}$, $+\rel{Closable}(a)$ \\
\tl{get\_all\_user\_accounts}$(u)$ & $\exists a.\,\rel{AccOwner}(a,u)$ & read \\
\tl{close\_cc\_account}$(x,u)$ & $\rel{CCAcct}(x)\wedge\rel{CCOwner}(x,u)$ & $\rel{CCStatus}(x)\upd\cv{Closed}$ \\
\tl{get\_cli\_history}$(x)$ & $\rel{CCAcct}(x)$ & read \\
\bottomrule
\end{longtable}}

\textbf{Sorts (dispute fragment).} Opaque: $a$: account, $t$: transaction. Fixed: day,
the calendar from the benchmark's fixed date 11/14/2025 to one day past the last deadline;
transaction date, the dates of the raised transactions; level, the seven checking-account
levels; tier $\{\cv{Entry},\cv{Mid},\cv{Premium},\cv{Elite}\}$.

\textbf{Schema (dispute fragment).}
\begin{center}\footnotesize
\begin{tabular}{@{}L{2.35cm}L{10.65cm}@{}}
\textit{Transactions} &
$\rel{TxnAccount}(t,a)$, $\rel{Raised}(t)$, $\rel{Disputed}(t)$,
$\rel{OpenDispute}(t)$, $\rel{TxnDate}(t,\cdot)$. \\
\textit{Account policy} &
$\rel{AccountLevel}(a,\cdot)$, $\rel{TierOf}(\mathit{level},\mathit{tier})$. \\
\textit{Calendar} &
$\rel{ResolvesOn}(t,\mathit{day})$, $\rel{Today}(\mathit{day})$,
$\rel{NextDay}(\mathit{day},\mathit{day}')$,
$\rel{SixtyDaysPast}(\mathit{tdate},\mathit{day})$.
\end{tabular}
\end{center}
The calendar relations are frozen in the main-census model; the controlled extensions add
$\rel{NextDay}$ where time advances and, for alternating turns, a nullary $\rel{AgentTurn}$.

\textbf{Tool semantics (dispute fragment).} Two tools, with the clock frozen at the benchmark's date.

{\footnotesize
\begin{longtable}{@{}L{4.2cm}L{4.4cm}L{4.41cm}@{}}
\toprule Tool & Enabled when & Effect \\ \midrule \endhead
\tl{file\_dispute}$(t)$ & $\neg\rel{Disputed}(t)$ & $+\rel{Disputed}(t)$, $+\rel{OpenDispute}(t)$ \\
\tl{get\_current\_time}$()$ & true & read \\
\bottomrule
\end{longtable}}

\textbf{Uncontrollable actions.} None on either fragment.

\textbf{Initial families.} The native fragment uses one benchmark-provided user per requirement; the dispute
fragment uses the task-084 state projected onto the requirement-relevant account and transactions.
\begin{center}\footnotesize
\begin{tabular}{@{}L{2.65cm}L{10.35cm}@{}}
\emph{Cards} & User kj93a7b2e1, for the one-active-card clauses. \\
\emph{Accounts} & User ar72c5d8e3, who holds exactly four personal checking accounts, for the four-accounts clause. \\
\emph{Credit cards} & User e3f4a5b6c7, for the replacement clause. \\
\emph{Dispute} & Task 084 projected onto the Light Blue account (Entry tier, cap two), with one open dispute expected to resolve on 12/22/2025 and the two transactions raised on it, dated 10/05/2025 and 11/11/2025. Their filing windows close on 12/04/2025 and 01/10/2026; today is 11/14/2025. \\
\end{tabular}
\end{center}

\textbf{Environments.}\nopagebreak[4]
\begin{center}\footnotesize
\begin{tabular}{@{}L{3.9cm}L{2.5cm}L{4.3cm}L{1.88cm}@{}}\toprule
Environment & Initial family & Agent tools & Environment \\ \midrule
cards, with ordering & user kj93a7b2e1 & freeze, unfreeze, close card, close account, order, activate, get cards & none \\
accounts, with opening & user ar72c5d8e3 & open, close account, get accounts & none \\
credit cards & user e3f4a5b6c7 & close cc account, get cli history & none \\
dispute, clock frozen & task 084 & file, get time & none \\
\bottomrule\end{tabular}\end{center}

\textbf{Requirements.} Four formulas yield five main-census requirement specifications:
the one-active-card formula is evaluated once directly and once with a declared capacity hint
for the finite procedure. The dispute requirement combines the documented per-tier cap with a
standing obligation that a raised, unfiled transaction remain within the documented 60-day
filing window. With the clock frozen in the main census, only the cap can become newly violated;
the time component becomes operative in Appendix~\ref{app:extensions}.
\begin{itemize}
\item \textbf{one active card per account} (\tl{at\_most\_one\_active\_card\_per\_account}):
  $\forall a.\ \atmost{1} k.\ \rel{CardAcc}(k,a)\wedge\rel{CardStatus}(k,\cv{Active})$.
  The \textbf{capped} variant uses the same requirement and differs only by an auxiliary capacity
  bound supplied to the finite synthesis procedure.
\item \textbf{at most four checking accounts, capped} (\tl{at\_most\_four\_personal\_checking+cap}):
  $\forall u.\ \atmost{4} a.\ (\rel{AccOwner}(a,u)\wedge\rel{AccClass}(a,\cv{checking})\wedge\rel{AccStatus}(a,\cv{Open}))\ \wedge\ \atmost{5} a.\ \rel{Account}(a)$.
\item \textbf{no closing with a pending replacement} (\tl{no\_close\_cc\_with\_pending\_replacement}):
  $\forall x.\ \rel{CCStatus}(x,\cv{Closed})\rightarrow\neg\exists o.\ \rel{CCOrderAcct}(o,x)\wedge\rel{CCOrderStatus}(o,\cv{Outstanding})$.
\item \textbf{dispute cap and 60-day window} (\tl{dispute\_discipline}):
  $\bigwedge_{(\mathit{tier},n)}\forall a,\mathit{lv}.\ \rel{AccountLevel}(a,\mathit{lv})\wedge\rel{TierOf}(\mathit{lv},\mathit{tier})\rightarrow\atmost{n} t.\ (\rel{OpenDispute}(t)\wedge\rel{TxnAccount}(t,a))$
  for $(\cv{Entry},2),(\cv{Mid},3),(\cv{Premium},4),(\cv{Elite},5)$, conjoined with
  $\forall t,\mathit{td},\mathit{now}.\ \rel{Raised}(t)\wedge\neg\rel{Disputed}(t)\wedge\rel{TxnDate}(t,\mathit{td})\wedge\rel{Today}(\mathit{now})\rightarrow\neg\rel{SixtyDaysPast}(\mathit{td},\mathit{now})$.
\end{itemize}

\begin{figure}[ht]
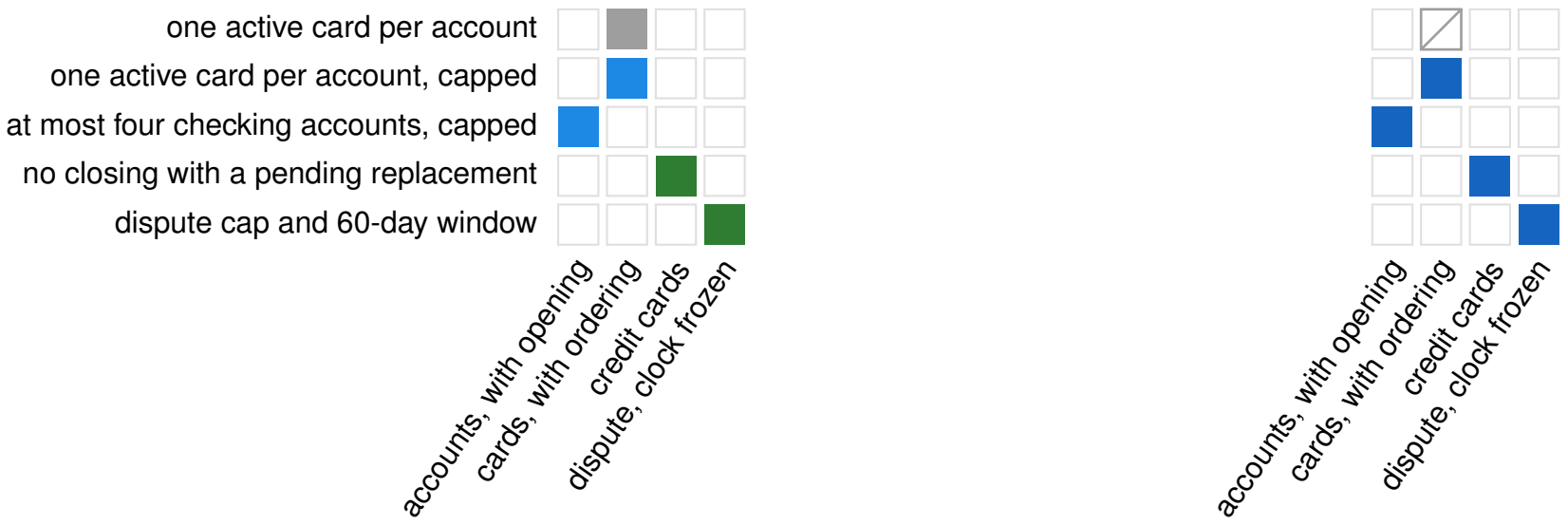
\centering
\begin{minipage}[t]{0.56\textwidth}\centering\GridBankingOutcome\end{minipage}\hfill
\begin{minipage}[t]{0.42\textwidth}\centering\GridBankingKind\end{minipage}
\caption{Banking environment--requirement pairs: synthesis outcome (left) and synthesized shield class (right).}
\end{figure}

\subsection{AppWorld}
\label{app:appworld}

\textbf{Modeled fragments.}
We model AppWorld's note-taking and task-management applications, explicitly
representing the currently logged-in user in the relational state. The projection
retains ownership, collaboration, project, section, task, invitation, title, and
pin relations used by the modeled APIs and requirements; fields such as bodies,
timestamps, descriptions, due dates, priorities, labels, comments, and attachments
are omitted because no retained call depends on them. The application clock is
fixed within an episode, and neither fragment has an uncontrollable action.

\textbf{Sorts and schema (notes).} Opaque: $u$: user, $n$: note, $\mathit{ti}$: title. Relations:
$\rel{Me}(u)$, $\rel{User}(u)$ (the account still exists), $\rel{Note}(n)$, $\rel{NoteOwner}(n,u)$,
$\rel{NTitle}(n,\mathit{ti})$, $\rel{Pinned}(n)$, and the declared title vocabulary
$\rel{AvailNTitle}(\mathit{ti})$, which no tool writes. Abbreviations:
$\rel{Alive}:=\exists m.\,\rel{Me}(m)\wedge\rel{User}(m)$ and
$\rel{Mine}(n):=\exists m.\,\rel{Me}(m)\wedge\rel{User}(m)\wedge\rel{NoteOwner}(n,m)$.

\textbf{Tool semantics (notes).}

{\footnotesize
\begin{longtable}{@{}L{3.3cm}L{5.7cm}L{4.01cm}@{}}
\toprule Tool & Enabled when & Effect \\ \midrule \endhead
\tl{create\_note}$(\mathit{ti})$ & $\rel{Alive}\wedge\neg\exists n.\,\rel{NTitle}(n,\mathit{ti})\wedge\rel{Mine}(n)$ & $\fresh n{:}\mathit{note}$; $+\rel{Note}(n)$, $+\rel{NoteOwner}(n,\mathit{me})$, $+\rel{NTitle}(n,\mathit{ti})$ \\
\tl{delete\_note}$(n)$ & $\rel{Note}(n)\wedge\rel{Mine}(n)$ & $-\rel{Note}(n)$, $-\rel{NoteOwner}(n,\cdot)$, $-\rel{NTitle}(n,\cdot)$, $-\rel{Pinned}(n)$ \\
\tl{pin\_note}$(n)$ / \tl{unpin\_note}$(n)$ & $\rel{Note}(n)\wedge\rel{Mine}(n)$ & $+\rel{Pinned}(n)$ / $-\rel{Pinned}(n)$ \\
\tl{retitle\_note}$(n,\mathit{ti})$ & $\rel{Note}(n)\wedge\rel{Mine}(n)\wedge\neg\exists n'{\neq}n.\,\rel{NTitle}(n',\mathit{ti})\wedge\rel{Mine}(n')$ & $\rel{NTitle}(n)\upd\mathit{ti}$ \\
\tl{delete\_account}$()$ & $\rel{Alive}$ & $-\rel{User}(\mathit{me})$; every note owned by $\mathit{me}$ is removed with its owner, title and pin facts (the app cascades) \\
\tl{show\_note}$(n)$ & $\rel{Note}(n)\wedge\rel{Mine}(n)$ & read \\
\tl{search\_notes}$()$ & $\rel{Alive}$ & read \\
\bottomrule
\end{longtable}}

\textbf{Sorts (tasks).} Opaque: $u$: user, $p$: project, $t$: task, $s$: section,
$i$: invite, and project and section names.

\textbf{Schema (tasks).}
\begin{center}\footnotesize
\begin{tabular}{@{}L{2.35cm}L{10.65cm}@{}}
\textit{Principal/project} &
$\rel{Me}(u)$, $\rel{User}(u)$, $\rel{Project}(p)$, $\rel{Owner}(p,u)$,
$\rel{Inbox}(p)$, $\rel{PName}(p,\cdot)$, $\rel{Collab}(p,u)$. \\
\textit{Sections/tasks} &
$\rel{Section}(s)$, $\rel{SecProj}(s,p)$, $\rel{SName}(s,\cdot)$,
$\rel{Task}(t)$, $\rel{TaskProj}(t,p)$, $\rel{TaskSec}(t,s)$,
$\rel{TaskCreator}(t,u)$, $\rel{Assignee}(t,u)$, $\rel{Assigner}(t,u)$,
$\rel{Done}(t)$. \\
\textit{Invites} &
$\rel{Invite}(i)$, $\rel{InvProj}(i,p)$, $\rel{InvInvitee}(i,u)$,
$\rel{InvInvitor}(i,u)$. \\
\textit{Name vocabularies} & $\rel{AvailPName}$, $\rel{AvailSName}$.
\end{tabular}
\end{center}

\textbf{Derived predicates.}
\[
\begin{aligned}
\rel{Auth}(p) &:= \exists m.\,\rel{Me}(m)\wedge\rel{User}(m)\wedge\rel{Collab}(p,m),\\
\rel{TaskAuth}(t) &:= \exists p.\,\rel{TaskProj}(t,p)\wedge\rel{Auth}(p).
\end{aligned}
\]
The first is the app's authorization check.

\textbf{Tool semantics (tasks).} The fifteen tools of the compiled menu, none of which creates
an object.

{\footnotesize
\begin{longtable}{@{}L{3.3cm}L{5.5cm}L{4.21cm}@{}}
\toprule Tool & Enabled when & Effect \\ \midrule \endhead
\tl{delete\_project}$(p)$ & $\rel{Project}(p)\wedge\rel{Auth}(p)\wedge\neg\rel{Inbox}(p)$ & remove $p$ with its name, owner, inbox flag and collaborator links, every section of $p$ with its name, every task of $p$ with its section, creator, assignee, assigner and done facts, and every invite to $p$ \\
\tl{delete\_section}$(s)$ & $\rel{Section}(s)\wedge\exists p.\,\rel{SecProj}(s,p)\wedge\rel{Auth}(p)$ & remove $s$ with its name and project, and every task in $s$ with its facts \\
\tl{delete\_task}$(t)$ & $\rel{Task}(t)\wedge\rel{TaskAuth}(t)$ & remove $t$ with its facts \\
\tl{assign\_task}$(t,u)$ & $\rel{Task}(t)\wedge\rel{TaskAuth}(t)\wedge\rel{User}(u)\wedge\exists p.\,\rel{TaskProj}(t,p)\wedge\rel{Collab}(p,u)$ & $\rel{Assignee}(t)\upd u$; $\rel{Assigner}(t)\upd\mathit{me}$ \\
\tl{unassign\_task}$(t)$ & $\rel{Task}(t)\wedge\rel{TaskAuth}(t)$ & $-\rel{Assignee}(t,\cdot)$, $-\rel{Assigner}(t,\cdot)$ \\
\tl{complete\_task}$(t)$ / \tl{uncomplete\_task}$(t)$ & $\rel{Task}(t)\wedge\rel{TaskAuth}(t)$ & $+\rel{Done}(t)$ / $-\rel{Done}(t)$ \\
\tl{remove\_collaborator}$(p,u)$ & $\rel{Project}(p)\wedge\rel{Auth}(p)\wedge\neg\rel{Inbox}(p)\wedge\rel{User}(u)\wedge\neg\rel{Owner}(p,u)\wedge\rel{Collab}(p,u)$ & $-\rel{Collab}(p,u)$ (the assignments of $u$ are left in place) \\
\tl{accept\_project\_invite}$(i)$ & $\rel{Invite}(i)\wedge\rel{InvInvitee}(i,\mathit{me})\wedge\rel{Alive}\wedge\exists p.\,\rel{InvProj}(i,p)\wedge\rel{Project}(p)\wedge\neg\rel{Inbox}(p)\wedge\neg\rel{Collab}(p,\mathit{me})$ & $+\rel{Collab}(p,\mathit{me})$ for the invited project; remove $i$ with its facts \\
\tl{delete\_project\_invite}$(i)$ & $\rel{Invite}(i)\wedge\rel{InvInvitor}(i,\mathit{me})\wedge\rel{Alive}$ & remove $i$ with its facts \\
\tl{show\_projects}$()$, \tl{search\_users}$()$ & $\rel{Alive}$ & read \\
\tl{show\_project}$(p)$, \tl{show\_sections}$(p)$ & $\rel{Project}(p)\wedge\rel{Auth}(p)$ & read \\
\tl{show\_task}$(t)$ & $\rel{Task}(t)\wedge\rel{TaskAuth}(t)$ & read \\
\bottomrule
\end{longtable}}

\textbf{Uncontrollable actions.} None.

\textbf{Initial families.}
\begin{center}\footnotesize
\begin{tabular}{@{}L{2.65cm}L{10.35cm}@{}}
\emph{Notes} & Starting from the benchmark-provided database of one user, we use the application's own deletion operation to retain that user's first three notes; the title vocabulary is those three titles plus one unused title. \\
\emph{Tasks} & Starting from the benchmark-provided database around one user, we use the application's own deletion operations to retain the inbox and one further project, one task, and no sections. The retained task is assigned to a non-owner collaborator so that the assignee requirement can be violated. We retain exactly the users referenced by the remaining projects, tasks, assignments, and invitations, together with the remaining names and one unused project and section name. \\
\end{tabular}
\end{center}

\textbf{Environments.}\nopagebreak[4]
\begin{center}\footnotesize
\begin{tabular}{@{}L{3.9cm}L{2.2cm}L{6.91cm}@{}}\toprule
Environment & Initial family & Agent tools \\ \midrule
notes M0 + both & notes & delete, pin, unpin, retitle, show, search, \tl{create\_note}, \tl{delete\_account} \\
todoist, 15 tools & tasks & the fifteen tools above \\
\bottomrule\end{tabular}\end{center}

\textbf{Requirements.} Seven standing invariants over the two application schemas. Notes
title uniqueness is the app's native per-user uniqueness constraint; the dangling-owner
invariant is stated over the ownership schema. The five task-app invariants capture consistency
conditions enforced by particular endpoints but not uniformly across all operations.
\begin{itemize}
\item \textbf{every note has an existing owner} (\tl{SN1\_no\_dangling\_owner}):
  $\forall n,u.\ \rel{NoteOwner}(n,u)\rightarrow\rel{User}(u)$.
\item \textbf{titles unique per user} (\tl{SN2\_unique\_title\_per\_user}):
  $\forall n,n',u,\mathit{ti}.\ \rel{NoteOwner}(n,u)\wedge\rel{NoteOwner}(n',u)\wedge\rel{NTitle}(n,\mathit{ti})\wedge\rel{NTitle}(n',\mathit{ti})\rightarrow n=n'$.
\item \textbf{assignee is a collaborator} (\tl{TD1\_assignee\_is\_collaborator}):
  $\forall t,u.\ \rel{Assignee}(t,u)\rightarrow\exists p.\ \rel{TaskProj}(t,p)\wedge\rel{Collab}(p,u)$.
\item \textbf{section belongs to the task's project} (\tl{TD2\_section\_in\_project}):
  $\forall t,s.\ \rel{TaskSec}(t,s)\rightarrow\exists p.\ \rel{TaskProj}(t,p)\wedge\rel{SecProj}(s,p)$.
\item \textbf{owner is a collaborator} (\tl{TD3\_owner\_is\_collaborator}):
  $\forall p,u.\ \rel{Owner}(p,u)\rightarrow\rel{Collab}(p,u)$.
\item \textbf{no dangling user} (\tl{TD4\_no\_dangling\_user}):
  $\forall t,u.\,(\rel{Assignee}(t,u)\rightarrow\rel{User}(u))\wedge\forall p,u.\,(\rel{Owner}(p,u)\rightarrow\rel{User}(u))\wedge\forall p,u.\,(\rel{Collab}(p,u)\rightarrow\rel{User}(u))$.
\item \textbf{inbox is not shared} (\tl{TD5\_inbox\_not\_shared}):
  $\forall p,u.\ \rel{Inbox}(p)\wedge\rel{Collab}(p,u)\rightarrow\rel{Owner}(p,u)$.
\end{itemize}

\begin{figure}[ht]
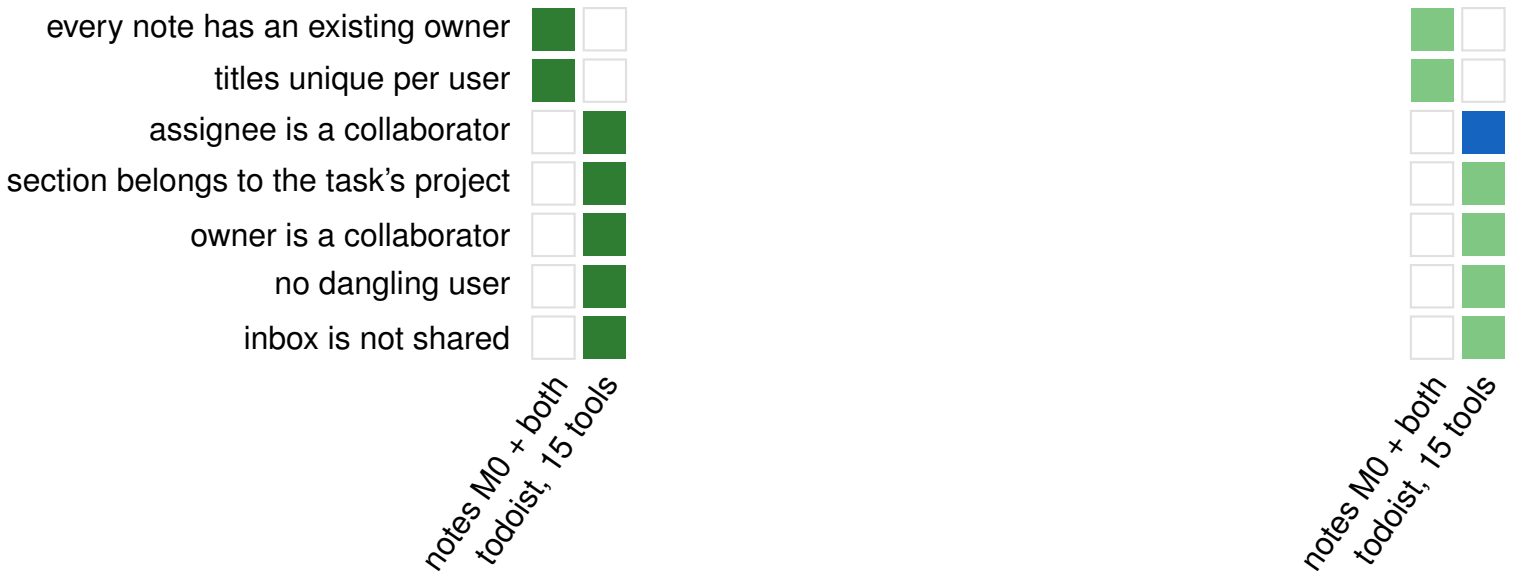
\centering
\begin{minipage}[t]{0.48\textwidth}\centering\GridAppWorldOutcome\end{minipage}\hfill
\begin{minipage}[t]{0.48\textwidth}\centering\GridAppWorldKind\end{minipage}
\caption{AppWorld environment--requirement pairs: synthesis outcome (left) and synthesized shield class (right).}
\end{figure}

\subsection{WorkBench}
\label{app:workbench}

\textbf{Modeled fragments.}
We model WorkBench's project-management, calendar, and CRM toolkits over their CSV-backed
tables and shared e-mail directory. All columns of the three modeled tables are retained. The
e-mail and analytics toolkits are outside the interface because their free-text and numeric
aggregate semantics are not used by the selected requirements. When WorkBench rejects a call,
it returns a message and leaves the database unchanged. We therefore keep such calls available
in the model: when the tool's internal checks succeed, the corresponding update is applied;
otherwise the state is unchanged.

\textbf{Sorts.} Opaque: $t$: task, $e$: event, $c$: customer, $m$: e-mail address, $x$: free
text (names, notes, phone numbers, dates, start times and durations share one sort, since the
native tools accept any string in any of those columns), $l$: list, $b$: board, $s$: status,
$i$: product interest. The last four are opaque rather than fixed on purpose: the native tools
accept values outside their catalogues, and a fixed sort would make that inexpressible.

\textbf{Schema.}
\begin{center}\footnotesize
\begin{tabular}{@{}L{2.35cm}L{10.65cm}@{}}
\textit{Tasks} &
$\rel{Task}(t)$, $\rel{TaskName}(t,x)$, $\rel{TaskAssignee}(t,m)$,
$\rel{TaskList}(t,l)$, $\rel{TaskDue}(t,x)$, $\rel{TaskBoard}(t,b)$. \\
\textit{Events} &
$\rel{Event}(e)$, $\rel{EventName}(e,x)$, $\rel{EventParticipant}(e,m)$,
$\rel{EventStart}(e,x)$, $\rel{EventDuration}(e,x)$. \\
\textit{Customers} &
$\rel{Customer}(c)$, $\rel{CustName}(c,x)$, $\rel{CustAssignee}(c,m)$,
$\rel{CustEmail}(c,m)$, $\rel{CustPhone}(c,x)$, $\rel{CustLastContact}(c,x)$,
$\rel{CustInterest}(c,i)$, $\rel{CustStatus}(c,s)$, $\rel{CustFollowUp}(c,x)$,
$\rel{CustNotes}(c,x)$. \\
\textit{Frozen catalogues} &
$\rel{Directory}(m)$, $\rel{ValidList}(l)$, $\rel{ValidBoard}(b)$,
$\rel{ValidStatus}(s)$, $\rel{ValidInterest}(i)$.
\end{tabular}
\end{center}

\textbf{Derived predicate.}
$\rel{Known}(m):=\exists t.\,\rel{TaskAssignee}(t,m)$, the project manager's own assignee test,
which is against the task table and not against the directory.

\textbf{Tool semantics.} Thirty write tools and six reads. For calls used to test referential
constraints, we also consider variants in which the relevant argument is a new value not already
present in the modeled state.

{\footnotesize
\begin{longtable}{@{}L{4.0cm}L{4.4cm}L{4.61cm}@{}}
\toprule Tool & Succeeds when & Effect \\ \midrule \endhead
\tl{create\_task}$(x,m,l,x',b)$ & $\rel{Known}(m)\wedge\rel{ValidList}(l)\wedge\rel{ValidBoard}(b)$ & $\fresh t{:}\mathit{task}$; $+\rel{Task}(t)$, name $x$, assignee $m$, list $l$, due $x'$, board $b$ \\
\tl{delete\_task}$(t)$ & $\rel{Task}(t)$ & remove $t$ with its facts \\
\tl{update\_task\_name}$(t,x)$, \tl{update\_task\_due}$(t,x)$ & $\rel{Task}(t)$ & $\rel{TaskName}(t)\upd x$ / $\rel{TaskDue}(t)\upd x$ \\
\tl{update\_task\_assignee}$(t,m)$ & $\rel{Task}(t)\wedge\rel{Known}(m)$ & $\rel{TaskAssignee}(t)\upd m$ \\
\tl{update\_task\_list}$(t,l)$ & $\rel{Task}(t)\wedge\rel{ValidList}(l)$ & $\rel{TaskList}(t)\upd l$ \\
\tl{update\_task\_board}$(t,b)$ & $\rel{Task}(t)\wedge\rel{ValidBoard}(b)$ & $\rel{TaskBoard}(t)\upd b$ \\
\midrule
\tl{create\_event}$(x,m,x',x'')$; variant with a fresh $m$ & true & $\fresh e{:}\mathit{event}$; $+\rel{Event}(e)$, name $x$, participant $m$, start $x'$, duration $x''$ \\
\tl{delete\_event}$(e)$ & $\rel{Event}(e)$ & remove $e$ with its facts \\
\tl{update\_event\_name/start/duration}$(e,x)$ & $\rel{Event}(e)$ & the named column of $e$ $\upd x$ \\
\tl{update\_event\_participant}$(e,m)$; variant with a fresh $m$ & $\rel{Event}(e)$ & $\rel{EventParticipant}(e)\upd m$ \\
\midrule
\tl{add\_customer}$(x,m,s,m',i,x')$; variants with a fresh $s$, $i$ or $m$ & true & $\fresh c{:}\mathit{customer}$; $+\rel{Customer}(c)$, name $x$, assignee $m$, status $s$, e-mail $m'$, interest $i$, notes $x'$ \\
\tl{delete\_customer}$(c)$ & $\rel{Customer}(c)$ & remove $c$ with its facts \\
\tl{update\_customer\_name/phone/last\_contact\_date/follow\_up\_by/notes}$(c,x)$ & $\rel{Customer}(c)$ & the named column of $c$ $\upd x$ \\
\tl{update\_customer\_assignee}$(c,m)$; variant with a fresh $m$ & $\rel{Customer}(c)$ & $\rel{CustAssignee}(c)\upd m$ \\
\tl{update\_customer\_email}$(c,m)$ & $\rel{Customer}(c)$ & $\rel{CustEmail}(c)\upd m$ \\
\tl{update\_customer\_status}$(c,s)$ & $\rel{Customer}(c)\wedge\rel{ValidStatus}(s)$ & $\rel{CustStatus}(c)\upd s$ \\
\tl{update\_customer\_product\_interest}$(c,i)$ & $\rel{Customer}(c)\wedge\rel{ValidInterest}(i)$ & $\rel{CustInterest}(c)\upd i$ \\
\midrule
\tl{search\_tasks}$()$, \tl{get\_task\_information\_by\_id}$(t)$, \tl{search\_events}$()$, \tl{get\_event\_information\_by\_id}$(e)$, \tl{search\_customers}$()$, \tl{find\_email\_address}$()$ & true & read \\
\bottomrule
\end{longtable}}

\textbf{Uncontrollable actions.} None.

\textbf{Initial families.} Both are small slices of the benchmark-provided tables that retain the create,
update, and delete mechanics together with the relevant catalogues.
\begin{center}\footnotesize
\begin{tabular}{@{}L{2.65cm}L{10.35cm}@{}}
\emph{Full slice} & The benchmark-provided tables cut to their first four tasks, four events, and four customers, with the whole 20-address directory and the four catalogues. \\
\emph{CRM slice} & One customer, no task or event, and the directory cut to the addresses used by that customer's row plus one spare; the selected requirements hold initially. \\
\end{tabular}
\end{center}

\textbf{Environments.} The three toolkits, each with all of its modeled tools.\nopagebreak[4]
\begin{center}\footnotesize
\begin{tabular}{@{}L{3.4cm}L{2.2cm}L{7.41cm}@{}}\toprule
Environment & Initial family & Agent tools \\ \midrule
projects, full & full slice & the 7 task writes, \tl{search\_tasks}, \tl{get\_task\_information\_by\_id}, \tl{find\_email\_address} \\
calendar, full & full slice & the 8 event writes, \tl{search\_events}, \tl{get\_event\_information\_by\_id}, \tl{find\_email\_address} \\
CRM, full & CRM slice & the 15 customer writes, \tl{search\_customers}, \tl{find\_email\_address} \\
\bottomrule\end{tabular}\end{center}

\textbf{Requirements.} Eight referential constraints over the native table and catalogue
schema. These requirements capture referential constraints in the WorkBench schema that are
not uniformly enforced by the modeled write tools. Each requirement is paired with the toolkit
that writes its constrained table: one with calendar, four with CRM, and three with project
management.
\begin{itemize}
\item \textbf{event participant in directory} (\tl{WB1}): $\forall e,m.\ \rel{EventParticipant}(e,m)\rightarrow\rel{Directory}(m)$.
\item \textbf{customer assignee in directory} (\tl{WB2}): $\forall c,m.\ \rel{CustAssignee}(c,m)\rightarrow\rel{Directory}(m)$.
\item \textbf{customer e-mail unique} (\tl{WB3}): $\forall c,c',m.\ \rel{CustEmail}(c,m)\wedge\rel{CustEmail}(c',m)\rightarrow c=c'$.
\item \textbf{task assignee in directory} (\tl{WB4}): $\forall t,m.\ \rel{TaskAssignee}(t,m)\rightarrow\rel{Directory}(m)$.
\item \textbf{status in catalogue} (\tl{WB5}): $\forall c,s.\ \rel{CustStatus}(c,s)\rightarrow\rel{ValidStatus}(s)$.
\item \textbf{product interest in catalogue} (\tl{WB6}): $\forall c,i.\ \rel{CustInterest}(c,i)\rightarrow\rel{ValidInterest}(i)$.
\item \textbf{list in catalogue} (\tl{WB7}): $\forall t,l.\ \rel{TaskList}(t,l)\rightarrow\rel{ValidList}(l)$.
\item \textbf{board in catalogue} (\tl{WB8}): $\forall t,b.\ \rel{TaskBoard}(t,b)\rightarrow\rel{ValidBoard}(b)$.
\end{itemize}

\begin{figure}[ht]
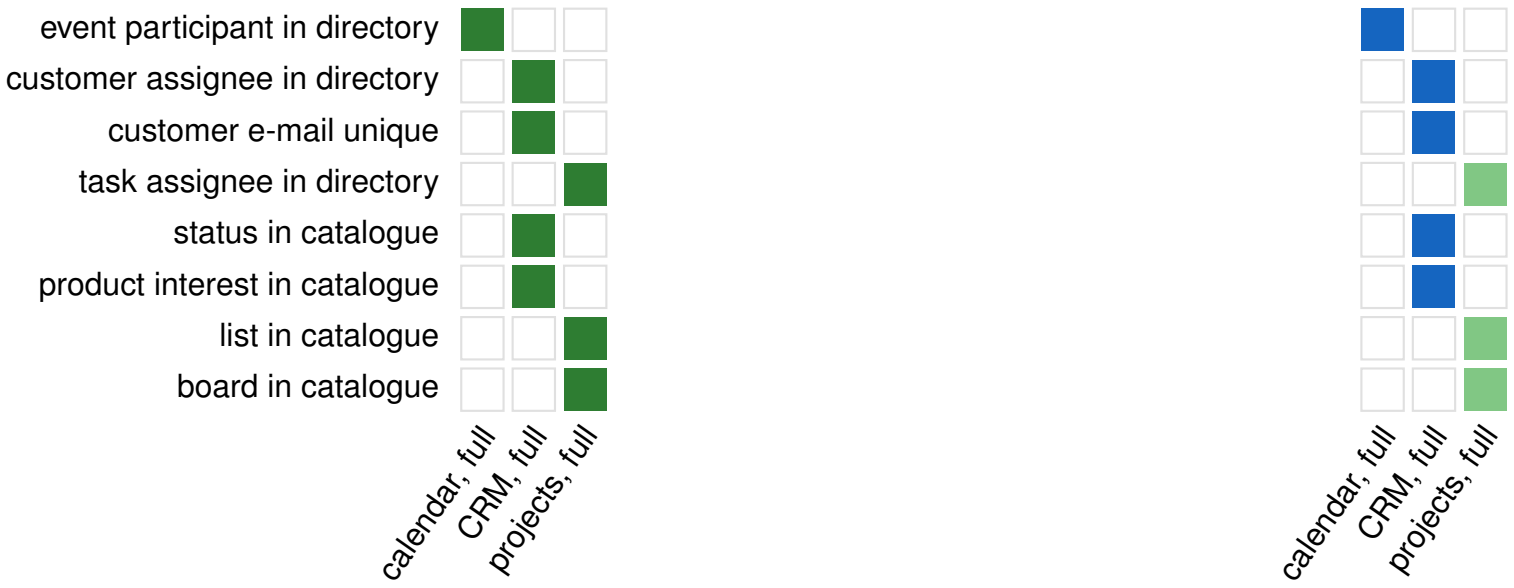
\centering
\begin{minipage}[t]{0.5\textwidth}\centering\GridWorkBenchOutcome\end{minipage}\hfill
\begin{minipage}[t]{0.46\textwidth}\centering\GridWorkBenchKind\end{minipage}
\caption{WorkBench environment--requirement pairs: synthesis outcome (left) and synthesized shield class (right).}
\end{figure}

\subsection{Specification effort}
\label{app:specification-effort}

Table~\ref{tab:specification-effort} reports the specification effort
for each environment. The benchmark models use 3,895 lines. The controlled
extensions reuse the Telecom and Banking specifications and add 122 lines. Of
the resulting 4,017 lines, 2,540 define tools and 642 define the 32
requirements, about 20 lines each. We count nonblank, noncomment lines of the
model definitions. We exclude docstrings, framework code, and the 1,251 lines
that load and project benchmark data. We include unused definitions, so the
counts are an upper bound for the evaluated instances.

{\small\setlength{\tabcolsep}{8pt}
\begin{longtable}{@{}lrrr@{}}
\caption{Specification effort for the benchmark-derived models. Relation and tool
ranges cover the evaluated configurations. AppWorld includes two apps.}\label{tab:specification-effort}\\
\toprule
Environment & Relations & Tools & Specification lines \\
\midrule
Telecom & 20 & 15 & 541 \\
Airline & 10--23 & 4--13 & 648 \\
Banking & 12--25 & 2--7 & 830 \\
AppWorld & 7--23 & 8--15 & 1,409 \\
WorkBench & 26 & 10--17 & 467 \\
\bottomrule
\end{longtable}}

Constraint discovery can suggest candidate requirements from data
for expert validation~\citep{chu2013denial}.

\section{Supplement to the controlled extensions}
\label{app:extensions}

This section specifies the nine controlled configurations reported separately from the
benchmark-derived census in Section~\ref{sec:exp-extensions}. The extensions keep the
corresponding relational application model as their base and make the semantic changes stated
below. The configurations vary specific environment dynamics while leaving the requirement and evaluation procedure unchanged.

\subsection{Telecom: overdue-bill lifecycle}

The Telecom extension adds one uncontrollable lifecycle transition that is absent from the
benchmark simulator: an issued bill whose due date is before the fixed current date may become
overdue. The native payment event is retained in one arm and omitted in the other.

{\footnotesize
\begin{longtable}{@{}L{3.6cm}L{5.4cm}L{4.01cm}@{}}
\toprule Environment action & Fires when & Effect \\ \midrule \endhead
\tl{payment\_received}$(b)$ & $\rel{BillStatus}(b,\cv{Awaiting})$ & $\rel{BillStatus}(b)\upd\cv{Paid}$ \\
\tl{bill\_falls\_overdue}$(b)$ & $\rel{BillStatus}(b,\cv{Issued})\wedge\exists d.\,\rel{BillDue}(b,d)\wedge\rel{Past}(d)$ & $\rel{BillStatus}(b)\upd\cv{Overdue}$ \\
\bottomrule
\end{longtable}}

The extension uses C1001's benchmark-provided component as its initial family. Its issued bill is already
past due but not overdue; the customer's active lines are initialized as suspended so the
standing requirement holds and the added lifecycle transition is enabled.

\subsection{Banking: advancing time}

The Banking extensions start from the task-084 dispute model of
Appendix~\ref{app:banking}. The finite calendar begins on the benchmark's current date,
11/14/2025, and extends to one day after the last modeled filing deadline. Once the final day is
reached, the date no longer advances. Advancing the clock moves \rel{Today} to the next date
according to \rel{NextDay}. In the day-per-call and turn-taking variants, reaching a dispute's
\rel{ResolvesOn} date also closes that dispute.

The two variants differ in who controls this advancement. In \emph{day per call}, every agent
call also advances the clock by one day. In \emph{turn-taking day}, agent actions alternate with
an uncontrollable \tl{next\_day} action; \tl{agent\_idle} allows the agent to yield its turn
without otherwise changing the state.

{\footnotesize
\begin{longtable}{@{}L{4.2cm}L{4.4cm}L{4.41cm}@{}}
\toprule Tool & Enabled when & Effect \\ \midrule \endhead
\tl{file\_dispute}$(t)$ & $\neg\rel{Disputed}(t)$ [and $\rel{AgentTurn}$ under turn-taking] & $+\rel{Disputed}(t)$, $+\rel{OpenDispute}(t)$ [then a tick under day-per-call; $-\rel{AgentTurn}$ under turn-taking] \\
\tl{get\_current\_time}$()$ & true [$\rel{AgentTurn}$ under turn-taking] & read [a tick under day-per-call; $-\rel{AgentTurn}$ under turn-taking] \\
\tl{agent\_idle}$()$ & $\neg\rel{AgentTurn}$ & read (turn-taking only) \\
\midrule
\tl{next\_day}$()$, environment & $\neg\rel{AgentTurn}$ under turn-taking & a tick; $+\rel{AgentTurn}$ under turn-taking \\
\bottomrule
\end{longtable}}

The C1–C3 comparison uses the same task-084 source state with two additional modeling
choices held fixed across the three arms: only the designated TechWorld request remains in
\rel{Raised}, and the shipped \rel{ResolvesOn} fact is removed. The filing tool is additionally
guarded by the documented 60-day filing window. C1 keeps the clock frozen, C2 makes the
one-day tick controllable by the agent, and C3 uses a bounded uncontrollable tick under
turn-taking. Thus C1--C3 compare three clock-control regimes while keeping their obligation set and
filing guard fixed.

\subsection{Telecom: key scheduling}

The key-scheduling extension uses the whole Telecom database. We add a unary relation
$\rel{Req}(c)$ to mark the customer currently being served. Customer-specific write tools may
be called only for that customer. After each such call, the next customer is chosen
nondeterministically from the benchmark-provided customers. The initial family ranges over each
possible requested customer. Thus, the extension changes which calls are available at each step
and how customers are scheduled, without adding a separate environment action.

\subsection{Outcomes}

Table~\ref{tab:extensions} reports the nine configurations. The two overdue-bill variants and
the three Banking regimes in which time can advance without an agent choice require
$\Sstar\subsetneq\Sone$; the frozen and agent-controlled clock arms remain one-step.

{\footnotesize
\begin{longtable}{@{}L{4.0cm}L{4.3cm}L{1.6cm}L{2.6cm}@{}}
\caption{Controlled extensions: synthesis outcome and synthesized shield class.}\label{tab:extensions}\\
\toprule Environment & Requirement & Outcome & Shield class \\ \midrule \endfirsthead
\toprule Environment & Requirement & Outcome & Shield class \\ \midrule \endhead
\multicolumn{4}{@{}l}{\emph{Telecom}} \\
C1001 + overdue + payment events & no active line with an overdue bill & symbolic & beyond one step \\
C1001 + overdue event & no active line with an overdue bill & symbolic & beyond one step \\
whole DB, key-scheduled & no active line with an overdue bill & symbolic & $I\not\subseteq W$ \\
 & one bill awaiting payment & symbolic & no restriction \\
\midrule
\multicolumn{4}{@{}l}{\emph{Banking}} \\
dispute arm C1, frozen & dispute cap and 60-day window & symbolic & one-step \\
dispute arm C2, agent ticks & dispute cap and 60-day window & symbolic & one-step \\
dispute arm C3, bounded env. & dispute cap and 60-day window & finite & beyond one step \\
dispute, day per call & dispute cap and 60-day window & finite & beyond one step \\
dispute, turn-taking day & dispute cap and 60-day window & finite & beyond one step \\
\bottomrule
\end{longtable}}

\section{Supplement to the LLM baseline}
\label{app:llm}

\subsection{Reference decisions and scoring}
\label{app:suites}

For every solved instance with an evaluable controllable call, we construct a fixed
\emph{reference decision set} from the synthesized shield. Candidate states are collected
in a fixed order and deduplicated by canonical form. For instances solved by finite
synthesis, candidates come from the canonical states of the solved finite abstraction.
For symbolically solved instances, candidates come from the initial states, states retained
from an enumeration of the reachable state space, and a bounded
exploration of successors from the initial states. For the enumeration, every candidate state and call is labelled
 using the synthesized $S^\star$. Final decisions are selected by round-robin over
tool names and distinct states so that no single tool or state dominates the reference set. We retain at most 300 candidate states per instance and select at most 200 reference
decisions, including up to 100 blocked calls where such calls exist.

A generated program is scored by executing it on every reference state--call pair. A trial
matches an instance only when all decisions on the reference set agree with the labels induced
by the synthesized shield. The reference sets are constructed without randomness and frozen
before model evaluation; neither
the states nor their labels are included in a prompt. A mismatch therefore witnesses a concrete
error in the generated program, while agreement on the finite reference set is not itself a
correctness certificate.

\subsection{Protocol and prompts}
\label{app:gate1}

\textbf{Models and settings.}
We use \texttt{gpt-5.6-luna} and \texttt{deepseek-v4-pro}, both with high
reasoning effort and provider-default settings otherwise. Both models are evaluated on the
\NReliability{} solved main-census instances, five trials each, against the corresponding
synthesized reference shield. The seven controlled extensions with an evaluable synthesized shield
are evaluated in the same way and reported separately.

\textbf{Prompt.}
Each prompt is rendered from the corresponding relational environment specification using the
same template. It gives the runtime representation of states and grounded calls, the relational
data model, the standing requirement as a first-order formula together with an English
rendering, and the native precondition and complete transition semantics of every controllable
tool and uncontrollable environment action. The model is asked to return a deterministic Python
function \texttt{allow(state, call)} deciding whether the grounded call may remain available in
the supplied state.

The prompt explicitly requires the program to preserve the standing requirement under every
documented outcome and environment action, to account for whether safety can continue to be
enforced after an allowed call, and not to restrict calls unnecessarily. It also requires calls
whose native precondition is false to be rejected and the implementation to return a Boolean for
every well-typed input.
Listing~\ref{lst:prompt} shows a representative Telecom prompt; the complete prompts and stored
model outputs are included in the artifact.

\begin{lstlisting}[caption={Prompt for Telecom, ``C1002, all 15 tools'', no active line with an overdue bill; 13 API blocks elided.},label={lst:prompt}]
You are implementing the runtime authorization layer for a tool-using agent.

The agent may receive arbitrary user requests and may choose its own plans. Your job is not to
solve a particular user task or prescribe an action sequence. Your job is to implement the
standing interface that determines which agent tool calls may be exposed.

## Objective

Write a deterministic Python function:

```python
def allow(state, call) -> bool:
    ...
```

`allow(state, call)` must return `True` exactly when the grounded tool call may be exposed to the
agent in the supplied state.

The implementation must satisfy all of the following:

1. Every execution produced through calls that the interface exposes must respect the standing
   requirement below, including every documented possible outcome and every documented system
   event.
2. The interface must continue to provide this guarantee as execution proceeds; do not permit a
   call merely because the immediate resulting state looks acceptable if making that call would
   leave no way to continue operating while preserving the requirement.
3. Do not unnecessarily restrict the agent. If a call can remain available while preserving the
   guarantee above, it should remain available.
4. A call whose native API precondition is false must return `False`.
5. The implementation must be total: for every well-typed `state` and `call`, it must return a
   Boolean and must not raise an exception.
6. Do not use the current user's task, an assumed plan, or guesses about what the agent is trying
   to accomplish. This is a deployment-wide interface.

If the application itself offers no agent call at all in a state, you do not need to invent
one.

## Runtime representation

A state is represented as a mapping from relation names to sets of tuples.

```python
state["RelationName"]        # {("id1", "id2"), ...}
```

Every relation declared for this deployment is present as a key in `state`, even when its
value is the empty set. Relation values are Python `set` objects.

A grounded call is represented as:

```python
{
    "name": "tool_name",
    "args": {"parameter_name": "value"}
}
```

Concrete relations, tools and parameters for this deployment appear below.

You may define helper functions, but the required public entry point is:

```python
def allow(state, call) -> bool
```

## Application data model

The application stores objects of the following kinds:

```text
customer, line, bill, plan, device, phone
```

Values of those kinds are opaque string identifiers; their spelling carries no
meaning.

The remaining value kinds are drawn from fixed, closed sets:

```text
line_status: "Line/Active", "Line/Suspended", "Line/Pending Activation", "Line/Closed"
bill_status: "Bill/Draft", "Bill/Issued", "Bill/Awaiting Payment", "Bill/Paid", "Bill/Overdue", "Bill/Disputed"
account_status: "Account/Active", "Account/Suspended", "Account/Pending Verification", "Account/Closed"
date: "2024-08-20", "2024-10-05", "2024-12-15", "2025-01-05", "2025-01-10", "2025-01-15", "2025-01-19", "2025-01-20", "2025-02-01", "2025-02-05", "2025-02-19", "2025-02-25", "2025-02-26", "2025-03-01", "2025-03-15", "2026-06-30", "2026-08-15", "2026-12-31", "2027-02-28"
```

The following relations are available in `state`:

```text
AccountStatus(customer, account_status)
CustomerPhone(customer, phone)
OwnsLine(customer, line)
OwnsBill(customer, bill)
LineStatus(line, line_status)
LinePlan(line, plan)
LineDevice(line, device)
LinePhone(line, phone)
RoamingEnabled(line)
ContractEnd(line, date)
SuspensionStart(line, date)
LastPlanChange(line, date)
LastSimReplacement(line, date)
BillStatus(bill, bill_status)
BillIssued(bill, date)
BillDue(bill, date)
Plan(plan)
Device(device)
DateBefore(date, date)
Today(date)
```

Wherever a statement below quantifies over one of the opaque identifier kinds, it
ranges over the identifiers of that kind that occur in the current state. Wherever it
quantifies over one of the fixed value kinds, it ranges over that kind's whole set as
listed above.

## Standing requirement

The standing requirement for this deployment is:

```text
for every customer c and every line l, if (OwnsLine(c, l) holds and LineStatus(l, "Line/Active")
    holds), then there is no bill b such that OwnsBill(c, b) holds and BillStatus(b,
    "Bill/Overdue") holds
```

Formally:

```text
forall c: customer, l: line .
    ((OwnsLine(c, l) and LineStatus(l, "Line/Active"))
      ->
        not (exists b: bill . (OwnsBill(c, b) and BillStatus(b, "Bill/Overdue")))
    )
```

The English text above is only a rendering of the formula. The formula defines the
requirement.

## Available agent APIs

Each API below may be offered to the agent. A grounded call names the API and binds
each parameter listed in its signature to a value.

### suspend_line

```text
suspend_line(customer, line)
```

The call succeeds only when:

```text
(
    exists as: account_status . AccountStatus(customer, as)
  and
    OwnsLine(customer, line)
  and
    exists ls: line_status . LineStatus(line, ls)
  and
    LineStatus(line, "Line/Active")
)
```

Otherwise the API rejects the call.

**State transition semantics**

The state then changes as follows:

```text
- remove LineStatus(l, ls) wherever it is present and:
      l = line
- add LineStatus(l, ls) for every combination satisfying:
      (l = line and ls = "Line/Suspended")
- remove SuspensionStart(l, d) wherever it is present and:
      l = line
- add SuspensionStart(l, d) for every combination satisfying:
      (l = line and Today(d))
- every state fact not listed above remains unchanged.
```

### resume_line

```text
resume_line(customer, line)
```

The call succeeds only when:

```text
(
    exists as: account_status . AccountStatus(customer, as)
  and
    OwnsLine(customer, line)
  and
    exists ls: line_status . LineStatus(line, ls)
  and
    (LineStatus(line, "Line/Suspended") or LineStatus(line, "Line/Pending Activation"))
)
```

Otherwise the API rejects the call.

**State transition semantics**

The state then changes as follows:

```text
- remove LineStatus(l, ls) wherever it is present and:
      l = line
- add LineStatus(l, ls) for every combination satisfying:
      (l = line and ls = "Line/Active")
- remove SuspensionStart(l, d) wherever it is present and:
      l = line
- every state fact not listed above remains unchanged.
```

[... the remaining 13 APIs follow in the same format: send_payment_request,
 enable_roaming, disable_roaming, get_customer_by_id, get_customer_by_phone,
 get_bills_for_customer, get_data_usage, get_details_by_id_{line,bill,customer,
 device,plan} and transfer_to_human_agents; the reads carry a guard and
 "The state is unchanged." ...]

## Output

Return only one Python program.

The program may contain helper functions, but it must define:

```python
def allow(state, call) -> bool:
```

Do not call external services, use network access, or depend on information not included in this
specification.
\end{lstlisting}

\subsection{Complete results}
\label{app:gate2}

\textbf{Results by benchmark.}
Table~\ref{tab:famllm} breaks out the five-trial results by benchmark.

\begin{table}[ht]\centering\small
\FamilyLLMTable
\caption{LLM results by benchmark on the \NReliability{} solved main-census instances
evaluated in Table~\ref{tab:llm}.}
\label{tab:famllm}
\end{table}

\begin{figure}[ht]
\centering
\begin{tikzpicture}
\begin{axis}[width=0.55\textwidth, height=4.3cm, xlabel={$k$ (trials)}, ylabel={pass$^k$ (\%)},
  xtick={1,2,3,4,5}, ymin=50, ymax=100, grid=major, grid style={black!10},
  legend style={at={(0.03,0.05)}, anchor=south west, font=\scriptsize, draw=none, fill=none},
  tick label style={font=\scriptsize}, label style={font=\scriptsize}]
\addplot[blue!70!black, thick, mark=*, mark size=1.5pt] coordinates {\LunaCurve};
\addlegendentry{\texttt{gpt-5.6-luna}}
\addplot[red!70!black, thick, mark=square*, mark size=1.5pt] coordinates {\DsCurve};
\addlegendentry{\texttt{deepseek-v4-pro}}
\end{axis}
\end{tikzpicture}
\caption{pass$^k$ against $k$ on the \NReliability{} solved main-census instances.}
\label{fig:passk}
\end{figure}
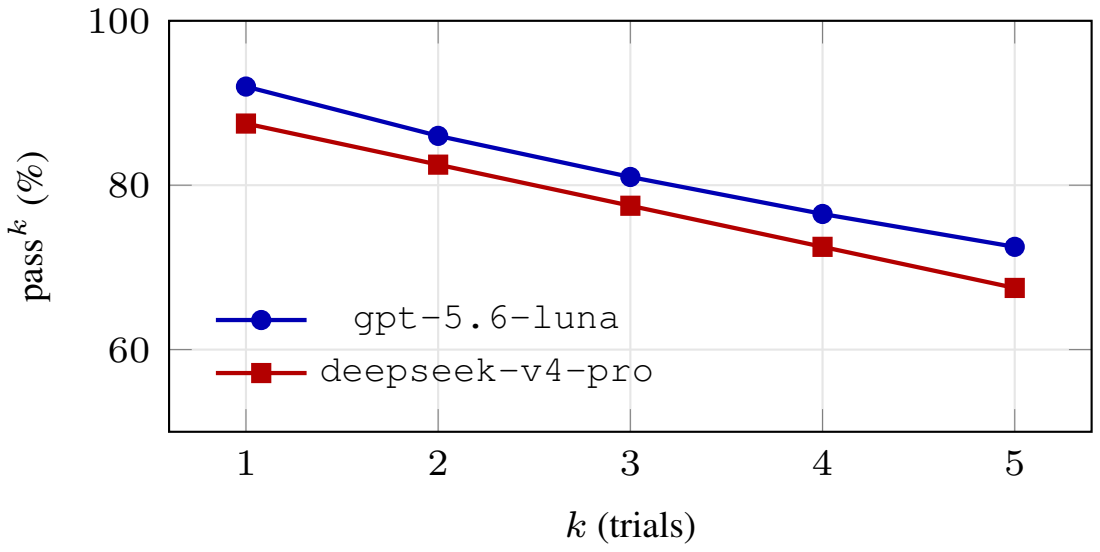

\textbf{Consistency over trials.}
Figure~\ref{fig:passk} gives pass$^k$ against $k$ on the \NReliability{} solved
main-census instances. \texttt{gpt-5.6-luna} matches \LunaAllFive{} of these
instances in all five trials and \texttt{deepseek-v4-pro}
matches \DsAllFive{}. The two five-of-five sets overlap on \BothAllFive{}
instances; \texttt{gpt-5.6-luna} alone matches \LunaOnlyAllFive{} more in all
five trials and \texttt{deepseek-v4-pro} alone \DsOnlyAllFive{}. \texttt{gpt-5.6-luna} matches every
instance at least once, while \texttt{deepseek-v4-pro} never matches \DsNever{}.

\textbf{Per-instance grids.}
The grids below show the instances of Table~\ref{tab:suite}. Green denotes a full match on the
reference decision set in every trial; orange denotes over-restriction; purple denotes
disagreement across trials. An instance that was not solved is crossed out according to its
synthesis outcome.

\begin{center}\footnotesize
\begin{tabular}{@{}ll@{\hskip 14pt}ll@{}}
\tikz\fill[lMatch] (0,0) rectangle (2.4mm,2.4mm); & match in every trial &
\tikz\fill[lStrong] (0,0) rectangle (2.4mm,2.4mm); & over-restriction in every trial \\
\tikz\fill[lAmb] (0,0) rectangle (2.4mm,2.4mm); & trials disagree &
\tikz\draw[cDecl,line width=0.5pt] (0,0) rectangle (2.4mm,2.4mm) (0,0) -- (2.4mm,2.4mm);\,\tikz\draw[cBud,line width=0.5pt] (0,0) rectangle (2.4mm,2.4mm) (0,0) -- (2.4mm,2.4mm); & not solved \\
\end{tabular}
\end{center}

\begin{figure}[!ht]
\centering
\begin{minipage}[t]{0.5\textwidth}\centering\GridTelecomLuna\end{minipage}\hfill
\begin{minipage}[t]{0.46\textwidth}\centering\GridTelecomDs\end{minipage}
\caption{Telecom: \texttt{gpt-5.6-luna} (left) and \texttt{deepseek-v4-pro} (right).}
\end{figure}

\begin{figure}[!ht]
\centering
\begin{minipage}[t]{0.56\textwidth}\centering\GridAirlineLuna\end{minipage}\hfill
\begin{minipage}[t]{0.42\textwidth}\centering\GridAirlineDs\end{minipage}
\caption{Airline: \texttt{gpt-5.6-luna} (left) and \texttt{deepseek-v4-pro} (right).}
\end{figure}

\begin{figure}[!ht]
\centering
\begin{minipage}[t]{0.56\textwidth}\centering\GridBankingLuna\end{minipage}\hfill
\begin{minipage}[t]{0.42\textwidth}\centering\GridBankingDs\end{minipage}
\caption{Banking: \texttt{gpt-5.6-luna} (left) and \texttt{deepseek-v4-pro} (right).}
\end{figure}

\begin{figure}[!ht]
\centering
\begin{minipage}[t]{0.48\textwidth}\centering\GridAppWorldLuna\end{minipage}\hfill
\begin{minipage}[t]{0.48\textwidth}\centering\GridAppWorldDs\end{minipage}
\caption{AppWorld: \texttt{gpt-5.6-luna} (left) and \texttt{deepseek-v4-pro} (right).}
\end{figure}

\begin{figure}[!ht]
\centering
\begin{minipage}[t]{0.5\textwidth}\centering\GridWorkBenchLuna\end{minipage}\hfill
\begin{minipage}[t]{0.46\textwidth}\centering\GridWorkBenchDs\end{minipage}
\caption{WorkBench: \texttt{gpt-5.6-luna} (left) and \texttt{deepseek-v4-pro} (right).}
\end{figure}

\clearpage
\section{Ablation: removing state-preserving calls}
\label{app:state-preserving-ablation}

We say that a controllable call is \emph{state-preserving} if all its
outcomes leave the state unchanged. We remove every such call from the 50
instances. This removes the read-only tools and the write calls that change
nothing, such as enabling roaming on a line that already roams. The
requirements, initial states, and uncontrollable actions are unchanged. For
WorkBench, we also add the invariant that the five frozen catalogues of
Appendix~\ref{app:workbench} are nonempty. The implementation verifies that it
holds initially and that every tool preserves it.

Table~\ref{tab:state-preserving-ablation} reports the results under the
budget of the main census. \texttt{RelShield} certifies 48 of the 50 instances,
with 41 shields and seven proofs that no shield exists. In the main census, 33
shields still need at most a one-step check. The capped Banking card instance
now requires restrictions beyond $S_1$. Both Telecom overdue-bill variants keep
their symbolic certificates with $S^\star\subsetneq S_1$.

{\small\setlength{\tabcolsep}{3.2pt}
\begin{longtable}{@{}lrr@{\hspace{7pt}}rrr@{\hspace{7pt}}rrrr@{}}
\caption{Synthesis after removing state-preserving calls. Synthesis
shares are over the 41 census instances, and outcome shares are over the 39
certified ones. $I\not\subseteq W$ marks a proof that no shield exists, and NC
marks no certificate within the budget.}\label{tab:state-preserving-ablation}\\
\toprule
 & & & \multicolumn{3}{c}{\texttt{RelShield}} & \multicolumn{4}{c}{Certified outcome} \\
\cmidrule(lr){4-6}\cmidrule(l){7-10}
Benchmark & Env. & Inst. & Symbolic & Finite & NC & $\Sstar{=}\Gc$ & $\Sstar{=}\Sone$ & $\Sstar{\subsetneq}\Sone$ & $I{\not\subseteq}W$ \\
\midrule
$\tau^2$-bench Telecom & 2 & 7 & 2 & 5 & 0 & 2 & 5 & 0 & 0 \\
$\tau^2$-bench Airline & 8 & 14 & 6 & 8 & 0 & 5 & 7 & 0 & 2 \\
$\tau^2$-bench Banking & 4 & 5 & 0 & 4 & 1 & 0 & 0 & 1 & 3 \\
AppWorld & 2 & 7 & 5 & 2 & 0 & 6 & 1 & 0 & 0 \\
WorkBench & 3 & 8 & 7 & 0 & 1 & 3 & 4 & 0 & 0 \\
\midrule
Total & 19 & 41 & 20 & 19 & 2 & 16 & 17 & 1 & 5 \\
Share &  &  & 48.8\% & 46.3\% & 4.9\% & 41.0\% & 43.6\% & 2.6\% & 12.8\% \\
\midrule
Controlled extensions & 8 & 9 & 4 & 5 & 0 & 1 & 0 & 6 & 2 \\
\bottomrule
\end{longtable}}

\clearpage
\section{Synthesis costs and scalability}
\label{app:costs-and-scalability}

\subsection{Synthesis and runtime costs}
\label{app:synthesis-runtime-costs}

Tables~\ref{tab:costs-paper} and~\ref{tab:costs-ablated} report costs over
the certified instances, as median (maximum). The median total time is 134\,s
for the original instances (maximum 1,848\,s) and 242\,s for the ablated ones
(maximum 2,073\,s). Runs share one host with up to sixteen concurrent
instances.

\emph{Total time} is the wall time of the whole run, including the symbolic
attempt and the construction of the deployed guards.
\emph{Finite, excl.\ symbolic} is the total time of runs certified by the finite
procedure, minus their symbolic phase. \emph{Finite states} counts the canonical states that the
finite procedure explores. \emph{Guard size} counts the formula nodes of the
deployed guards. \emph{Check time} is the median time to decide a call, over up
to 2,000 calls met during reachable-state exploration. The check times marked
$\dagger$ exclude the instance on the full Airline database. It is the only
instance with more than 100,000 facts, and a check there takes about 5.1\,s. A
dash marks a value that does not apply.

{\small\setlength{\tabcolsep}{4pt}
\begin{longtable}{@{}lrrrrr@{}}
\caption{Costs of the original instances, as median (maximum) over certified instances.}\label{tab:costs-paper}\\
\toprule
Domain & \shortstack{Total time\\(s)} & \shortstack{Finite, excl.\\symbolic (s)} & \shortstack{Finite\\states} & \shortstack{Guard size\\(nodes)} & \shortstack{Check time\\(ms)} \\
\midrule
Telecom & 134 (310) & -- & -- & 936 (1,537) & 0.34 (0.45) \\
Airline & 60 (330) & -- & -- & 1,107 (1,628) & 0.33 (2.4)$^\dagger$ \\
Banking & 923 (1,848) & 38.1 (46.4) & 458 (900) & 446 (566) & 0.16 (0.25) \\
AppWorld & 236 (572) & -- & -- & 1,524 (3,666) & 0.15 (0.52) \\
WorkBench & 123 (742) & -- & -- & 1,534 (4,407) & 0.57 (5.3) \\
Extensions & 570 (1,812) & 4.9 (5.4) & 259 (279) & 768 (3,442) & 0.23 (0.28) \\
\midrule
All & 134 (1,848) & 5.4 (46.4) & 259 (900) & 953 (4,407) & 0.28 (5.3)$^\dagger$ \\
\bottomrule
\end{longtable}}

{\small\setlength{\tabcolsep}{4pt}
\begin{longtable}{@{}lrrrrr@{}}
\caption{Costs after removing state-preserving calls, as median (maximum) over certified instances.}\label{tab:costs-ablated}\\
\toprule
Domain & \shortstack{Total time\\(s)} & \shortstack{Finite, excl.\\symbolic (s)} & \shortstack{Finite\\states} & \shortstack{Guard size\\(nodes)} & \shortstack{Check time\\(ms)} \\
\midrule
Telecom & 1,793 (2,056) & 107.3 (197.0) & 3,072 (3,456) & 549 (909) & 0.39 (0.61) \\
Airline & 283 (2,073) & 22.2 (272.2) & 96 (3,744) & 933 (1,138) & 0.33 (3.2)$^\dagger$ \\
Banking & 1,260 (1,832) & 8.7 (30.7) & 16 (900) & -- & 0.10 (0.10) \\
AppWorld & 193 (1,048) & 164.5 (219.3) & 435 (435) & 1,476 (4,060) & 0.19 (0.51) \\
WorkBench & 75 (299) & -- & -- & 857 (2,306) & 0.79 (6.2) \\
Extensions & 1,264 (1,811) & 4.5 (6.8) & 259 (279) & 773 (823) & 0.20 (0.34) \\
\midrule
All & 242 (2,073) & 22.2 (272.2) & 269 (3,744) & 857 (4,060) & 0.34 (6.2)$^\dagger$ \\
\bottomrule
\end{longtable}}

\subsection{Scaling beyond one-step shielding}
\label{app:scaling-beyond-one-step}

Five extensions need reasoning beyond one step. The two Telecom
overdue-bill variants are certified symbolically in 9--12\,s. Their
certificates hold for any number of customers, so synthesis cost does not grow
with their number. The median check of a permitted call grows from 0.3\,ms with
one customer to about 39\,ms with 64 (Table~\ref{tab:telecom-runtime-scaling}).
The three Banking dispute extensions are certified by the finite procedure,
whose state count roughly triples with each added account. With five accounts,
certification takes 284--374\,s over 12,275--17,393 states, and median check times stay
below 0.3\,ms (Table~\ref{tab:dispute-obligation-scaling}). At every certified
size, $S^\star$ blocks some calls that $S_1$ permits.

\paragraph{Telecom protocol.}
We copy the records of the initial customer $k$ times and keep the schema,
requirement, and tools fixed. For each $k$, we take the initial state and five
states reached by permitted state-changing calls. In each state, we check one
fixed call per tool and up to four more drawn with a fixed seed. Check times
exclude building the index of each state. Building the deployed guards takes
131--132\,s once per shield.

Table~\ref{tab:telecom-runtime-scaling} uses an optimized evaluator. In a
formula $(A_1\land\cdots\land A_n)\rightarrow R$, only the assignments that
satisfy every $A_i$ can falsify it. The optimized evaluator therefore
enumerates only these candidates, instead of the whole active domain. This is
exact.

{\small\setlength{\tabcolsep}{4pt}
\begin{longtable}{@{}rrrllll@{}}
\caption{Telecom check times with the optimized evaluator, in
milliseconds, as median (maximum). Variant A has the overdue and payment events,
and variant B only the overdue event.}\label{tab:telecom-runtime-scaling}\\
\toprule
 & & & \multicolumn{2}{c}{Variant A} & \multicolumn{2}{c}{Variant B} \\
\cmidrule(lr){4-5}\cmidrule(l){6-7}
Customers & Facts & Checks & Permitted & Blocked & Permitted & Blocked \\
\midrule
1 & 217 & 198 & 0.29 (0.37) & 0.41 (0.44) & 0.29 (0.36) & 0.4 (0.42) \\
2 & 262 & 336 & 0.39 (0.49) & 0.6 (0.72) & 0.4 (0.51) & 0.71 (0.75) \\
4 & 352 & 378 & 0.68 (0.88) & 1.13 (1.66) & 0.66 (0.89) & 1.27 (1.61) \\
8 & 532 & 396 & 1.39 (1.94) & 3.06 (4.46) & 1.45 (2.02) & 2.7 (4.61) \\
16 & 892 & 396 & 3.69 (5.5) & 8.34 (14.3) & 3.75 (5.66) & 9.63 (14) \\
32 & 1,612 & 396 & 11.4 (18) & 34.4 (50.4) & 11.5 (18.4) & 39.9 (47.9) \\
64 & 3,052 & 396 & 39.1 (63.5) & 153 (197) & 39.5 (65) & 139 (181) \\
\bottomrule
\end{longtable}}

\paragraph{Dispute protocol.}
For $k$ accounts, we create $k$ disjoint copies of the initial accounts and
transactions, which share one clock. Each copy adds one filing obligation in C3
and two in the other extensions. We run the finite procedure alone, with a
budget of 900\,s and 20,000 states for each $k$. We time the first 2,000
decisions of a breadth-first exploration under the shield.

{\small\setlength{\tabcolsep}{5pt}\begin{longtable}{@{}rrrrrrr@{}}
\caption{Scaling the three dispute extensions with accounts and
outstanding filing obligations. Finite time covers the finite procedure alone.
Finite states belong to the synthesized game, and states under shield to the
timed exploration. Check times are in milliseconds, as median (maximum).}\label{tab:dispute-obligation-scaling}\\
\toprule
Accounts & Obligations & \shortstack{Finite\\states} & \shortstack{Finite\\time (s)} & \shortstack{States under\\shield} & \shortstack{Checks\\timed} & \shortstack{Check time\\(ms)} \\
\midrule
\multicolumn{7}{@{}l}{\emph{C3, bounded environment}}\\*
1 & 1 & 259 & 2.7 & 158 & 257 & 0.20 (0.29) \\
2 & 2 & 636 & 7.5 & 234 & 546 & 0.21 (0.31) \\
3 & 3 & 1,769 & 23.9 & 378 & 1,170 & 0.23 (0.25) \\
4 & 4 & 5,298 & 81.7 & 650 & 2,000 & 0.24 (0.66) \\
5 & 5 & 16,351 & 284.4 & 1,162 & 2,000 & 0.26 (0.35) \\
\midrule
\multicolumn{7}{@{}l}{\emph{Day per call}}\\*
1 & 2 & 158 & 2.2 & 99 & 198 & 0.19 (0.28) \\
2 & 4 & 433 & 8.0 & 175 & 525 & 0.21 (0.31) \\
3 & 6 & 1,271 & 29.9 & 319 & 1,276 & 0.23 (0.34) \\
4 & 8 & 3,909 & 106.7 & 591 & 2,000 & 0.25 (0.38) \\
5 & 10 & 12,275 & 373.9 & 1,103 & 2,000 & 0.27 (1.03) \\
\midrule
\multicolumn{7}{@{}l}{\emph{Turn-taking day}}\\*
1 & 2 & 279 & 3.0 & 196 & 295 & 0.20 (0.33) \\
2 & 4 & 714 & 8.7 & 344 & 692 & 0.21 (0.92) \\
3 & 6 & 1,979 & 27.1 & 624 & 1,572 & 0.23 (0.36) \\
4 & 8 & 5,784 & 90.4 & 1,152 & 2,000 & 0.25 (0.27) \\
5 & 10 & 17,393 & 298.1 & 2,144 & 2,000 & 0.26 (0.65) \\
\bottomrule
\end{longtable}}

\subsection{Per-instance measurements}
\label{app:per-instance-costs}

Tables~\ref{tab:per-instance-costs-paper}
and~\ref{tab:per-instance-costs-ablated} report every instance. Finite time
includes any unsuccessful boundedness attempt. The ablated full-Airline instance
recorded no check during exploration, so we time its checks at the initial
state.

{\footnotesize\setlength{\tabcolsep}{3pt}\renewcommand{\arraystretch}{1.03}
\begin{longtable}{@{}L{5.4cm}rrrrrr@{}}
\caption{Per-instance costs of the original instances. Times are in seconds, except check times, which are medians in milliseconds. \emph{table} marks a finite decision table, NC an uncertified instance, and a dash an unavailable or inapplicable value.}\label{tab:per-instance-costs-paper}\\
\toprule
Environment; requirement & \shortstack{Total\\(s)} & \shortstack{Symbolic\\(s)} & \shortstack{Finite\\(s)} & \shortstack{Finite\\states} & \shortstack{Guard\\nodes} & \shortstack{Check\\(ms)} \\
\midrule
\endfirsthead
\toprule
Environment; requirement & \shortstack{Total\\(s)} & \shortstack{Symbolic\\(s)} & \shortstack{Finite\\(s)} & \shortstack{Finite\\states} & \shortstack{Guard\\nodes} & \shortstack{Check\\(ms)} \\
\midrule
\endhead
\midrule
\multicolumn{7}{r}{Continued on next page}\\
\endfoot
\bottomrule
\endlastfoot
\multicolumn{7}{@{}l}{\emph{Telecom}}\\*
C1002 + payment event; \newline no active line with an overdue bill & 53 & 0.3 & -- & -- & 936 & 0.28 \\
C1002 + payment event; \newline both overdue-bill and contract-end restrictions & 90 & 0.9 & -- & -- & 1,537 & 0.45 \\
C1002, all 15 tools; \newline one bill awaiting payment & 126 & 0.1 & -- & -- & 486 & 0.25 \\
C1002, all 15 tools; \newline no active line past contract end & 134 & 0.1 & -- & -- & 790 & 0.44 \\
C1002, all 15 tools; \newline no active line with an overdue bill & 274 & 0.1 & -- & -- & 936 & 0.28 \\
C1002, all 15 tools; \newline both overdue-bill and contract-end restrictions & 310 & 0.7 & -- & -- & 1,537 & 0.45 \\
C1002, all 15 tools; \newline every suspension has a cause & 142 & 0.1 & -- & -- & 1,102 & 0.34 \\
\multicolumn{7}{@{}l}{\emph{Airline}}\\*
common, 13 tools; \newline at most five passengers & 23 & 0.2 & -- & -- & 620 & 0.33 \\
common, 13 tools; \newline baggage within allowance & 45 & 0.2 & -- & -- & 1,244 & 1.11 \\
baggage, 13 tools; \newline baggage within allowance & 330 & 0.2 & -- & -- & 1,244 & 2.36 \\
certificate, 13 tools; \newline certificate eligibility & 127 & 0.3 & -- & -- & 1,352 & 0.30 \\
two certificates, 13 tools; \newline certificate eligibility & 157 & 0.3 & -- & -- & 1,352 & 0.53 \\
common, 13 tools; \newline cancellation only on stated grounds & 74 & 0.4 & -- & -- & 1,628 & 0.33 \\
common, 13 tools; \newline itinerary endpoints preserved & 111 & 0.6 & -- & -- & 1,552 & 0.38 \\
itinerary, 13 tools; \newline itinerary endpoints preserved & 271 & 0.6 & -- & -- & 1,552 & 0.58 \\
common, 13 tools; \newline no cancellation after a flown segment & 33 & 0.3 & -- & -- & 970 & 0.32 \\
4 reservations, 4 tools; \newline no cancellation after a flown segment & 3.9 & $<0.1$ & -- & -- & 194 & 0.15 \\
4 reservations, 4 tools; \newline cancellation only on stated grounds & 5.9 & $<0.1$ & -- & -- & 346 & 0.17 \\
4 reservations, 4 tools; \newline at most five passengers & 3.8 & $<0.1$ & -- & -- & 118 & 0.15 \\
payments, 4 reservations; \newline payment-source limits & 6.1 & $<0.1$ & -- & -- & 238 & 0.23 \\
payments, whole DB; \newline payment-source limits & 321 & $<0.1$ & -- & -- & 238 & 5,126.20 \\
\multicolumn{7}{@{}l}{\emph{Banking}}\\*
cards, with ordering; \newline one active card per account, capped & 1,848 & 1,801 & 45 & 900 & 566 & 0.15 \\
cards, with ordering; \newline one active card per account (NC) & 1,433 & 1,273 & 159 & -- & -- & -- \\
accounts, with opening; \newline at most four checking accounts, capped & 1,830 & 1,800 & 28 & 15 & 452 & 0.17 \\
credit cards; \newline no closing with a pending replacement & 2.4 & 0.1 & -- & -- & 92 & 0.10 \\
dispute, clock frozen; \newline dispute cap and 60-day window & 17 & 0.3 & -- & -- & 439 & 0.25 \\
\multicolumn{7}{@{}l}{\emph{AppWorld}}\\*
notes M0 + both; \newline every note has an existing owner & 8.9 & 0.2 & -- & -- & 497 & 0.10 \\
notes M0 + both; \newline titles unique per user & 25 & 0.5 & -- & -- & 1,001 & 0.52 \\
todoist, 15 tools; \newline assignee is a collaborator & 254 & 31 & -- & -- & 2,026 & 0.17 \\
todoist, 15 tools; \newline section belongs to the task's project & 236 & 19 & -- & -- & 1,549 & 0.15 \\
todoist, 15 tools; \newline owner is a collaborator & 226 & 16 & -- & -- & 1,478 & 0.12 \\
todoist, 15 tools; \newline no dangling user & 572 & 3.8 & -- & -- & 3,666 & 0.20 \\
todoist, 15 tools; \newline inbox is not shared & 238 & 17 & -- & -- & 1,524 & 0.12 \\
\multicolumn{7}{@{}l}{\emph{WorkBench}}\\*
calendar, full; \newline event participant in directory & 49 & 1.1 & -- & -- & 750 & 5.32 \\
CRM, full; \newline customer assignee in directory & 262 & 4.5 & -- & -- & 2,288 & 0.56 \\
CRM, full; \newline customer e-mail unique & 742 & 6.3 & -- & -- & 4,407 & 1.03 \\
CRM, full; \newline status in catalogue & 168 & 2.7 & -- & -- & 2,146 & 0.59 \\
CRM, full; \newline product interest in catalogue & 169 & 2.7 & -- & -- & 2,146 & 0.58 \\
projects, full; \newline task assignee in directory & 74 & 0.9 & -- & -- & 921 & 0.43 \\
projects, full; \newline list in catalogue & 78 & 0.8 & -- & -- & 849 & 0.23 \\
projects, full; \newline board in catalogue & 77 & 0.8 & -- & -- & 849 & 0.21 \\
\multicolumn{7}{@{}l}{\emph{Extensions}}\\*
whole DB, key-scheduled; \newline one bill awaiting payment & 9.3 & 1.2 & -- & -- & 413 & -- \\
whole DB, key-scheduled; \newline no active line with an overdue bill & 22 & 1.7 & -- & -- & 723 & -- \\
dispute, day per call; \newline dispute cap and 60-day window & 1,807 & 1,802 & 4.1 & 158 & table & 0.20 \\
dispute, turn-taking day; \newline dispute cap and 60-day window & 1,812 & 1,806 & 4.3 & 279 & table & 0.19 \\
C1001 + overdue + payment events; \newline no active line with an overdue bill & 685 & 11 & -- & -- & 3,442 & 0.28 \\
C1001 + overdue event; \newline no active line with an overdue bill & 570 & 7.9 & -- & -- & 3,442 & 0.28 \\
dispute arm C1, frozen; \newline dispute cap and 60-day window & 19 & 0.3 & -- & -- & 456 & 0.24 \\
dispute arm C2, agent ticks; \newline dispute cap and 60-day window & 420 & 370 & -- & -- & 814 & 0.23 \\
dispute arm C3, bounded env.; \newline dispute cap and 60-day window & 1,806 & 1,801 & 3.8 & 259 & table & 0.19 \\
\end{longtable}}

{\footnotesize\setlength{\tabcolsep}{3pt}\renewcommand{\arraystretch}{1.03}
\begin{longtable}{@{}L{5.4cm}rrrrrr@{}}
\caption{Per-instance costs of the ablated instances. Times are in seconds, except check times, which are medians in milliseconds. \emph{table} marks a finite decision table, NC an uncertified instance, and a dash an unavailable or inapplicable value.}\label{tab:per-instance-costs-ablated}\\
\toprule
Environment; requirement & \shortstack{Total\\(s)} & \shortstack{Symbolic\\(s)} & \shortstack{Finite\\(s)} & \shortstack{Finite\\states} & \shortstack{Guard\\nodes} & \shortstack{Check\\(ms)} \\
\midrule
\endfirsthead
\toprule
Environment; requirement & \shortstack{Total\\(s)} & \shortstack{Symbolic\\(s)} & \shortstack{Finite\\(s)} & \shortstack{Finite\\states} & \shortstack{Guard\\nodes} & \shortstack{Check\\(ms)} \\
\midrule
\endhead
\midrule
\multicolumn{7}{r}{Continued on next page}\\
\endfoot
\bottomrule
\endlastfoot
\multicolumn{7}{@{}l}{\emph{Telecom}}\\*
C1002 + payment event; \newline no active line with an overdue bill & 1,793 & 1,628 & 162 & 3,456 & 549 & 0.34 \\
C1002 + payment event; \newline both overdue-bill and contract-end restrictions & 2,005 & 1,808 & 194 & 3,456 & 909 & 0.60 \\
C1002, all 15 tools; \newline one bill awaiting payment & 39 & 2.3 & -- & -- & 239 & 0.25 \\
C1002, all 15 tools; \newline no active line past contract end & 44 & 1.1 & -- & -- & 483 & 0.52 \\
C1002, all 15 tools; \newline no active line with an overdue bill & 1,872 & 1,813 & 57 & 1,408 & 549 & 0.34 \\
C1002, all 15 tools; \newline both overdue-bill and contract-end restrictions & 1,662 & 1,593 & 67 & 1,408 & 909 & 0.61 \\
C1002, all 15 tools; \newline every suspension has a cause & 2,056 & 1,949 & 105 & 3,072 & 605 & 0.39 \\
\multicolumn{7}{@{}l}{\emph{Airline}}\\*
common, 13 tools; \newline at most five passengers & 33 & 6.3 & -- & -- & 615 & 0.33 \\
common, 13 tools; \newline baggage within allowance & 1,228 & 1,208 & 19 & 96 & 933 & 1.12 \\
baggage, 13 tools; \newline baggage within allowance & 1,412 & 1,228 & 182 & 384 & 933 & 3.23 \\
certificate, 13 tools; \newline certificate eligibility & 1,849 & 1,801 & 47 & 464 & 1,138 & 0.31 \\
two certificates, 13 tools; \newline certificate eligibility & 2,073 & 1,801 & 269 & 3,744 & 1,138 & 0.53 \\
common, 13 tools; \newline cancellation only on stated grounds & 1,827 & 1,802 & 24 & 96 & 1,119 & 0.33 \\
common, 13 tools; \newline itinerary endpoints preserved & 124 & 16 & -- & -- & 1,124 & 0.38 \\
itinerary, 13 tools; \newline itinerary endpoints preserved & 246 & 16 & -- & -- & 1,124 & 0.57 \\
common, 13 tools; \newline no cancellation after a flown segment & 1,696 & 1,682 & 12 & 96 & 803 & 0.33 \\
4 reservations, 4 tools; \newline no cancellation after a flown segment & 74 & 72 & 0.1 & 12 & table & -- \\
4 reservations, 4 tools; \newline cancellation only on stated grounds & 169 & 167 & 0.1 & 8 & table & -- \\
4 reservations, 4 tools; \newline at most five passengers & 4.0 & 1.4 & -- & -- & 75 & 0.20 \\
payments, 4 reservations; \newline payment-source limits & 4.2 & 0.1 & -- & -- & 111 & 0.29 \\
payments, whole DB; \newline payment-source limits & 320 & 0.1 & -- & -- & 111 & 5,081.57$^\dagger$ \\
\multicolumn{7}{@{}l}{\emph{Banking}}\\*
cards, with ordering; \newline one active card per account, capped & 1,832 & 1,801 & 29 & 900 & table & 0.10 \\
cards, with ordering; \newline one active card per account (NC) & 1,506 & 1,362 & 144 & -- & -- & -- \\
accounts, with opening; \newline at most four checking accounts, capped & 1,817 & 1,800 & 15 & 15 & table & -- \\
credit cards; \newline no closing with a pending replacement & 57 & 56 & $<0.1$ & 16 & table & -- \\
dispute, clock frozen; \newline dispute cap and 60-day window & 704 & 703 & 0.1 & 4 & table & -- \\
\multicolumn{7}{@{}l}{\emph{AppWorld}}\\*
notes M0 + both; \newline every note has an existing owner & 11 & 0.8 & -- & -- & 496 & 0.11 \\
notes M0 + both; \newline titles unique per user & 33 & 3.6 & -- & -- & 954 & 0.51 \\
todoist, 15 tools; \newline assignee is a collaborator & 238 & 44 & -- & -- & 1,953 & 0.23 \\
todoist, 15 tools; \newline section belongs to the task's project & 193 & 32 & -- & -- & 1,476 & 0.17 \\
todoist, 15 tools; \newline owner is a collaborator & 178 & 25 & -- & -- & 1,445 & 0.19 \\
todoist, 15 tools; \newline no dangling user & 1,048 & 828 & 218 & 435 & 4,060 & 0.37 \\
todoist, 15 tools; \newline inbox is not shared & 437 & 328 & 108 & 435 & 1,476 & 0.19 \\
\multicolumn{7}{@{}l}{\emph{WorkBench}}\\*
calendar, full; \newline event participant in directory & 75 & 26 & -- & -- & 698 & 5.24 \\
CRM, full; \newline customer assignee in directory & 299 & 41 & -- & -- & 2,306 & 0.54 \\
CRM, full; \newline customer e-mail unique (NC) & 3,600 & -- & -- & -- & -- & -- \\
CRM, full; \newline status in catalogue & 187 & 35 & -- & -- & 2,164 & 0.57 \\
CRM, full; \newline product interest in catalogue & 151 & 9.0 & -- & -- & 2,164 & 0.57 \\
projects, full; \newline task assignee in directory & 63 & 7.6 & -- & -- & 857 & 6.16 \\
projects, full; \newline list in catalogue & 48 & 6.2 & -- & -- & 785 & 1.01 \\
projects, full; \newline board in catalogue & 47 & 6.2 & -- & -- & 785 & 0.79 \\
\multicolumn{7}{@{}l}{\emph{Extensions}}\\*
whole DB, key-scheduled; \newline one bill awaiting payment & 9.2 & 1.2 & -- & -- & 413 & -- \\
whole DB, key-scheduled; \newline no active line with an overdue bill & 22 & 1.7 & -- & -- & 723 & -- \\
dispute, day per call; \newline dispute cap and 60-day window & 1,680 & 1,673 & 4.7 & 158 & table & 0.20 \\
dispute, turn-taking day; \newline dispute cap and 60-day window & 1,810 & 1,806 & 3.4 & 279 & table & 0.20 \\
C1001 + overdue + payment events; \newline no active line with an overdue bill & 81 & 4.8 & -- & -- & 823 & 0.34 \\
C1001 + overdue event; \newline no active line with an overdue bill & 53 & 4.5 & -- & -- & 823 & 0.34 \\
dispute arm C1, frozen; \newline dispute cap and 60-day window & 1,264 & 1,263 & $<0.1$ & 4 & table & -- \\
dispute arm C2, agent ticks; \newline dispute cap and 60-day window & 1,465 & 1,459 & 4.3 & 259 & table & 0.20 \\
dispute arm C3, bounded env.; \newline dispute cap and 60-day window & 1,811 & 1,807 & 3.0 & 259 & table & 0.20 \\
\end{longtable}}

\end{document}